%% file: main.tex
\documentclass[a4paper,fleqn]{cas-dc}

\input{preamble}

\begin{document}
\begin{bibunit}[cas-model2-names]
\shorttitle{MinuNet: Efficient volumetric medical image segmentation}
\shortauthors{Rejali et al.}
\title[mode=title]{MinuNet: Efficiency-driven design for volumetric medical image segmentation}
\author[1]{Mehdi Rejali}
\author[1]{Maryam Jabbari}
\author[1]{Mohammad Moein Firouzi}
\fnmark[1]
\author[1]{Mohammad Reza {Ketabi Delshad}}
\fnmark[1]
\fntext[1]{Mohammad Moein Firouzi and Mohammad Reza Ketabi Delshad contributed equally to this work.}
\author[1]{Fatemeh Shakeri}
\cormark[1]
\ead{f.shakeri@aut.ac.ir}
\affiliation[1]{organization={Department of Mathematics and Computer Science, Amirkabir University of Technology},
    addressline={No. 350, Hafez Avenue},
    city={Tehran}, postcode={159163-4311}, country={Iran}}
\cortext[1]{Corresponding author}
\input{src/main/abstract.tex}
\maketitle
\hypersetup{pdfauthor={Mehdi Rejali; Maryam Jabbari; Mohammad Moein Firouzi; Mohammad Reza Ketabi Delshad; Fatemeh Shakeri},
  pdftitle={MinuNet: Efficiency-driven design for volumetric medical image segmentation}}

\input{src/main/introduction.tex}
\input{src/main/related_work.tex}
\input{src/main/methods.tex}
\begingroup
\renewcommand{\dblfloatpagefraction}{.8}
\input{src/main/experiments.tex}
\FloatBarrier
\endgroup
\input{src/main/discussion.tex}
\input{src/main/conclusion.tex}
\section*{CRediT authorship contribution statement}

\noindent\textbf{Mehdi Rejali:} Conceptualization, Methodology, Software, Validation, Formal analysis, Investigation, Data curation, Visualization, Writing -- original draft, Writing -- review \& editing.
\textbf{Maryam Jabbari:} Conceptualization, Methodology, Investigation, Writing -- original draft, Writing -- review \& editing.
\textbf{Mohammad Moein Firouzi:} Conceptualization, Methodology, Investigation.
\textbf{Mohammad Reza Ketabi Delshad:} Conceptualization, Methodology, Investigation.
\textbf{Fatemeh Shakeri:} Supervision, Project administration, Funding acquisition, Writing -- review \& editing.
\section*{Funding}

This work was supported by the Iran National Science Foundation (INSF) [grant number: 4037785]. The funder had no role in study design; data collection, analysis, or interpretation; writing the manuscript; or the decision to submit the article for publication.

\section*{Data and code availability}

This study used images and labels obtained from the official providers of KiTS 2023, AMOS 2022 Task 2, BraTS 2023 adult glioma, and BraTS 2024 postoperative glioma~\citep{baidRSNAASNRMICCAIBraTS20212021,heller2023KidneyKidney2023,jiAMOSLargeScaleAbdominal2022,verdier2024BrainTumor2024}. No additional private patient data or new annotations were used. These datasets are available from their respective providers, subject to their access conditions.

Data used in this publication were obtained as part of the Brain Tumor Segmentation (BraTS) Challenge project through Synapse ID: \href{https://www.synapse.org/brats2024}{syn53708249}. \Cref{fig:segmentation_examples}(b) shows an example from the BraTS 2024 post-treatment glioma dataset.

The benchmark checkpoints and supporting results for all four datasets, along with the KiTS 2023 development checkpoints and accompanying experiment files, are available on Zenodo~\citep{rejaliMinuNetBenchmarkCheckpoints2026}. The code is available at \url{https://github.com/Darchin/MinuNet}.
\section*{Declaration of generative AI and AI-assisted technologies in the manuscript preparation process}

The authors used OpenAI Codex to help draft, revise, and organize the manuscript. For the TikZ figures, GPT-6 Astra helped draft the code. GPT-6.1 Sol helped edit the code, organize recorded benchmark and checkpoint results into Markdown records and manuscript tables, and calculate derived quantities such as volume-normalized inference costs (\cref{eq:physical_volume_inference_cost}).

AI assisted with auxiliary modifications to nnU-Net, including the custom batch-training utility and benchmark module. These modifications received limited human code review. The authors wrote the code for the MinuNet architecture and its components and used AI to review it.

AI helped recompute BraTS 2024 Dice scores under both scoring rules and count cases with predicted foreground in regions absent from the reference (Supplementary \cref{tab:brats2024_empty_regions}).

The TikZ figures (\cref{fig:network_topology,fig:uib,fig:joint_planner_amos,fig:patch_planner_amos,fig:dynamic_block}) were based on author descriptions for the architecture and block diagrams and on planner outputs for the numerical examples. AI assisted with the drawing code and did not generate or modify the underlying data. The authors checked all five rendered figures against their intended descriptions and checked the numerical examples against the original planner outputs.

AI also helped analyze saved per-case validation results and write the Python plotting code for \cref{fig:segmentation_examples}. The figure uses recorded image intensities, reference labels, and out-of-fold prediction masks. AI did not create or alter any of these inputs.

The authors checked references suggested by Codex against the original publications and verified that they support the claims for which they are cited. The authors extensively reviewed and edited the manuscript and take full responsibility for its content.

\begingroup
\setlength{\emergencystretch}{2em}
\putbib[references]
\endgroup
\end{bibunit}

\clearpage
\input{supplementary}

\end{document}

%% file: preamble.tex
\usepackage{microtype}
\usepackage{cancel}
\usepackage{siunitx}
\usepackage{tikz}
\usetikzlibrary{arrows.meta,calc,positioning}
\usepackage{placeins}
\usepackage{enumitem}
\usepackage{caption}
\usepackage{subcaption}
\usepackage[authoryear,round]{natbib}
\usepackage{bibunits}
\usepackage{xr-hyper}
\usepackage[nameinlink,noabbrev]{cleveref}

\providecommand{\doi}[1]{\url{https://doi.org/#1}}
\makeatletter
\newcommand{\citationdestinationprefix}{main}
\let\minunet@natlinkstart\hyper@natlinkstart
\let\minunet@natanchorstart\hyper@natanchorstart
\let\minunet@natlinkbreak\hyper@natlinkbreak
\renewcommand{\hyper@natlinkstart}[1]{\minunet@natlinkstart{\citationdestinationprefix.#1}}
\renewcommand{\hyper@natanchorstart}[1]{\minunet@natanchorstart{\citationdestinationprefix.#1}}
\renewcommand{\hyper@natlinkbreak}[2]{\minunet@natlinkbreak{#1}{\citationdestinationprefix.#2}}
\makeatother
\ExplSyntaxOn
\cs_set:Npn \__first_footerline: { }
\cs_set:Npn \__first_foot:
  { \parbox[t]{\textwidth}{\rule{\textwidth}{.2pt}\\
      \sffamily\small Page~\thepage{}~of~\lastpage} }
\cs_set_eq:NN \__cas_foot: \__first_foot:
\cs_new_eq:NN \minunet_printorcid: \printorcid
\RenewDocumentCommand \printorcid { }
  { \seq_if_empty:NF \g_stm_orcid_seq { \minunet_printorcid: } }
\ExplSyntaxOff
\colorlet{Accent}{DarkSlateGrey}
\DeclareMathOperator*{\argmin}{arg\,min}

\newcommand{\tablenotes}[1]{\par\smallskip\noindent
  \begin{minipage}{\linewidth}\normalfont\footnotesize #1\end{minipage}\par}

%% file: src/main/abstract.tex
\begin{abstract}
    We present MinuNet, a depthwise-separable convolutional neural network within an nnU-Net-derived framework, with a planner that jointly selects target spacing and stem stride. Depthwise-separable blocks lower feature-extraction cost, while anisotropy-aware planning allows a strided stem to reduce the encoder's spatial workload. After development on KiTS 2023, we compare width scaling, finer spatial processing, and dynamic convolutions across KiTS 2023 (kidney and tumor segmentation), AMOS 2022 (abdominal organ segmentation), BraTS 2023 (adult glioma), and BraTS 2024 (postoperative glioma). In synthetic measurements, the highest-scoring MinuNet configuration on each dataset reduces inference cost per physical volume by approximately 71--78\% relative to nnU-Net ResEnc M. Mean Dice is 1.06 percentage points above the published ResEnc M score on KiTS and 0.50 and 0.26 points below on AMOS and BraTS 2023, respectively. On BraTS 2024, the finer spatial preset leads the locally trained ResEnc M by 0.53 points under nnU-Net scoring. When correctly empty regions receive full credit, the wider preset leads by 1.40 points. Increasing width or using finer spatial processing improves mean Dice across all four datasets, with task-dependent costs. Dynamic convolutions add parameter capacity at modest execution overhead but give inconsistent quality gains. Longer training also narrows the benefit of width in development experiments. These results show improved or near-baseline segmentation quality at substantially lower measured inference cost, and support choosing architecture, spatial processing, and training budget together. The code is available at \url{https://github.com/Darchin/MinuNet}.
\end{abstract}

%% file: src/main/introduction.tex
\section{Introduction}

Deep learning has made three-dimensional medical image segmentation increasingly accurate, but predictive quality is only part of a model's practical value. Training and inference also require time and computational resources. As accuracy improves, further gains may become expensive. This raises a question: which uses of additional computation produce gains that justify their cost, and where can computation be reduced while preserving useful segmentation quality?

Answering this question requires considering the whole segmentation pipeline. nnU-Net showed that a conventional U-Net can perform well across biomedical tasks when preprocessing, architecture, and training are adapted to each dataset~\citep{isenseeNnUNetSelfconfiguringMethod2021}. More recently, \emph{nnU-Net Revisited} found that some apparent architectural gains disappear when competing methods are evaluated within a shared framework~\citep{isenseeNnUNetRevisitedCall2024}. We therefore study individual design choices within an nnU-Net-derived framework, while distinguishing these development comparisons from comparisons with published results.

Computational cost also needs a common basis for comparison. Parameter and operation counts can be useful theoretical proxies, but may not always accurately reflect real-world execution time: memory traffic, operator implementation, and hardware utilization all matter~\citep{maShuffleNetV2Practical2018,wuFBNetHardwareAwareEfficient2019}. Hardware-aware design in natural-image vision has accordingly used measured latency alongside predictive quality~\citep{howardSearchingMobileNetV32019,tanMnasNetPlatformAwareNeural2019}. We take the same approach. Rather than selecting a model by accuracy or size alone, we examine the quality gained for its measured cost.

This comparison need not produce a single winner. A less expensive model can be preferable when its small loss in quality is acceptable, while a more demanding task may justify additional computation. We therefore seek useful operating points and examine how the trade-off changes with the dataset. We also distinguish GPU execution from complete training and inference pipelines. As a model becomes quicker, other components (such as I/O) could become bottlenecks themselves.

We introduce MinuNet,\footnote{MinuNet is pronounced ``my-new-net'' and combines \emph{minute}, meaning small, with \emph{network}.} a 3D segmentation network using depthwise-separable blocks and early spatial reduction. The blocks separate spatial filtering from channel mixing; the stem reduces the feature grid processed by the encoder and decoder. To accommodate anisotropic medical images, we jointly plan the resampling target spacing and the stem's per-axis strides. This allows finely sampled axes to be reduced more strongly while limiting further reduction along coarse axes.

Our study follows the decisions needed to build and scale this network. On KiTS 2023, we first compare block designs and normalization, then examine patch size and training duration together with width. We next test dynamic convolutions, which add learned kernels and combine them for each sample, as another way to increase capacity~\citep{chenDynamicConvolutionAttention2020,yangCondConvConditionallyParameterized2019}. Finally, we compare width, spatial, and dynamic scaling across four datasets.

The training-budget comparison is part of this design process. Larger patches provide more context but increase the work per update; longer training provides more updates at the chosen patch size. Examining these together helps distinguish a benefit of model capacity from a benefit that a smaller model might recover through additional training.

The highest-scoring MinuNet configuration on each dataset has approximately 71--78\% lower synthetic inference cost per physical volume than nnU-Net ResEnc M. Its mean Dice is higher on KiTS and postoperative BraTS 2024 and lower by at most 0.50 percentage points on AMOS and BraTS 2023. Width and finer spatial processing improve all four mean scores, while dynamic-convolution gains are less consistent. These findings motivate choosing architecture, spatial processing, and training budget together, according to the task and the value of the additional quality.

%% file: src/main/related_work.tex
\section{Related Work}

\paragraph{Convolutional blocks.}
Depthwise-separable blocks separate spatial filtering from channel mixing: a depthwise convolution filters each channel, and pointwise convolutions mix information between channels. The order of these operations changes the features on which spatial filtering acts. MobileNetV2 expands the channel dimension before depthwise filtering, while ConvNeXt filters before expansion~\citep{liuConvNet2020s2022,sandlerMobileNetV2InvertedResiduals2018}. Filtering expanded features applies spatial kernels to more channels, so otherwise similar blocks can have different execution costs. MobileNetV4's Universal Inverted Bottleneck (UIB) brings these placements into a common design family~\citep{qinMobileNetV4UniversalModels2025}.

MedNeXt adapts ConvNeXt-style blocks to volumetric segmentation within a U-Net and explores scaling stage depth, expansion ratios, and kernel size~\citep{royMedNeXtTransformerDrivenScaling2023}. This provides a starting point for studying both block design and network scale in 3D. Our first question is how the block choices compare when assessed at similar parameter counts or approximately comparable measured costs. After comparing blocks and normalization choices, we take a narrower approach to scaling: we vary width while holding depth, expansion ratios, and depthwise kernel size fixed within each spatial preset.

\paragraph{Resampling and early downsampling.}
The cost of a block also depends on the spatial grid it processes. In medical images, this grid is partly determined before the network by resampling scans to a common target spacing. Finer spacing can retain more detail from finely sampled scans, but increases the voxel count for a given physical extent; for coarser scans, it adds interpolated samples rather than new acquisition information. nnU-Net adapts target spacing and encoder strides to dataset anisotropy~\citep{isenseeNnUNetSelfconfiguringMethod2021}. TotalSegmentator's resolution presets illustrate the practical quality--cost trade-off, although their differences are not due to spacing alone~\citep{doi:10.1148/ryai.230024}.

Spatial reduction can also occur within the network. ConvNeXt uses a stride-four stem, whereas MedNeXt begins feature extraction at the input resolution~\citep{liuConvNet2020s2022,royMedNeXtTransformerDrivenScaling2023}. A strided stem learns features while reducing the grid, making its role different from resampling. For anisotropic scans, the choice also concerns which axes to reduce: finely sampled axes may allow stronger reduction than an already coarse axis. Our second question is how to divide spatial reduction between resampling and the learned stem. We therefore plan target spacing and anisotropic stem strides together, then evaluate the resulting segmentation quality and execution cost.

SegFormer3D uses early downsampling in a 3D Transformer~\citep{pereraSegFormer3DEfficientTransformer2024}. It uses a stride of four along each axis at the encoder input and decodes at that reduced resolution before upsampling the predictions. The authors report parameter counts and floating-point operation counts. We measure GPU execution time and memory use and compare how segmentation quality changes when additional computation goes to spatial resolution, model capacity, or training.

\paragraph{Training budget allocation.}
Besides the total number of steps of optimization, one can also adjust the amount of work required per step by modifying the size of the patches randomly selected from each volume. A reasonable expectation would be that larger crops, which provide more physical context to the model in a single pass, would improve performance. There is some support for this belief: a study by \citeauthor{quintonNavigatingNuancesComparative2024} found that larger patches reduced spleen--liver confusion in liver MRI segmentation~\citep{quintonNavigatingNuancesComparative2024}. Such results motivate keeping enough context, but leave the trade-off imposed by a fixed total training budget unexplored. At a fixed batch size, larger patches also increase the work per update, so their benefit needs to be considered alongside the alternative of training on smaller patches for longer. We compare these choices at approximately matched cumulative voxel exposure: larger patches receive fewer updates, and smaller patches receive more. We will also inspect whether comparable voxel exposure translates to comparable wall-clock training time.

\paragraph{Dynamic convolution.}
Increasing a model's learned capacity need not increase its execution cost in the same proportion. Sparse mixture-of-experts models, Engram conditional memory~\citep{chengConditionalMemoryScalable2026}, and per-layer embeddings~\citep{teamGemma4Technical2026} explore this possibility in language models through different ways of accessing additional parameters. These approaches motivate a similar question for volumetric segmentation: can additional parameters improve segmentation quality without a comparable increase in computation? Their results do not establish that the same scaling behavior will transfer, but suggest looking beyond simply making every layer wider or deeper.

Dynamic convolutions offer one way to explore this question in convolutional networks. Instead of learning a single fixed set of convolution weights, CondConv and Dynamic Convolution learn several alternatives, often called experts~\citep{chenDynamicConvolutionAttention2020,yangCondConvConditionallyParameterized2019}. A small network, called a router, reads features from the input and predicts how much each expert should contribute. Their weights are then combined into one set, which is used to perform the convolution. This allows the operation to adapt to each input without running a separate convolution for every expert. Unlike sparse expert selection, this combination can use all experts. Predicting the mixture and combining the weights still take time, and arithmetic counts can understate the resulting latency~\citep{chenDynamicConvolutionAttention2020}. We examine whether the added capacity justifies this measured cost in volumetric segmentation.

The router determines which information controls the mixture. CondConv and Dynamic Convolution pool spatial features before predicting coefficients, using sigmoid and softmax outputs, respectively~\citep{chenDynamicConvolutionAttention2020,yangCondConvConditionallyParameterized2019}. CondConv also found value in recomputing coefficients at different depths, while sharing them between nearby layers remained competitive. These findings motivate examining the source of the conditioning features and the sharing of coefficients within a block, alongside the number of expert kernels.

%% file: src/main/methods.tex
\section{Methods}

\subsection{Framework and network overview}
\label{sec:network_topology}
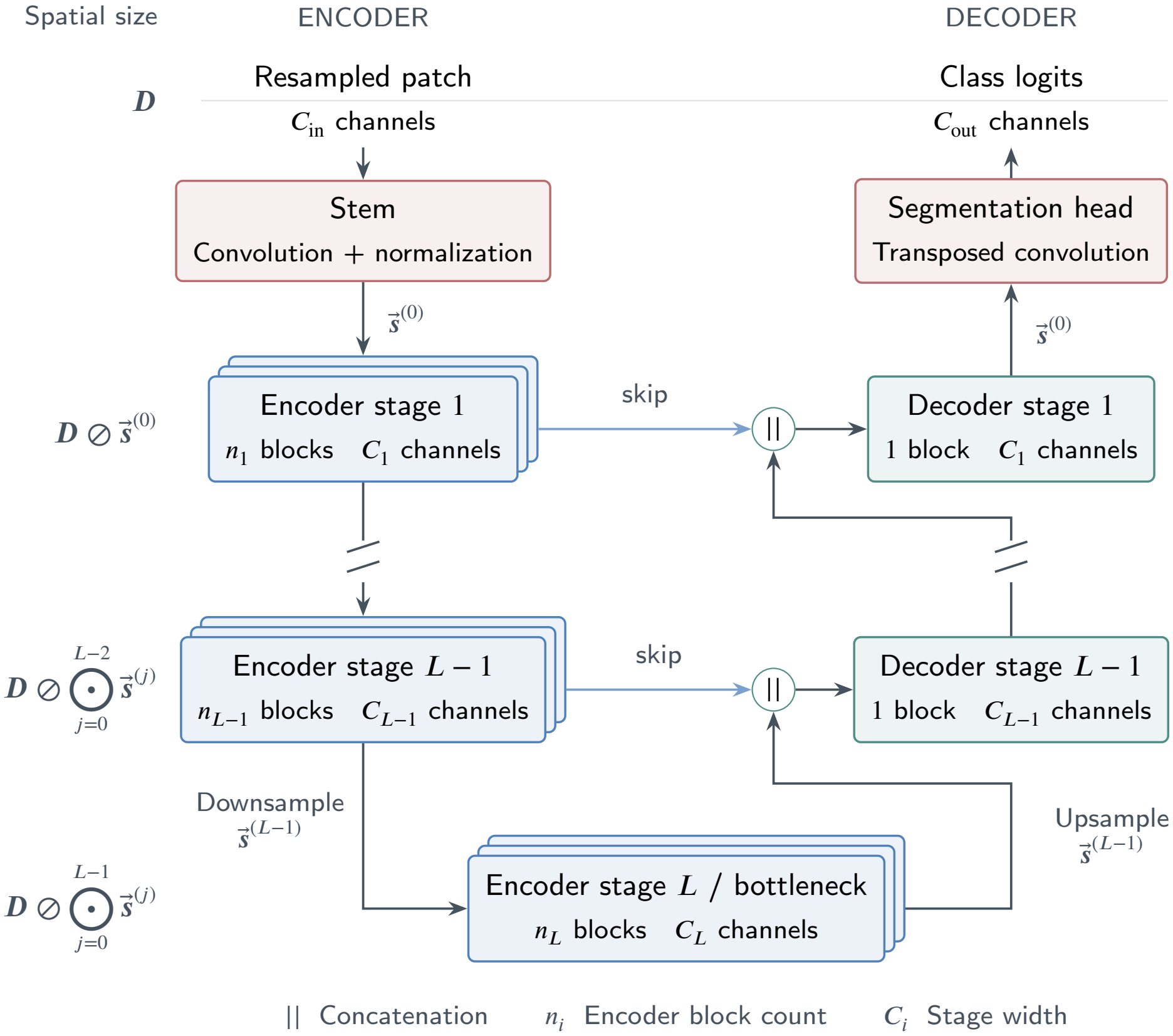
\begin{figure*}[pos=tp]
	\centering
	\definecolor{NetEncoder}{HTML}{4F81BD}
	\definecolor{NetDecoder}{HTML}{508D87}
	\definecolor{NetBoundary}{HTML}{B96C6C}
	\definecolor{NetInk}{HTML}{46515E}
	\usetikzlibrary{shadows}
	\begin{tikzpicture}[
		x=1.14cm,y=1.10cm,font=\sffamily\small,
		box/.style={draw,rounded corners=2pt,line width=0.65pt,
				minimum width=2.65cm,minimum height=0.95cm,
				inner xsep=5pt,inner ysep=5pt,align=center},
		enc/.style={box,draw=NetEncoder,fill=NetEncoder!10,
				general shadow={shadow xshift=6pt,shadow yshift=6pt,
						draw=NetEncoder,fill=NetEncoder!10,opacity=1,line width=0.65pt},
				general shadow={shadow xshift=3pt,shadow yshift=3pt,
						draw=NetEncoder,fill=NetEncoder!10,opacity=1,line width=0.65pt}},
		dec/.style={box,draw=NetDecoder,fill=NetDecoder!10},
		boundary/.style={box,draw=NetBoundary,fill=NetBoundary!10},
		flow/.style={-{Stealth[length=2mm]},draw=NetInk,line width=0.7pt},
		skip/.style={flow,draw=NetEncoder!75},
		merge/.style={circle,draw=NetDecoder,fill=white,inner sep=0pt,
				minimum size=4.5mm,font=\sffamily\footnotesize},
		detail/.style={font=\sffamily\footnotesize,text=NetInk,align=center},
		shape label/.style={anchor=east,text=NetInk,font=\small},
		guide/.style={draw=black!12,line width=0.4pt}
		]
		\node[detail,anchor=east] at (2.25,1.3) {Spatial size};
		\node[detail] at (4.05,1.3) {ENCODER};
		\node[detail] at (10.05,1.3) {DECODER};
		\draw[guide] (2.55,0.5) -- (11.5,0.5);
		\node[shape label] at (2.25,0.5) {$\boldsymbol{D}$};
		\node[shape label] at (2.25,-2.65)
		{$\boldsymbol{D}\oslash\vec{\boldsymbol{s}}^{(0)}$};
		\node[shape label] at (2.25,-5.15)
		{$\displaystyle\boldsymbol{D}\oslash\bigodot_{j=0}^{L-2}\vec{\boldsymbol{s}}^{(j)}$};
		\node[shape label] at (2.25,-7.25)
		{$\displaystyle\boldsymbol{D}\oslash\bigodot_{j=0}^{L-1}\vec{\boldsymbol{s}}^{(j)}$};

		\node[align=center] (input) at (4.05,0.5)
		{Resampled patch\\[2pt]{\footnotesize $C_{\mathrm{in}}$ channels}};
		\node[align=center] (output) at (10.05,0.5)
		{Class logits\\[2pt]{\footnotesize $C_{\mathrm{out}}$ channels}};
		\node[boundary] (stem) at (4.05,-0.75)
		{Stem\\[2pt]{\footnotesize Convolution + normalization}};
		\node[boundary] (head) at (10.05,-0.75)
		{Segmentation head\\[2pt]{\footnotesize Transposed convolution}};
		\draw[flow] (input) -- (stem);
		\draw[flow] (head) -- (output);

		\node[enc] (e1) at (4.05,-2.65)
		{Encoder stage $1$\\[2pt]{\footnotesize $n_1$ blocks\quad $C_1$ channels}};
		\node[dec] (d1) at (10.05,-2.65)
		{Decoder stage $1$\\[2pt]{\footnotesize $1$ block\quad $C_1$ channels}};
		\draw[flow] (stem.south) -- node[detail,right=4pt] {$\vec{\boldsymbol{s}}^{(0)}$} ([yshift=6pt]e1.north);
		\draw[flow] (d1) -- node[detail,right=4pt] {$\vec{\boldsymbol{s}}^{(0)}$} (head);
		\node[merge] (c1) at (7.85,-2.65) {$||$};
		\draw[skip] ([xshift=6pt]e1.east) -- node[detail,above=3pt] {skip} (c1);
		\draw[flow] (c1) -- (d1);

		\node[enc] (el) at (4.05,-5.15)
		{Encoder stage $L-1$\\[2pt]{\footnotesize $n_{L-1}$ blocks\quad $C_{L-1}$ channels}};
		\node[dec] (dl) at (10.05,-5.15)
		{Decoder stage $L-1$\\[2pt]{\footnotesize $1$ block\quad $C_{L-1}$ channels}};
		\node[merge] (cl) at (7.85,-5.15) {$||$};
		\draw[skip] ([xshift=6pt]el.east) -- node[detail,above=3pt] {skip} (cl);
		\draw[flow] (cl) -- (dl);

		\draw[draw=NetInk,line width=0.7pt] (e1.south) -- (4.05,-3.72);
		\draw[flow] (4.05,-4.12) -- ([yshift=6pt]el.north);
		\draw[draw=NetInk,line width=0.7pt] (dl.north) -- (10.05,-4.12);
		\draw[flow] (10.05,-3.72) -- (10.05,-3.5) -- (7.85,-3.5) -- (c1.south);
		\foreach \x in {4.05,10.05}{
				\draw[draw=NetInk,line width=0.7pt] (\x-0.15,-3.83) -- (\x+0.15,-3.73);
				\draw[draw=NetInk,line width=0.7pt] (\x-0.15,-4.02) -- (\x+0.15,-3.92);
			}

		\node[enc,minimum width=3.35cm] (bottleneck) at (6.95,-7.25)
		{Encoder stage $L$ / bottleneck\\[2pt]{\footnotesize $n_L$ blocks\quad $C_L$ channels}};
		\draw[flow] (el.south) -- (4.05,-7.25) -- (bottleneck.west);
		\node[detail,anchor=west] at (2.40,-6.40)
		{Downsample\\$\vec{\boldsymbol{s}}^{(L-1)}$};
		\draw[flow] ([xshift=6pt]bottleneck.east) -- (10.05,-7.25) -- (10.05,-6.05)
		-- (7.85,-6.05) -- (cl.south);
		\node[detail,anchor=west] at (10.35,-6.55)
		{Upsample\\$\vec{\boldsymbol{s}}^{(L-1)}$};

		\node[detail] at (6.95,-8.3)
		{$||$\; Concatenation\qquad $n_i$\; Encoder block count\qquad $C_i$\; Stage width};
	\end{tikzpicture}
	\caption{MinuNet architecture. All skips originate after the stem; each decoder stage interpolates, concatenates the corresponding encoder features, and applies one block. The head restores the input grid. $\boldsymbol{D}$ is the patch-size vector, $L$ the number of encoder stages, and $C_{\mathrm{in}}$ and $C_{\mathrm{out}}$ the input and output channel counts. $\vec{\boldsymbol{s}}^{(0)}$ is the stem stride and later $\vec{\boldsymbol{s}}^{(i)}$ are stage strides. Division and products are element-wise; $n_i$ and $C_i$ denote encoder block count and stage width. OpenAI Codex (GPT 6 Astra and GPT 6.1 Sol) assisted with generating and editing the TikZ code from author-provided specifications. The authors verified the rendered figure.}
	\label{fig:network_topology}
\end{figure*}

We develop MinuNet within an nnU-Net-derived framework~\citep{isenseeNnUNetSelfconfiguringMethod2021}, modifying the planner and optimizer setup. The network follows U-Net's encoder--decoder structure~\citep{ronnebergerUNetConvolutionalNetworks2015}, with a strided convolutional stem that maps the resampled input to the first encoder width (\cref{fig:network_topology}). The encoder processes this reduced grid through residual blocks and successive downsampling stages.

Each decoder stage uses trilinear interpolation, concatenates the corresponding encoder features, and applies one block to recover that encoder stage's width. All skips originate after the stem, so even the finest decoder features remain on the reduced grid. A final transposed convolution restores the resampled input dimensions and produces class logits. The following sections describe the blocks, spatial planner, training-budget controls, and dynamic extension.

\subsection{Backbone design and width scaling}
\label{sec:backbone_design}
We use the UIB family~\citep{qinMobileNetV4UniversalModels2025} to compare depthwise placement around two pointwise projections. At block width $C$, these expand to $eC$ channels and project back to $C$, where $e$ is the expansion ratio. We call this pair the MLP. A depthwise convolution can precede expansion (Pre-DW MLP, or PMLP), follow it (inverted bottleneck, or IB), or occupy both positions (Pre-DW IB, or PIB). Filtering after expansion processes more channels than filtering before it, even though the depthwise layer contributes relatively few parameters.

\begin{figure*}[pos=tp]
	\centering
	\definecolor{UIBNorm}{HTML}{77818F}
	\definecolor{UIBAct}{HTML}{D5D9DF}
	\definecolor{UIBDW}{HTML}{C46A6A}
	\definecolor{UIBPW}{HTML}{4F81BD}
	\definecolor{UIBAdd}{HTML}{959F8F}
	\definecolor{UIBGuide}{HTML}{929AA6}
	\definecolor{UIBLabel}{HTML}{3F4247}
	\begin{tikzpicture}[
			x=1.3cm,
			y=0.98cm,
			font=\sffamily\footnotesize,
			guide/.style={UIBGuide, densely dashed, line width=0.35pt},
			path/.style={UIBGuide!85, line width=0.55pt},
			row label/.style={anchor=east, font=\sffamily\footnotesize},
			column label/.style={UIBLabel, align=center,
					font=\sffamily\fontsize{8}{9.5}\selectfont},
			channel label/.style={UIBLabel, font=\footnotesize},
		]
		\newcommand{\uibrect}[5]{%
			\path[fill=#5]
			(#1+0.07,#3-#4) rectangle (#2-0.07,#3+#4);
		}
		\newcommand{\uibtrap}[6]{%
			\path[fill=#6]
			(#1+0.07,#3-#4) -- (#2-0.07,#3-#5) --
			(#2-0.07,#3+#5) -- (#1+0.07,#3+#4) -- cycle;
		}

		\foreach \x in {0,1.05,1.70,2.30,3.30,3.95,4.55,5.60,6.25,
				6.85,7.85,8.50,9.40}
		\draw[guide] (\x,0.62) -- (\x,-4.74);
		\foreach \x/\name in {
		0.525/{DW\\pre},
		1.375/Norm,
		2.000/Act,
		2.800/{PW\\exp},
		3.625/Norm,
		4.250/Act,
		5.075/{DW\\post},
		5.925/Norm,
		6.550/Act,
		7.350/{PW\\proj},
		8.175/Norm,
		8.950/{Identity\\addition}}
		\node[column label] at (\x,0.91) {\name};

		\foreach \y/\name in {
		0/{CN},
		-1.12/{MLP},
		-2.24/{Pre-DW MLP},
		-3.36/{IB},
		-4.48/{Pre-DW IB}}
		{
		\draw[path] (0,\y) -- (9.40,\y);
		\node[row label] at (-0.28,\y) {\name};
		}

		\uibrect{0}{1.05}{0}{0.11}{UIBDW}
		\uibrect{1.05}{1.70}{0}{0.11}{UIBNorm}
		\uibtrap{2.30}{3.30}{0}{0.11}{0.23}{UIBPW}
		\uibrect{3.95}{4.55}{0}{0.23}{UIBAct}
		\uibtrap{6.85}{7.85}{0}{0.23}{0.11}{UIBPW}
		\uibrect{8.50}{9.40}{0}{0.11}{UIBAdd}

		\uibtrap{2.30}{3.30}{-1.12}{0.11}{0.23}{UIBPW}
		\uibrect{3.30}{3.95}{-1.12}{0.23}{UIBNorm}
		\uibrect{3.95}{4.55}{-1.12}{0.23}{UIBAct}
		\uibtrap{6.85}{7.85}{-1.12}{0.23}{0.11}{UIBPW}
		\uibrect{7.85}{8.50}{-1.12}{0.11}{UIBNorm}
		\uibrect{8.50}{9.40}{-1.12}{0.11}{UIBAdd}

		\uibrect{0}{1.05}{-2.24}{0.11}{UIBDW}
		\uibrect{1.05}{1.70}{-2.24}{0.11}{UIBNorm}
		\uibrect{1.70}{2.30}{-2.24}{0.11}{UIBAct}
		\uibtrap{2.30}{3.30}{-2.24}{0.11}{0.23}{UIBPW}
		\uibrect{3.30}{3.95}{-2.24}{0.23}{UIBNorm}
		\uibrect{3.95}{4.55}{-2.24}{0.23}{UIBAct}
		\uibtrap{6.85}{7.85}{-2.24}{0.23}{0.11}{UIBPW}
		\uibrect{7.85}{8.50}{-2.24}{0.11}{UIBNorm}
		\uibrect{8.50}{9.40}{-2.24}{0.11}{UIBAdd}

		\uibtrap{2.30}{3.30}{-3.36}{0.11}{0.23}{UIBPW}
		\uibrect{3.30}{3.95}{-3.36}{0.23}{UIBNorm}
		\uibrect{3.95}{4.55}{-3.36}{0.23}{UIBAct}
		\uibrect{4.55}{5.60}{-3.36}{0.23}{UIBDW}
		\uibrect{5.60}{6.25}{-3.36}{0.23}{UIBNorm}
		\uibrect{6.25}{6.85}{-3.36}{0.23}{UIBAct}
		\uibtrap{6.85}{7.85}{-3.36}{0.23}{0.11}{UIBPW}
		\uibrect{7.85}{8.50}{-3.36}{0.11}{UIBNorm}
		\uibrect{8.50}{9.40}{-3.36}{0.11}{UIBAdd}

		\uibrect{0}{1.05}{-4.48}{0.11}{UIBDW}
		\uibrect{1.05}{1.70}{-4.48}{0.11}{UIBNorm}
		\uibrect{1.70}{2.30}{-4.48}{0.11}{UIBAct}
		\uibtrap{2.30}{3.30}{-4.48}{0.11}{0.23}{UIBPW}
		\uibrect{3.30}{3.95}{-4.48}{0.23}{UIBNorm}
		\uibrect{3.95}{4.55}{-4.48}{0.23}{UIBAct}
		\uibrect{4.55}{5.60}{-4.48}{0.23}{UIBDW}
		\uibrect{5.60}{6.25}{-4.48}{0.23}{UIBNorm}
		\uibrect{6.25}{6.85}{-4.48}{0.23}{UIBAct}
		\uibtrap{6.85}{7.85}{-4.48}{0.23}{0.11}{UIBPW}
		\uibrect{7.85}{8.50}{-4.48}{0.11}{UIBNorm}
		\uibrect{8.50}{9.40}{-4.48}{0.11}{UIBAdd}

		\foreach \x/\colour/\name in {
				0.2/UIBNorm/Norm,
				2.0/UIBAct/Act,
				3.5/UIBDW/DW,
				5.1/UIBPW/PW,
				6.7/UIBAdd/Add}
			{
				\path[fill=\colour] (\x,-5.40) rectangle +(0.38,0.16);
				\node[channel label, anchor=west] at (\x+0.48,-5.32) {\name};
			}
	\end{tikzpicture}
	\caption{Convolutional block layouts. DW and PW denote depthwise and pointwise convolution; CN denotes ConvNeXt. UIB is the universal inverted bottleneck family, IB an inverted bottleneck, and MLP a multilayer perceptron implemented by two pointwise projections. Norm/Act denote normalization/activation; exp/proj denote expansion/projection, pre/post indicate placement before/after expansion, and Add denotes identity addition. Glyph height represents channel width; trapezoids show expansion and projection. We test Pre-DW MLP, IB, and Pre-DW IB; the other rows provide context. OpenAI Codex (GPT 6 Astra and GPT 6.1 Sol) assisted with generating and editing the TikZ code from author-provided specifications. The authors verified the rendered figure.}
	\label{fig:uib}
\end{figure*}
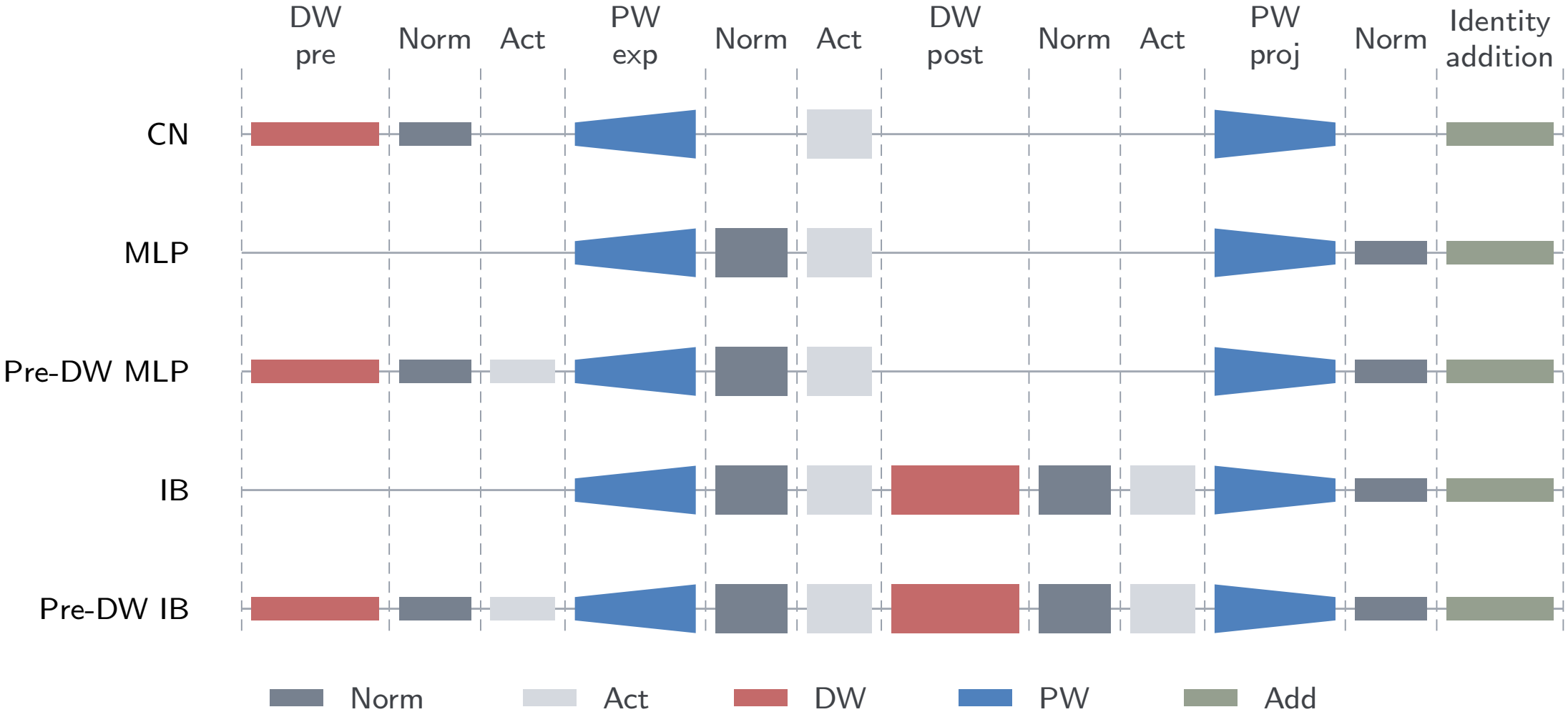

Each convolution is followed by normalization and activation, except the final projection, which omits activation before residual addition (\cref{fig:uib}). We compare instance normalization (IN), layer normalization over channels at each spatial position (LN), and group normalization (GN)~\citep{baLayerNormalization2016,ulyanovImprovedTextureNetworks2017,wuGroupNormalization2018}. The figure also includes the pointwise-only MLP and canonical ConvNeXt sequences to show how the tested blocks relate to the larger design family. Matching depthwise placement alone does not make two blocks identical, since their normalization and activation sequences can differ.

Depthwise separation is attractive in 3D because a standard convolution couples cubic kernel-size growth with quadratic channel growth. Separating spatial filtering and channel mixing breaks this coupling. Consider an IB block and a ResNet-style block (RN) containing two standard convolutions, both preserving width $C$ and feature-map volume $V$. For isotropic kernel size $K$ and expansion ratio $e$, their convolutional parameter counts $P$ and multiply--accumulate (MAC) counts $M$ are
\begin{align}
	P_{\mathrm{RN}} & = 2K^3C^2,     & M_{\mathrm{RN}} & = VP_{\mathrm{RN}}, \label{eq:rn_cost} \\
	P_{\mathrm{IB}} & = 2eC^2+eK^3C, & M_{\mathrm{IB}} & = VP_{\mathrm{IB}}. \label{eq:ib_cost}
\end{align}
The IB count separates the two pointwise projections from the depthwise filter. Dividing gives
\begin{equation}
	\frac{M_{\mathrm{IB}}}{M_{\mathrm{RN}}}
	=\frac{P_{\mathrm{IB}}}{P_{\mathrm{RN}}}
	=\underbrace{\frac{e}{K^3}}_{\text{pointwise}}
	+\underbrace{\frac{e}{2C}}_{\text{depthwise}}.
	\label{eq:block_cost_summary}
\end{equation}
These counts assume unit stride and same padding and exclude biases, normalization, activation, and residual addition.

The savings also need not translate proportionally into runtime savings. Depthwise operations can be limited by memory traffic~\citep{10.1145/3677333.3678153}, making the size of the feature map they process important. Comparing blocks at similar parameter counts therefore asks a different question from comparing them at similar measured execution times. We examine both.

We scale only channel width: S, M, and L multiply the base widths in \cref{tab:model_presets} by $1$, $1.5$, and $2$. Depthwise kernels are $3\times3\times3$; block counts and expansion ratios stay fixed within each spatial preset. Each decoder stage has one block with its matching encoder width and expansion ratio. The $2\times$ and $4\times$ names denote the maximum permitted stem stride along an axis, not the reduction in voxel count.

\begin{table*}[pos=tp]
	\centering
	\caption{Base architecture schedules, ordered from the finest encoder stage to the bottleneck.}
	\label{tab:model_presets}
	\small
	\begin{tabular*}{\linewidth}{@{\extracolsep{\fill}}clll@{}}
		\toprule
		Max stem stride & Base channels & Expansion ratios & Encoder blocks\\
		\midrule
		2 & $(32,64,128,192,320)$ & $(1,2,3,4,4)$ & $(2,3,3,9,3)$\\
		4 & $\phantom{32,\,}(64,128,192,320)$ & $\phantom{1,\,}(2,3,4,4)$ & $\phantom{2,\,}(3,3,9,3)$\\
		\bottomrule
	\end{tabular*}
	\tablenotes{S/M/L width multipliers are $1/1.5/2$. The $2\times$ preset includes an additional fine-resolution stage. S/M/L denote small/medium/large width scales.}
\end{table*}

\subsection{Joint target-spacing and stem-stride planning}
\label{sec:joint_planner}
Early downsampling reduces the spatial positions processed throughout the encoder and decoder. An isotropic stride of two reduces a divisible 3D patch to one-eighth of its voxel count, but preserves its anisotropy. We instead allow larger strides along finely sampled axes and smaller strides along coarse axes.

Let $t_i$ be the resampling target spacing and $s_i^{(0)}$ the stem stride on axis $i$. The post-stem feature spacing is
\begin{equation}
	h_i=t_i s_i^{(0)}.
	\label{eq:post_stem_spacing}
\end{equation}
The planner aims to bring these spacings into approximate agreement. Given acquisition-spacing percentiles $a_i^{(p)}$ and maximum stride $s_{\max}\geq2$, it takes the smallest median spacing as its reference axis:
\begin{equation}
	r=\min_i a_i^{(50)}, \qquad h_{\mathrm{ref}}=r s_{\max}.
	\label{eq:planner_reference}
\end{equation}
That axis keeps its median spacing and receives the largest permitted stride.

This reference separates two cases. For an axis sampled more finely than $h_{\mathrm{ref}}$, the stem can move its feature spacing toward the reference by downsampling. For an axis already coarser than $h_{\mathrm{ref}}$, no permitted stride can make it finer. The planner can only address that case by changing target spacing, within the bound described below.

\paragraph{Choosing target spacing.}
We initialize each $t_i$ to its median acquisition spacing. If $t_i\leq h_{\mathrm{ref}}$, we retain it: the stem can increase the feature spacing toward the reference. If $t_i>h_{\mathrm{ref}}$, even stride one leaves the axis too coarse. We then step down from the 45th to the 25th percentile in steps of five percentile points, accepting candidates that remain at least $h_{\mathrm{ref}}$. At the first candidate below the reference, we retain the preceding value; if none crosses, we use the 25th percentile. This bound limits the shift toward finer acquisitions and the interpolation required for coarsely acquired scans.

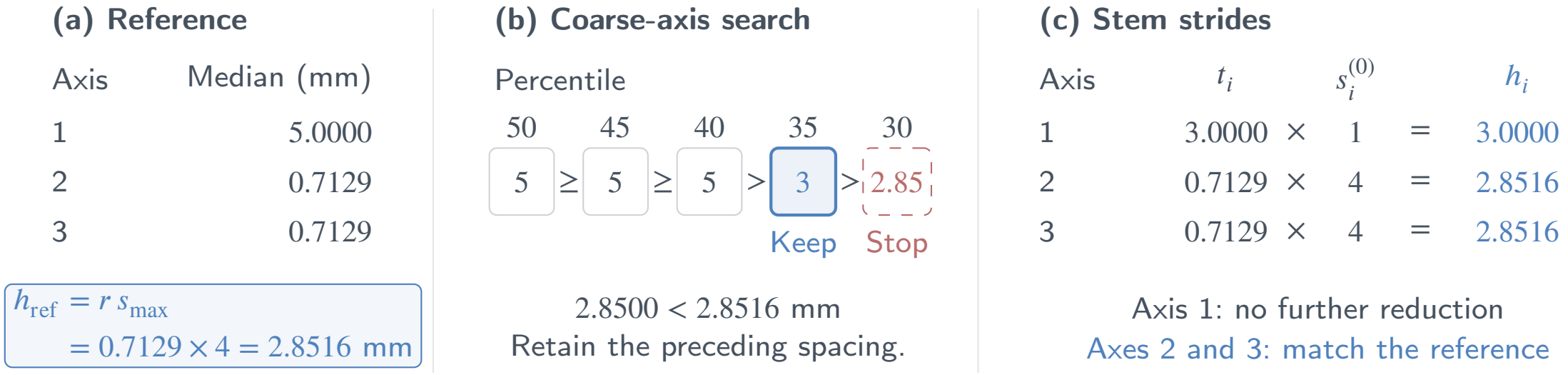
\begin{figure*}[pos=tp]
	\centering
	\definecolor{PlannerBlue}{HTML}{4F81BD}
	\definecolor{PlannerRed}{HTML}{B96C6C}
	\definecolor{PlannerInk}{HTML}{46515E}
	\begin{tikzpicture}[
			x=1cm,y=1cm,font=\sffamily\fontsize{8}{9.5}\selectfont,text=PlannerInk,
			title/.style={anchor=west,font=\sffamily\fontsize{8}{9.5}\selectfont\bfseries},
			small/.style={font=\sffamily\fontsize{8}{9.5}\selectfont},
			flow/.style={draw=PlannerInk!65,line width=0.55pt},
			card/.style={draw=PlannerInk!25,rounded corners=2pt,
					minimum width=0.60cm,minimum height=0.62cm,inner sep=2pt},
			selected/.style={card,draw=PlannerBlue,fill=PlannerBlue!10,
					text=PlannerBlue,line width=0.8pt},
			rejected/.style={card,draw=PlannerRed,dashed,text=PlannerRed}
		]
		\node[title] at (0,0) {(a) Reference};
		\node[title] at (4.1,0) {(b) Coarse-axis search};
		\node[title] at (9.15,0) {(c) Stem strides};
		\draw[PlannerInk!15] (3.65,0.12) -- (3.65,-3.25);
		\draw[PlannerInk!15] (8.7,0.12) -- (8.7,-3.25);

		\node[small,anchor=west] at (0,-0.53) {Axis};
		\node[small,anchor=east] at (3.2,-0.53) {Median (mm)};
		\foreach \name/\value/\yy in {
				1/5.0000/-1.02,
				2/0.7129/-1.48,
				3/0.7129/-1.94}
			{
				\node[anchor=west] at (0,\yy) {\name};
				\node[anchor=east] at (3.2,\yy) {$\value$};
			}
		\draw[PlannerBlue,rounded corners=2pt,fill=PlannerBlue!7]
		(-0.32,-2.43) rectangle (3.54,-3.20);
		\node[small,text=PlannerBlue] at (1.61,-2.815)
		{$\begin{aligned}
					h_{\mathrm{ref}} & = r\,s_{\max}                      \\
					                 & = 0.7129\times4 = 2.8516\text{ mm}
				\end{aligned}$};

		\node[small,anchor=west] at (4.1,-0.53) {Percentile};
		\foreach \xx/\pp/\vv in {4.47/50/5,5.34/45/5,6.21/40/5}
			{
				\node[small] at (\xx,-0.97) {$\pp$};
				\node[card] at (\xx,-1.48) {$\vv$};
			}
		\node[small] at (7.08,-0.97) {$35$};
		\node[selected] (keep) at (7.08,-1.48) {$3$};
		\node[small] at (7.95,-0.97) {$30$};
		\node[rejected] (stop) at (7.95,-1.48) {$2.85$};
		\foreach \xx/\relation in {4.86/\geq,5.73/\geq,6.60/>,7.47/>}
		\node[small] at (\xx+0.05,-1.48) {$\relation$};
		\node[small,text=PlannerBlue] at (7.08,-2.06) {Keep};
		\node[small,text=PlannerRed] at (7.95,-2.06) {Stop};
		\node[small] at (6.2,-2.65) {$2.8500 < 2.8516$ mm};
		\node[small] at (6.2,-3.02) {Retain the preceding spacing.};

		\node[small,anchor=west] at (9.15,-0.53) {Axis};
		\node[small] at (11.0,-0.53) {$t_i$};
		\node[small] at (12.2,-0.53) {$s^{(0)}_i$};
		\node[small,text=PlannerBlue] at (13.7,-0.53) {$h_i$};
		\foreach \name/\tt/\ss/\hh/\yy in {
				1/3.0000/1/3.0000/-1.02,
				2/0.7129/4/2.8516/-1.48,
				3/0.7129/4/2.8516/-1.94}
			{
				\node[anchor=west] at (9.15,\yy) {\name};
				\node at (11.0,\yy) {$\tt$};
				\node[small] at (11.65,\yy) {$\times$};
				\node at (12.2,\yy) {$\ss$};
				\node[small] at (12.8,\yy) {$=$};
				\node[text=PlannerBlue] at (13.7,\yy) {$\hh$};
			}
		\node[small] at (11.85,-2.65) {Axis 1: no further reduction};
		\node[small,text=PlannerBlue] at (11.85,-3.02) {Axes 2 and 3: match the reference};
	\end{tikzpicture}
	\caption{Joint target-spacing and stem-stride planning for AMOS 2022, combining computed tomography (CT) and magnetic resonance imaging (MRI). The maximum permitted stem stride is $s_{\max}=4$. All spacings are in mm. (a) The smallest median acquisition spacing $r$ sets the post-stem reference $h_{\mathrm{ref}}=r s_{\max}$. (b) The coarse-axis search retains the 35th-percentile spacing because the next candidate falls below the reference. (c) Each target spacing $t_i$ is multiplied by the chosen integer stem stride $s_i^{(0)}$ to obtain post-stem spacing $h_i$ on axis $i$. OpenAI Codex (GPT 6 Astra and GPT 6.1 Sol) assisted with generating and editing the TikZ code from author-provided planner outputs. The authors verified the rendered figure.}
	\label{fig:joint_planner_amos}
\end{figure*}

\paragraph{Choosing stem strides.}
With target spacing fixed, we choose an integer stride that minimizes the proportional difference from the reference:
\begin{equation}
	s_i^{(0)}=\argmin_{c\in\{1,\ldots,s_{\max}\}}
	\max\!\left(\frac{t_i c}{h_{\mathrm{ref}}},\frac{h_{\mathrm{ref}}}{t_i c}\right).
	\label{eq:planned_stem_stride}
\end{equation}
The criterion treats twice and half the reference spacing equally; ties favor the smaller stride. An axis that remains coarser than the reference receives stride one. Integer strides and bounded resampling mean that the feature grid can remain anisotropic. \Cref{fig:joint_planner_amos} illustrates the decisions on AMOS 2022~\citep{jiAMOSLargeScaleAbdominal2022}.

In this example, the finest median spacing is approximately 0.713 mm, so $s_{\max}=4$ gives a reference near 2.852 mm. The coarse-axis search retains 3 mm: its next candidate, 2.85 mm, falls just below the reference. The resulting strides $(1,4,4)$ leave the coarse axis unreduced while bringing the other two feature spacings close to it.

\paragraph{Stem and output-head geometry.}
For stem stride $s_i^{(0)}$ along axis $i$, we use kernel size and padding
\begin{equation}
	k_i = \max(3,2s^{(0)}_i-1), \qquad
	p_i = \left\lfloor\frac{k_i}{2}\right\rfloor.
	\label{eq:stem_geometry}
\end{equation}
Larger strides therefore receive larger kernels, while stride-one axes retain spatial filtering. After the stem, each encoder transition downsamples by two along every axis, preserving the ratios of the post-stem spacings. The transposed-convolution head uses the stem's kernel size, stride, and padding, with output padding
\begin{equation}
	o_i = s^{(0)}_i-1.
	\label{eq:head_output_padding}
\end{equation}
For patches divisible by the cumulative network stride, this restores the resampled input dimensions. Changing $s_{\max}$ can therefore change both preprocessing and architecture.

\subsection{Patch size and training-budget allocation}
\label{sec:training_budget}
We vary patch size through a single patch size multiplier (PSM), denoted $q$. The patch needs a shape suited to the dataset and dimensions compatible with the network's downsampling. We first use physical extent to guide the proportions. If $m_i$ is the median resampled image size, then $m_i t_i$ is its extent along axis $i$, and
\begin{equation}
	A_i=\frac{m_i t_i}{\min_j(m_j t_j)}
	\label{eq:patch_aspect_summary}
\end{equation}
gives each extent relative to the shortest. An axis with $A_i=2$ spans twice that physical distance.

Next, each patch dimension must be divisible by the cumulative stride to give an integer size at the bottleneck. For $L$ encoder stages, the required multiple is $u_i=s_i^{(0)}2^{L-1}$. We call $u_i$ a patch unit: adding one unit adds one position at the bottleneck. Its physical length is $u_i t_i=2^{L-1}h_i$, so the units are approximately equal in physical length when the planner has brought the post-stem spacings close together.

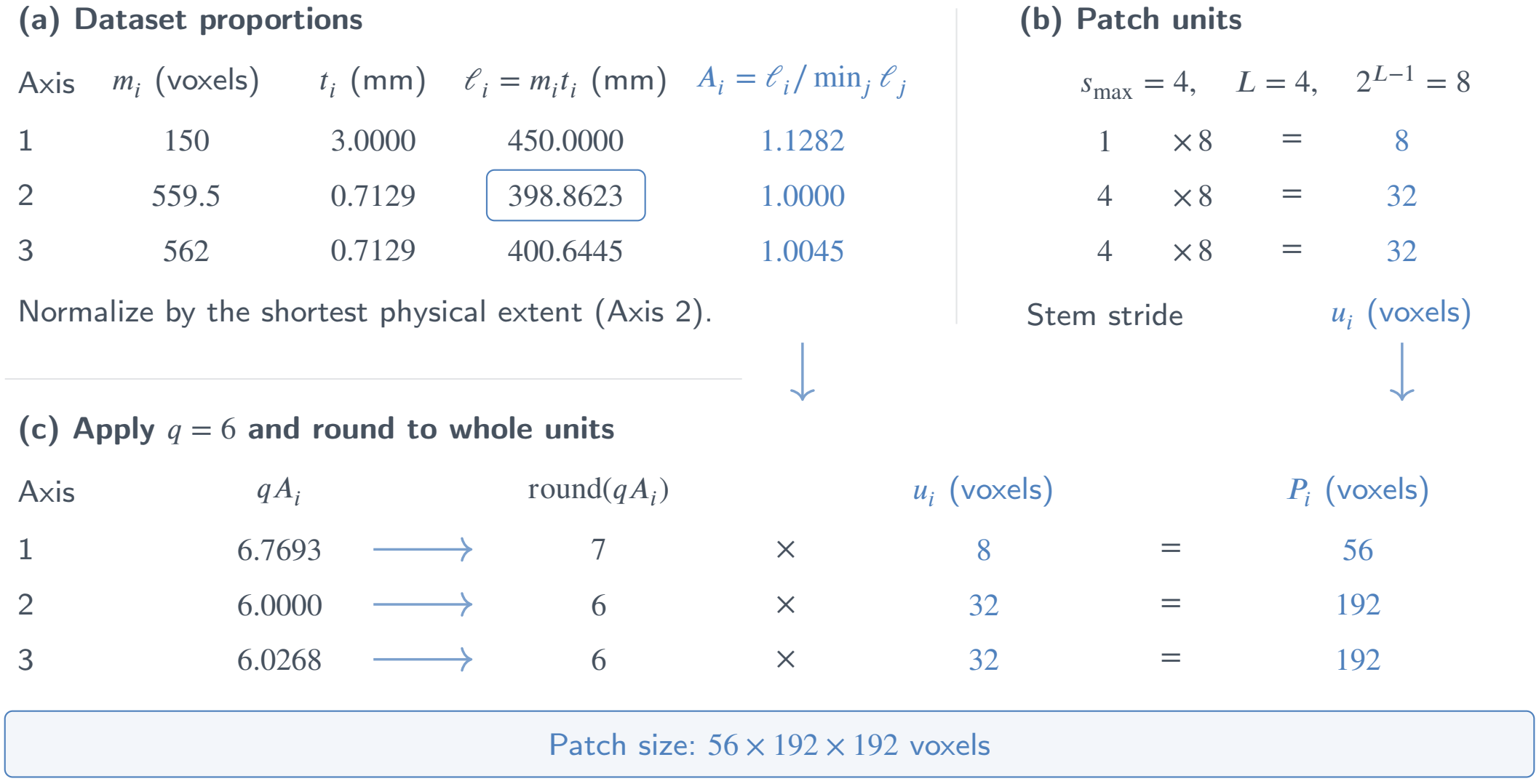
\begin{figure*}[pos=tp]
	\centering
	\definecolor{PlannerBlue}{HTML}{4F81BD}
	\definecolor{PlannerInk}{HTML}{46515E}
	\begin{tikzpicture}[
			x=1cm,y=1cm,font=\sffamily\fontsize{8}{9.5}\selectfont,text=PlannerInk,
			title/.style={anchor=west,font=\sffamily\fontsize{8}{9.5}\selectfont\bfseries},
			small/.style={font=\sffamily\fontsize{8}{9.5}\selectfont},
			flow/.style={->,draw=PlannerBlue!75,line width=0.65pt}
		]
		\node[title] at (0,0) {(a) Dataset proportions};
		\node[title] at (9.1,0) {(b) Patch units};
		\draw[PlannerInk!15] (8.65,0.12) -- (8.65,-2.75);
		\node[small,anchor=west] at (0,-0.55) {Axis};
		\node[small] at (1.65,-0.55) {$m_i$ (voxels)};
		\node[small] at (3.35,-0.55) {$t_i$ (mm)};
		\node[small] at (5.1,-0.55) {$\ell_i=m_it_i$ (mm)};
		\node[small,text=PlannerBlue] at (7.25,-0.55)
		{$A_i=\ell_i/\min_j\ell_j$};
		\foreach \name/\mm/\tt/\ell/\aa/\yy in {
				1/150/3.0000/450.0000/1.1282/-1.08,
				2/559.5/0.7129/398.8623/1.0000/-1.58,
				3/562/0.7129/400.6445/1.0045/-2.08}
			{
				\node[anchor=west] at (0,\yy) {\name};
				\node at (1.65,\yy) {$\mm$};
				\node at (3.35,\yy) {$\tt$};
				\node at (5.1,\yy) {$\ell$};
				\node[text=PlannerBlue] at (7.25,\yy) {$\aa$};
			}
		\draw[PlannerBlue,rounded corners=2pt]
		(4.38,-1.81) rectangle (5.82,-1.35);
		\node[small,anchor=west] at (0,-2.66)
		{Normalize by the shortest physical extent (Axis 2).};

		\node[small] at (11.55,-0.55)
		{$s_{\max}=4,\quad L=4,\quad 2^{L-1}=8$};
		\foreach \ss/\uu/\yy in {1/8/-1.08,4/32/-1.58,4/32/-2.08}
			{
				\node at (10.0,\yy) {$\ss$};
				\node[small] at (10.8,\yy) {$\times\,8$};
				\node[small] at (11.7,\yy) {$=$};
				\node[text=PlannerBlue] at (12.7,\yy) {$\uu$};
			}
		\node[small] at (10.0,-2.66) {Stem stride};
		\node[small,text=PlannerBlue] at (12.7,-2.66) {$u_i$ (voxels)};

		\draw[flow] (7.25,-2.92) -- (7.25,-3.45);
		\draw[flow] (12.7,-2.92) -- (12.7,-3.45);
		\draw[PlannerInk!15] (0,-3.25) -- (6.7,-3.25);
		\node[title] at (0,-3.72) {(c) Apply $q=6$ and round to whole units};
		\node[small,anchor=west] at (0,-4.27) {Axis};
		\node[small] at (2.5,-4.27) {$qA_i$};
		\node[small] at (5.4,-4.27) {$\operatorname{round}(qA_i)$};
		\node[small,text=PlannerBlue] at (8.9,-4.27) {$u_i$ (voxels)};
		\node[small,text=PlannerBlue] at (12.3,-4.27) {$P_i$ (voxels)};
		\foreach \name/\scaled/\count/\unit/\patch/\yy in {
				1/6.7693/7/8/56/-4.80,
				2/6.0000/6/32/192/-5.30,
				3/6.0268/6/32/192/-5.80}
			{
				\node[anchor=west] at (0,\yy) {\name};
				\node at (2.5,\yy) {$\scaled$};
				\draw[flow] (3.35,\yy) -- (4.25,\yy);
				\node at (5.4,\yy) {$\count$};
				\node[small] at (7.1,\yy) {$\times$};
				\node[text=PlannerBlue] at (8.9,\yy) {$\unit$};
				\node[small] at (10.6,\yy) {$=$};
				\node[text=PlannerBlue] at (12.3,\yy) {$\patch$};
			}
		\node[draw=PlannerBlue,fill=PlannerBlue!7,rounded corners=2pt,
			text=PlannerBlue,minimum width=13.9cm,minimum height=0.6cm]
		at (6.95,-6.57) {Patch size: $56\times192\times192$ voxels};
	\end{tikzpicture}
	\caption{Patch-size construction for AMOS 2022. Here $s_{\max}=4$ is the maximum stem stride, $L=4$ the encoder stage count, and $q=6$ the patch size multiplier. (a) Median resampled dimensions $m_i$ and target spacings $t_i$ give physical extents $\ell_i=m_it_i$ on axis $i$ and aspect ratios $A_i=\ell_i/\min_j\ell_j$. The fractional median is retained during planning. (b) Stem strides $s_i^{(0)}$ and $L-1$ subsequent stride-two reductions give patch units $u_i=s_i^{(0)}2^{L-1}$. (c) Multiplying $A_i$ by $q$, rounding to whole units, and multiplying by $u_i$ gives patch dimensions $P_i$ in voxels. Displayed values are rounded; calculations use full precision. OpenAI Codex (GPT 6 Astra and GPT 6.1 Sol) assisted with generating and editing the TikZ code from author-provided planner outputs. The authors verified the rendered figure.}
	\label{fig:patch_planner_amos}
\end{figure*}

We assign approximately $qA_i$ units along each axis, rounding to whole units before converting back to voxels:
\begin{equation}
	P_i(q)=u_i\max\!\left(1,\operatorname{round}(qA_i)\right).
	\label{eq:patch_size_summary}
\end{equation}
Increasing $q$ therefore provides more context while preserving network-compatible dimensions. Physical proportions remain approximate because of rounding and any residual anisotropy. We retain unrounded aspect ratios until after multiplication by $q$. \Cref{fig:patch_planner_amos} works through AMOS 2022. With $s_{\max}=4$, four encoder stages, and stem strides $(1,4,4)$, the patch units are $(8,32,32)$ voxels. At $q=6$, the rounded unit counts are $(7,6,6)$, giving a $56\times192\times192$ patch.

To compare larger patches with more updates, we approximately match cumulative voxel exposure:
\begin{equation}
	Q=NBV,\qquad V=\prod_i P_i,
	\label{eq:exposure_summary}
\end{equation}
where $N$ is the number of updates and $B$ the batch size. At fixed $B$, a larger patch requires proportionally fewer updates to preserve $Q$. We use actual patch volumes because rounding can change their ratios. For a fixed convolutional architecture, exposure approximately matches arithmetic cost, but hardware utilization and data-pipeline overhead can change elapsed time. The experiments therefore assess execution separately.

This comparison holds the amount of processed voxel data approximately fixed while changing how it is presented: larger contexts in fewer updates, or smaller contexts in more updates. During sliding-window inference, larger patches can instead reduce the number of windows needed to cover an image. Their training-time cost should therefore not be taken as a direct measure of their effect on full-volume inference.

\subsection{Dynamic convolutions}
\label{sec:dynamic_convolutions}
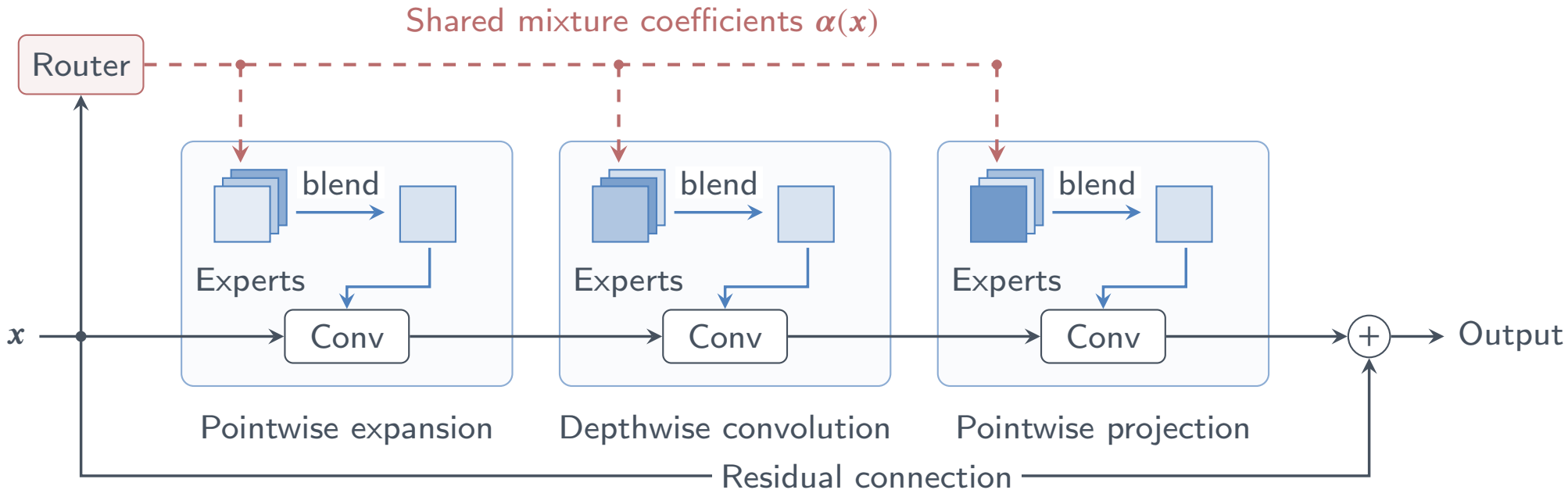
\begin{figure*}[pos=tp]
	\centering
	\definecolor{DynBlue}{HTML}{4F81BD}
	\definecolor{DynRed}{HTML}{B96C6C}
	\definecolor{DynInk}{HTML}{46515E}
	\begin{tikzpicture}[
			x=1cm,y=1cm,font=\sffamily\footnotesize,text=DynInk,
			title/.style={anchor=west,font=\sffamily\small\bfseries},
			flow/.style={->,>=stealth,draw=DynInk,line width=0.65pt},
			param/.style={->,>=stealth,draw=DynBlue,line width=0.65pt},
			routing/.style={->,>=stealth,draw=DynRed,dashed,line width=0.8pt},
			op/.style={draw=DynInk,fill=white,rounded corners=2pt,
					minimum width=1.05cm,minimum height=0.45cm},
			note/.style={align=center}
		]
		\node (input) at (0.2,0) {$\boldsymbol{x}$};
		\coordinate (branch) at (0.75,0);
		\node[draw=DynRed,fill=DynRed!9,rounded corners=2pt,
			minimum height=0.5cm] (router) at (0.75,2.3) {Router};
		\draw[flow] (branch) -- (router.south);
		\fill[DynInk] (branch) circle (1.3pt);
		\draw[DynRed,dashed,line width=0.8pt] (router.east) -- (8.5,2.3);
		\node[text=DynRed,anchor=south] at (5.5,2.42)
		{Shared mixture coefficients $\boldsymbol{\alpha}(\boldsymbol{x})$};
		\foreach \xx/\name/\col/\id/\backshade/\midshade/\frontshade in {3.0/Pointwise expansion/DynBlue/A/65/40/15,6.2/Depthwise convolution/DynBlue/B/25/75/45,9.4/Pointwise projection/DynBlue/C/50/20/80} {
				\draw[\col!65,fill=\col!3,rounded corners=3pt]
				(\xx-1.4,-0.42) rectangle (\xx+1.4,1.65);
				\foreach \offset/\expertshade in {0.14/\backshade,0.07/\midshade,0/\frontshade} {
						\draw[\col,fill=DynBlue!\expertshade] (\xx-1.12+\offset,0.8+\offset)
						rectangle (\xx-0.65+\offset,1.27+\offset);
					}
				\node[anchor=north] at (\xx-0.82,0.7) {Experts};
				\draw[param] (\xx-0.43,1.05) -- (\xx+0.32,1.05);
				\node[fill=white,inner sep=1pt] at (\xx-0.05,1.3) {blend};
				\draw[\col,fill=\col!22] (\xx+0.45,0.8) rectangle (\xx+0.92,1.27);
				\node[op] (conv\id) at (\xx,0) {Conv};
				\draw[param] (\xx+0.7,0.75) -- (\xx+0.7,0.42) -- (\xx,0.42) -- (conv\id.north);
				\draw[routing] (\xx-0.9,2.3) -- (\xx-0.9,1.47);
				\fill[DynRed] (\xx-0.9,2.3) circle (1.2pt);
				\node[anchor=north] at (\xx,-0.55) {\name};
			}
		\node[draw=DynInk,circle,inner sep=1pt] (add) at (11.65,0) {$+$};
		\node (output) at (12.85,0) {Output};
		\draw[flow] (input) -- (convA);
		\draw[flow] (convA) -- (convB);
		\draw[flow] (convB) -- (convC);
		\draw[flow] (convC) -- (add);
		\draw[flow] (add) -- (output);
		\draw[flow] (branch) -- (0.75,-1.18) -- (11.65,-1.18) -- (add.south);
		\node[fill=white,inner sep=2pt] at (7.4,-1.18) {Residual connection};
	\end{tikzpicture}
	\caption{Shared routing with separate kernel construction. The router reads the block input $\boldsymbol{x}$ and predicts mixture coefficients $\boldsymbol{\alpha}(\boldsymbol{x})$ shared by its dynamic layers. Each layer has its own expert bank and applies the blended kernel at every spatial position. Conv denotes convolution. Normalization, activation, and biases are omitted. OpenAI Codex (GPT 6 Astra and GPT 6.1 Sol) assisted with generating and editing the TikZ code from author-provided specifications. The authors verified the rendered figure.}
	\label{fig:dynamic_block}
\end{figure*}

Dynamic convolution increases parameter capacity by combining a bank of $E$ learned kernels into one effective kernel per sample~\citep{chenDynamicConvolutionAttention2020,yangCondConvConditionallyParameterized2019}. Our router reads the block input $\boldsymbol{x}$ once and supplies coefficients $\alpha_e(\boldsymbol{x})$ to all dynamically replaced layers. Each layer $\ell$ retains its own expert bank:
\begin{equation}
	\widetilde{\boldsymbol{W}}_\ell(\boldsymbol{x})=\sum_{e=1}^{E}\alpha_e(\boldsymbol{x})\boldsymbol{W}_{\ell,e}.
	\label{eq:dynamic_kernel_mixture}
\end{equation}
Biases, when present, are blended in the same way. Each sample's resulting kernel is applied across its spatial positions (\cref{fig:dynamic_block}). The mixture is dense, allowing gradients through all experts.

Convolution is linear in its weights, so blending kernels before convolution gives the same result as blending their convolution outputs. This permits one effective convolution per sample instead of a separate convolution for every expert.

\paragraph{Parameter storage and arithmetic.}
For layer $\ell$ with $g_\ell$ convolution groups, one expert contains
\begin{equation}
	p_\ell
	=\frac{C_{\ell,\mathrm{in}}C_{\ell,\mathrm{out}}}{g_\ell}
	\prod_{i=1}^{3}k_{\ell,i},
	\label{eq:dynamic_expert_size}
\end{equation}
kernel weights and $b_\ell$ biases. Replacing layers $\mathcal D$ with $E$ experts multiplies their parameter count by $E$, with router parameters added separately. Applying the blended kernel still takes approximately $V_\ell p_\ell$ multiply--accumulate operations (MACs) for $V_\ell$ output positions. For router input width $C_R$, kernel volume $\kappa_R$, and output volume $V_R$, the leading extra work per sample is
\begin{equation}
	\underbrace{V_R\kappa_R C_R E}_{\text{router projection}}
	+\underbrace{E\sum_{\ell\in\mathcal{D}}(p_\ell+b_\ell)}_{\text{parameter blending}}.
	\label{eq:dynamic_conv_cost}
\end{equation}
The router is counted once per block; projection bias additions, activation, pooling, and normalization are omitted. Blending happens once per sample, so adding experts does not multiply the spatial convolution cost. Routing still processes a spatial grid, making its kernel size and stride relevant to the overhead.

\paragraph{Preserving information for routing.}
\label{pg:router_design}
Applying global average pooling (GAP) first can prevent the router from distinguishing samples in our IB/IN backbone. For a channel normalized over its spatial positions,
\begin{equation}
	\operatorname{GAP}\!\left(\operatorname{IN}(\boldsymbol{x})_c\right)=\beta_c^{\mathrm{IN}},
	\label{eq:in_gap}
\end{equation}
where $\beta_c^{\mathrm{IN}}$ is the learned affine shift. The convolution--normalization stem establishes this fixed mean; residual branches ending in IN add fixed means, and stage transitions establish new ones. A router that averages these block inputs therefore loses the sample-dependent information still present in their spatial features.

We instead project spatial features to $E$ channels using a standard convolution and apply a nonlinearity before pooling. The pooled responses can then depend on the distribution of spatial features, rather than only their channel means. The projection's kernel size controls its local context, while its stride controls how many positions it evaluates.

\paragraph{Router activations and operation order.}\label{sec:router_order}
We test sigmoid, square-root softplus, and softmax over experts. Sigmoid and square-root-softplus scores are divided by their sum over experts, either before or after global average pooling (GAP). Softmax already includes this normalization. All five sequences produce nonnegative coefficients summing to one (\cref{tab:router_variants}).

P denotes pooling and N denotes expert normalization; Sig and RSP abbreviate Sigmoid and RootSoftplus. The projection weights and biases start at zero, giving a uniform initial mixture. The Softmax variant divides logits by a temperature that decreases linearly from 30 to 1 over epoch indices 0--25, then stays at 1. Sigmoid uses temperature 1.

CondConv motivates sigmoid scores, while Dynamic Convolution motivates softmax and temperature annealing~\citep{chenDynamicConvolutionAttention2020,yangCondConvConditionallyParameterized2019}. Our sigmoid variants also normalize scores over experts, so their coefficients differ from CondConv's independent coefficients. The square-root-softplus transformation comes from the DeepSeek-V4 router~\citep{deepseek-aiDeepSeekV4HighlyEfficient2026}; we use it for a dense mixture without top-$k$ selection. Both pooling orders proved unstable in our experiments (Supplementary \cref{sup:dynamic_design_details}).

\begin{table*}[pos=tp]
	\centering
	\caption{Router variants: score transformation, order of spatial pooling and expert normalization, and spatial aggregation rule.}
	\label{tab:router_variants}
	\begingroup
	\small
	\renewcommand{\arraystretch}{1.2}
	\begin{tabular*}{\linewidth}{@{\extracolsep{\fill}}lll@{}}
		\toprule
		Router & Order after projection & Spatial contributions \\
		\midrule
		Sigmoid-PN & Sigmoid $\rightarrow$ P $\rightarrow$ N & Response-weighted \\
		Sigmoid-NP & Sigmoid $\rightarrow$ N $\rightarrow$ P & Equal \\
		\addlinespace
		RootSoftplus-PN & $\sqrt{\mathrm{Softplus}}$ $\rightarrow$ P $\rightarrow$ N & Response-weighted \\
		RootSoftplus-NP & $\sqrt{\mathrm{Softplus}}$ $\rightarrow$ N $\rightarrow$ P & Equal \\
		\addlinespace
		Softmax & Softmax $\rightarrow$ P & Equal \\
		\bottomrule
	\end{tabular*}
	\par\smallskip
	\begin{minipage}{\linewidth}
		\footnotesize
		All sequences begin with a convolutional projection, omitted here.
		P averages over spatial positions (GAP); N divides scores by their
		sum over experts, at each position before GAP or on the pooled scores
		after GAP. Softmax includes expert normalization and uses temperature
		annealing as specified above.
		Equal contributions give each router-grid position the same total
		weight; response-weighted contributions are proportional to each
		position's sum of positive expert scores.
	\end{minipage}
	\endgroup
\end{table*}

The order changes how spatial positions contribute. Let $a_{v,e}>0$ be the transformed score for expert $e$ at router-grid position $v\in\Omega_R$. Normalizing before pooling gives

\begin{equation}
	\alpha_e^{\mathrm{equal}}
	=\frac{1}{|\Omega_R|}\sum_{v\in\Omega_R}
	\frac{a_{v,e}}{\sum_{j=1}^{E}a_{v,j}}.
	\label{eq:equal_vote_router}
\end{equation}

Each position contributes the same total weight. Softmax followed by GAP has this structure too. Pooling before normalization gives

\begin{equation}
	\alpha_e^{\mathrm{weighted}}
	=\frac{\sum_{v\in\Omega_R}a_{v,e}}
	{\sum_{v\in\Omega_R}\sum_{j=1}^{E}a_{v,j}}.
	\label{eq:weighted_vote_router}
\end{equation}

Positions with larger sums of positive scores now contribute more. This is the rule used by the selected Sig-PN router.

The selected router uses a kernel-3, stride-2 projection and four experts. It remains patch-level even though its projection processes local spatial information. We replace pointwise and depthwise convolutions in encoder stages after the highest-resolution stage.

\paragraph{Execution backends.}\label{sec:dynamic_backends}
Our PyTorch implementation \citep{paszkePyTorchImperativeStyle2019} blends each sample's expert parameters before applying its convolution. We compare three ways to execute these sample-specific kernels:
\begin{itemize}
	\item \texttt{bag} (batch-as-group) folds the batch into the channel dimension and multiplies the convolution group count by the batch size.
	\item \texttt{vmap} maps convolution over paired samples and effective kernels.
	\item \texttt{bmm} expresses unstrided pointwise convolution as batched matrix multiplication with spatially flattened features.
\end{itemize}
The \texttt{naive} reference instead applies every expert and mixes their outputs. These paths implement the same weighted convolution but have different execution costs. The selected implementation uses \texttt{bmm} for pointwise layers and \texttt{bag} for depthwise layers; measurements and the selection rationale are in Supplementary \cref{sup:dynamic_backend_details}.

Routing and blending still add work; the experiments examine whether the added capacity justifies this overhead.

\paragraph{Figure preparation.}
The examples in \cref{fig:joint_planner_amos,fig:patch_planner_amos} use numerical values from planner outputs and the calculations in \cref{sec:joint_planner,sec:training_budget}. The TikZ source records the displayed values and drawing instructions and is included in the manuscript source.
OpenAI Codex (GPT-6 Astra and GPT-6.1 Sol) helped draft and edit the TikZ code for these two examples, and the authors checked the rendered values against the original planner outputs.
OpenAI Codex (GPT-6.1 Sol) helped write the plotting script for \cref{fig:segmentation_examples}. The script creates error overlays by comparing the reference labels and saved out-of-fold prediction masks voxel by voxel on windowed CT and MR slices, using the same display settings for all models within each case.

%% file: src/main/experiments.tex
\section{Experiments}
\label{sec:experiments}
We develop the method through sequential comparisons on KiTS 2023, then evaluate four configurations across abdominal and brain-tumor datasets. Each development comparison retains preceding choices unless explicitly varied. Decisions consider mean Dice, parameter count, execution cost, and practical training constraints; we state which consideration motivates each choice. Table emphasis identifies numerical extrema at the reported precision, including ties, and does not indicate statistical significance.

\subsection{Development setup and evaluation protocol}
\label{sec:development_setup}
\label{sec:ablation_studies}
\label{pg:evaluation_dataset}
\label{pg:evaluation_protocol}
\label{pg:training_and_inference_protocol}
KiTS 2023 contains 489 training cases~\citep{heller2023KidneyKidney2023}. It showed useful variation between methods in \emph{nnU-Net Revisited}~\citep{isenseeNnUNetRevisitedCall2024}; our analysis of cross-dataset ranking agreement further supports its use as a development proxy, particularly for abdominal tasks (Supplementary \cref{sup:kits_proxy_analysis}). Its subsequent benchmark result is consequently not an independent test of model selection.

\paragraph{Training and validation.}
We use nnU-Net's default split and random seed, with one run per fold and the final-epoch checkpoint. The five held-out folds contain 98, 98, 98, 98, and 97 cases. The default training and prediction settings are in \cref{tab:development_protocol}. We retain the standard nnU-Net augmentation and segmentation loss, and all development models use the $4\times$ spatial preset.

\begin{table*}[pos=tp]
    \centering
    \caption{Development training and prediction settings.}
    \label{tab:development_protocol}
    \small
    \begin{tabular*}{\linewidth}{@{\extracolsep{\fill}}p{0.29\linewidth}p{0.65\linewidth}@{}}
        \toprule
        Training budget    & 500 epochs, 250 optimizer updates per epoch, two patches per batch \\
        Optimizer          & AdamW~\citep{loshchilovDecoupledWeightDecay2018} with weight decay $10^{-3}$ \\
        Learning rate      & Five-epoch linear warm-up from $3\times10^{-5}$ to $3\times10^{-4}$, then cosine decay to $10^{-6}$ at the final epoch \\
        Validation         & Five folds, one run per fold, final-epoch checkpoint \\
        Deep supervision   & Disabled \\
        Prediction options & No TTA, ensembling, or postprocessing \\
        \bottomrule
    \end{tabular*}
    \tablenotes{Settings apply unless specified otherwise. TTA denotes test-time augmentation.}
\end{table*}

The three overlapping KiTS regions are kidney (labels $\{1,2,3\}$), masses ($\{2,3\}$), and tumor ($\{2\}$). Following the upstream nnU-Net evaluator, we omit cases where both the reference and predicted masks are empty for a given region. Let $\mathcal{I}_{f,r}$ be the set of remaining cases in fold $f$ for region $r$, and let $d_{f,n,r}$ be the Dice similarity coefficient (DSC) for case $n$ in that fold and region. We report
\begin{equation}
    \operatorname{DSC}_{\mathrm{model}}
    = \frac{1}{3}\sum_{r=1}^{3}
      \frac{1}{5}\sum_{f=1}^{5}
      \frac{1}{|\mathcal{I}_{f,r}|}\sum_{n\in\mathcal{I}_{f,r}}d_{f,n,r}.
    \label{eq:development_dsc}
\end{equation}
We average over eligible cases within each fold and give equal weight to the five folds and the foreground regions.

\paragraph{Resource measurements.}
We measure freshly initialized models on synthetic patches using an RTX 3090, FP16 autocast, compilation, and batch size two. Patch dimensions match each measured configuration. Each timed training step includes a forward pass, DiceCE loss, and scaled backward pass. The optimizer does not update the model. Inference time covers a patch-level forward pass without test-time augmentation (TTA). Deep supervision is disabled in both modes.

Times are means over 500 measured steps after 250 warm-up steps, timed with CUDA events. Reported SDs describe within-run step variation. Memory is the mean per-step peak from \texttt{torch.cuda.}\allowbreak\texttt{max\_memory\_allocated()}, in gibibytes (GiB; $1\,\mathrm{GiB}=2^{30}$ bytes); it excludes reserved memory and optimizer state and is not total process or device memory.

Compilation startup and capture, data loading, preparation, and augmentation are outside the measured loop. These measurements do not give complete training wall time or full-volume sliding-window inference time. Software and execution settings are in Supplementary \cref{sup:measurement_protocol}. Some configurations have resource measurements only, and reused segmentation results are not independent replications.

\subsection{Block design and normalization}
\label{sec:static_ablations}
\label{sec:block_design_ablation}
We first compare PMLP, IB, and PIB, each with IN, LN, or GN with 16 channels per group (GN-C16). All nine models use S width and PSM 6, giving $48\times192\times192$-voxel patches. IN gives the highest mean Dice within each family; IB/IN leads the fixed-width comparison at 84.49\% (\cref{tab:block_design_uib_results}, panel A).

\begin{table*}[pos=tp]
    \centering
    \caption{Block design and normalization on KiTS 2023.}
    \label{tab:block_design_uib_results}
    \label{tab:pmlp_vs_ib}
    \small
    \begin{tabular*}{\linewidth}{@{\extracolsep{\fill}}ccccccc@{}}
        \toprule
        Block & Norm   & Scale & Params (M) & DSC (\%)                                                                 & Train (ms) & Infer (ms) \\
        \midrule
        \multicolumn{7}{@{}l}{\textbf{A. Fixed-width comparison}}                                                                                \\
        \addlinespace
        PMLP  & IN     & S     & 5.770      & \makebox[7em][c]{\textbf{83.22}}                                         & 50.00      & 13.78      \\
        PMLP  & LN     & S     & 5.770      & \makebox[7em][c]{82.26}                                                  & 55.84      & 15.12      \\
        PMLP  & GN-C16 & S     & 5.770      & \makebox[7em][c]{82.77}                                                  & 55.46      & 14.60      \\
        \addlinespace
        IB    & IN     & S     & 6.019      & \makebox[7em][c]{\textbf{84.49}}                                         & 69.08      & 17.29      \\
        IB    & LN     & S     & 6.019      & \makebox[7em][c]{83.77}                                                  & 74.57      & 18.62      \\
        IB    & GN-C16 & S     & 6.019      & \makebox[7em][c]{84.18}                                                  & 71.35      & 18.24      \\
        \addlinespace
        PIB   & IN     & S     & 6.136      & \makebox[7em][c]{\textbf{84.11}}                                         & 91.22      & 23.01      \\
        PIB   & LN     & S     & 6.136      & \makebox[7em][c]{83.39}                                                  & 98.01      & 24.68      \\
        PIB   & GN-C16 & S     & 6.136      & \makebox[7em][c]{83.51}                                                  & 92.23      & 24.06      \\
        \addlinespace
        \midrule
        \multicolumn{7}{@{}l}{\textbf{B. Approximately compute-matched pairs}}                                                                   \\
        \addlinespace
        IB    & IN     & S     & 6.019      & \makebox[7em][c]{84.49}                                                  & 69.08      & 17.29      \\
        PMLP  & IN     & M     & 12.842     & \makebox[7em][c]{\textbf{84.91}\rlap{\,\textcolor{Black!60}{\scriptsize(+0.42)}}} & 76.27      & 20.69      \\
        \addlinespace
        IB    & IN     & M     & 13.215     & \makebox[7em][c]{85.20}                                                  & 102.53     & 26.06      \\
        PMLP  & IN     & L     & 22.706     & \makebox[7em][c]{\textbf{85.34}\rlap{\,\textcolor{Black!60}{\scriptsize(+0.14)}}} & 95.70      & 26.19      \\
        \bottomrule
    \end{tabular*}
\tablenotes{A: fixed S width. B: wider PMLP versus IB at approximately comparable execution costs. Parameters are millions; times are mean ms per batch of two under \cref{sec:development_setup}. Training includes loss and backward, without an optimizer update. IB-S is reused between panels. Bold marks the highest Dice within each block family in A and within each pair in B. Parenthesized gains in panel B are Dice percentage-point differences from the paired IB reference. M in Params (M) means one million parameters. PMLP: pre-depthwise multilayer perceptron; IB: inverted bottleneck; PIB: pre-depthwise IB. IN/LN/GN denote instance/layer/group normalization; GN-C16 uses 16 channels per group. S/M/L denote small/medium/large width scales.}
\end{table*}

The parameter counts are close, but execution costs differ substantially: the IN variants require 50.00, 69.08, and 91.22 ms per training step for PMLP, IB, and PIB. This motivates spending PMLP's lower execution cost on width. PMLP-M and PMLP-L achieve higher Dice than IB-S and IB-M, respectively, at approximately comparable costs (\cref{tab:pmlp_vs_ib}, panel B). The match is imperfect: PMLP-M is somewhat slower than IB-S, whereas PMLP-L has lower training-step time and nearly identical inference time to IB-M.

The larger pair illustrates why the comparison basis matters. PMLP-L reaches 85.34\% versus 85.20\% for IB-M and takes 95.70 versus 102.53 ms per training step. Their inference times are almost equal, at 26.19 and 26.06 ms. Thus, the fixed-width ranking does not by itself identify the best use of a runtime budget.

We retain IB/IN for parameter efficiency: the wider PMLP alternatives use 12.84M versus 6.02M parameters in the smaller pair and 22.71M versus 13.22M in the larger pair. Thus, this choice does not mean IB wins the comparison at similar runtime. Regional results and the full resource sweep are in Supplementary \cref{sup:block_design_details}.

\subsection{Patch size, training duration, and width}
\label{sec:patch_size_and_training_duration}
With IB/IN fixed, we compare $4\mathord{\times}\text{--}\mathrm{S}$ and $4\mathord{\times}\text{--}\mathrm{M}$ at PSM 4 and 6. Their patches contain $32\times128\times128$ and $48\times192\times192$ voxels, spanning approximately $96\times100\times100$ and $144\times150\times150$ mm. The smaller patches train for approximately 3.375 times as many epochs to match cumulative voxel exposure within each width (\cref{eq:exposure_summary}).

\begin{table*}[pos=tp]
    \centering
    \caption{Patch size and training duration on KiTS 2023.}
    \label{tab:training_durations}
    \label{tab:patch_sizes}
    \begingroup
    \small
    \setlength{\tabcolsep}{3pt}
    \begin{tabular}[t]{@{}cccc@{}}
        \toprule
        \multicolumn{4}{c}{\textbf{M}}                                                                               \\
        \midrule
        Exposure           & PSM & Epochs & DSC (\%)                                                                 \\
        \midrule
        \multirow{2}{*}{A} & 6   & 250    & \makebox[7em][c]{83.51}                                                  \\
                           & 4   & 844    & \makebox[7em][c]{\textbf{84.03}\rlap{\,\textcolor{Black!60}{\scriptsize(+0.52)}}} \\
        \addlinespace
        \multirow{2}{*}{B} & 6   & 500    & \makebox[7em][c]{85.20}                                                  \\
                           & 4   & 1688   & \makebox[7em][c]{\textbf{85.81}\rlap{\,\textcolor{Black!60}{\scriptsize(+0.61)}}} \\
        \addlinespace
        \multirow{2}{*}{C} & 6   & 1000   & \makebox[7em][c]{86.22}                                                  \\
                           & 4   & 3375   & \makebox[7em][c]{\textbf{86.26}\rlap{\,\textcolor{Black!60}{\scriptsize(+0.04)}}} \\
        \bottomrule
    \end{tabular}
    \hspace{1em}
    \begin{tabular}[t]{@{}c@{}}
        \toprule
        \textbf{M\ $-$\ S} \\
        \midrule
        $\Delta$DSC (pp)           \\
        \midrule
        $+0.76$            \\
        $+0.81$            \\
        \addlinespace
        $+0.71$            \\
        $+0.56$            \\
        \addlinespace
        $+0.46$            \\
        $-0.01$            \\
        \bottomrule
    \end{tabular}
    \hspace{1em}
    \begin{tabular}[t]{@{}cccc@{}}
        \toprule
        \multicolumn{4}{c}{\textbf{S}}                                                                               \\
        \midrule
        DSC (\%)                                                                 & Epochs & PSM & Exposure           \\
        \midrule
        \makebox[7em][c]{82.75}                                                  & 250    & 6   & \multirow{2}{*}{A} \\
        \makebox[7em][c]{\textbf{83.22}\rlap{\,\textcolor{Black!60}{\scriptsize(+0.47)}}} & 844    & 4   &                    \\
        \addlinespace
        \makebox[7em][c]{84.49}                                                  & 500    & 6   & \multirow{2}{*}{B} \\
        \makebox[7em][c]{\textbf{85.25}\rlap{\,\textcolor{Black!60}{\scriptsize(+0.76)}}} & 1688   & 4   &                    \\
        \addlinespace
        \makebox[7em][c]{85.76}                                                  & 1000   & 6   & \multirow{2}{*}{C} \\
        \makebox[7em][c]{\textbf{86.27}\rlap{\,\textcolor{Black!60}{\scriptsize(+0.51)}}} & 3375   & 4   &                    \\
        \bottomrule
    \end{tabular}
    \endgroup
\tablenotes{Each pair approximately matches cumulative voxel exposure within a width scale. Both widths use IB/IN and the $4\times$ spatial preset. Scores are overall mean Dice (\%). Faint deltas show the PSM 4 gain over PSM 6 within each exposure pair, in percentage points. The center column reports M minus S in percentage points for the corresponding row. The 500-epoch, multiplier-6 results reuse the IB/IN S and M models from the block-design comparison. Bold marks the higher Dice within each exposure pair and width. PSM denotes patch size multiplier; pp denotes percentage points. S and M are width scales, not parameter-count units. IB/IN denotes inverted bottleneck with instance normalization.}
\end{table*}

Smaller patches trained for longer give higher Dice in all six exposure-matched comparisons (\cref{tab:training_durations}), with gains of 0.47--0.76 points for S and 0.04--0.61 for M. The comparison changes context, update count, and learning-rate schedule duration together, so it does not isolate context alone.

Longer training also narrows the width gap. At PSM 6, M's advantage falls from 0.76 points after 250 epochs to 0.46 after 1000; at PSM 4, it falls from 0.81 to nearly zero. Additional training therefore recovers some of the smaller model's deficit, with a different remaining gap at each patch size.

Exposure matching does not give exact time matching. In a separate S-scale GPU sweep, increasing PSM from 4 to 6 raises volume 3.375-fold but training-step time about 3.05-fold. More importantly, the longer PSM-4 runs took longer in normal training: manual observation of utilization and per-epoch time indicated a data-preparation and delivery bottleneck. The synthetic sweep excludes that work and cannot quantify its contribution (Supplementary \cref{sup:patch_execution_details}).

The sweep also does not establish that larger patches improve GPU efficiency monotonically. Departures from volume-proportional timing vary across the tested multipliers. We therefore interpret the two observations separately: smaller patches make favorable use of the matched voxel exposure in these segmentation runs, while our practical pipeline makes that strategy slower to complete. The retained patch size reflects this implementation constraint.

\paragraph{Selected static baseline.}
\label{pg:selected_static_baseline}
We carry forward $4\mathord{\times}\text{--}\mathrm{S}$, IB/IN, PSM 6, and 500 epochs for dynamic development. IB/IN reflects the parameter-efficiency choice above; PSM 6 is a practical compromise for our training pipeline. S width and 500 epochs keep the next study affordable, rather than implying that more width or training is unhelpful. Complete patch-study results are in Supplementary \cref{sup:patch_duration_details}.

\subsection{Dynamic-convolution design and execution}
\label{sec:dynamic_ablations}
\label{sec:dynamic_execution_cost}
We now ask whether dynamic convolution can improve this baseline at modest additional cost. We start with four experts, a kernel-3/stride-2 router, and PW + DW replacement throughout the encoder. The comparisons proceed through routing, stage placement, layer selection, router geometry, and expert count.

\paragraph{Routing and placement.}
Of five router sequences, Sig-NP and both square-root-softplus variants exhibit repeated NaN losses and poor outcomes; detailed definitions and failure reporting are in \cref{sec:router_order} and Supplementary \cref{sup:dynamic_design_details}. The successfully evaluated Sig-PN variant reaches 85.47\% mean Dice versus 85.03\% for annealed softmax (\cref{tab:dynamic_design}, panel A).

Encoder replacement gives larger gains than decoder replacement (\cref{tab:dynamic_design}, panel B). Occasional decoder runs also encountered NaNs and were restarted; reported scores use completed runs, and failure rates were not systematically quantified. Omitting the highest-resolution encoder stage retains nearly identical Dice while reducing measured cost, so we retain that placement. Including DW as well as PW replacement then improves Dice from 85.22\% to 85.46\%, with little measured cost difference (\cref{tab:dynamic_design}, panel C).

These choices answer different questions. The router comparison asks whether the mixture can be learned reliably; the placement comparison asks where that capacity is useful; and the layer comparison asks whether spatial filters benefit in addition to channel mixing. Because each step retains the preceding choices, the results support the selected combination in this setting but do not measure all interactions among these factors.

\begin{table*}[pos=tp]
    \centering
    \caption{Sequential dynamic-convolution comparisons on KiTS.}
    \label{tab:dynamic_design}
    \label{tab:router_activation_ablations}
    \label{tab:moe_stage_ablation}
    \label{tab:moe_layer_ablation}
    \small
    \begin{tabular*}{\linewidth}{@{\extracolsep{\fill}}lrrrr@{}}
        \toprule
        Variant                                      & DSC (\%) & Params (M) & Train (ms) & Infer (ms) \\
        \midrule
        \multicolumn{5}{@{}l}{\textbf{A. Router activation and operation order}}                       \\
        Softmax                                      & 85.03    & 21.773     & 78.09      & 19.59      \\
        Sigmoid-PN$^{\dagger}$                       & \textbf{85.47}    & 21.773     & 79.66      & 19.57      \\
        \midrule
        \multicolumn{5}{@{}l}{\textbf{B. Stage placement}}                                             \\
        Encoder, all                                 & \textbf{85.47}    & 21.773     & 77.51      & 19.56      \\
        Encoder, omit highest resolution$^{\dagger}$ & 85.46    & 21.574     & 76.54      & 19.01      \\
        Decoder, all                                 & 84.58    & 8.469      & 71.10      & 18.37      \\
        Decoder, omit highest resolution             & 84.85    & 8.340      & 71.26      & 17.83      \\
        \midrule
        \multicolumn{5}{@{}l}{\textbf{C. Layers replaced per block}}                                   \\
        PW                                           & 85.22    & 20.688     & 74.29      & 19.01      \\
        PW + DW$^{\dagger}$                          & \textbf{85.46}    & 21.574     & 73.80      & 19.11      \\
        \bottomrule
    \end{tabular*}
\tablenotes{A dagger marks the retained choice. All use four experts and a kernel-3/stride-2 router. A uses PW + DW throughout the encoder; B retains Sigmoid-PN; C also omits the highest-resolution encoder stage. Times are mean ms per batch of two under \cref{sec:development_setup}. Repeated configurations reuse segmentation results; timings come from separate runs. Bold marks the highest Dice within each panel. M in Params (M) means one million parameters; PW/DW denote pointwise/depthwise convolution. DSC is the Dice similarity coefficient.}
\end{table*}

\begin{table*}[pos=tp]
    \centering
    \caption{Regional Dice (\%) for the dynamic-convolution design study.}
    \label{tab:dynamic_region_results}
    \small
    \begin{tabular*}{\linewidth}{@{\extracolsep{\fill}}lrrrr@{}}
        \toprule
        Variant            & Kidney & Masses & Tumor & Overall \\
        \midrule
        \multicolumn{5}{@{}l}{\textbf{Router activation}}      \\
        Softmax            & 96.05  & 81.70  & 77.34 & 85.03   \\
        Sigmoid-PN         & \textbf{96.15}  & \textbf{82.18}  & \textbf{78.09} & \textbf{85.47}   \\
        \midrule
        \multicolumn{5}{@{}l}{\textbf{Stage placement}}        \\
        Dec1+              & 96.14  & 81.16  & 76.43 & 84.58   \\
        Dec2+              & 96.12  & 81.53  & 76.90 & 84.85   \\
        Enc2+              & 96.12  & \textbf{82.24}  & 78.02 & 85.46   \\
        Enc1+              & \textbf{96.15}  & 82.18  & \textbf{78.09} & \textbf{85.47}   \\
        \midrule
        \multicolumn{5}{@{}l}{\textbf{Layer selection}}        \\
        PW                 & \textbf{96.13}  & 81.90  & 77.62 & 85.22   \\
        PW+DW              & 96.12  & \textbf{82.24}  & \textbf{78.02} & \textbf{85.46}   \\
        \midrule
        \multicolumn{5}{@{}l}{\textbf{Router geometry}}        \\
        Kernel 1, stride 1 & 96.09  & 81.54  & 77.38 & 85.00   \\
        Kernel 1, stride 2 & 96.10  & 82.15  & 77.96 & 85.40   \\
        Kernel 3, stride 1 & \textbf{96.25}  & \textbf{82.26}  & 77.84 & 85.45   \\
        Kernel 3, stride 2 & 96.12  & 82.24  & \textbf{78.02} & \textbf{85.46}   \\
        \midrule
        \multicolumn{5}{@{}l}{\textbf{Expert count}}           \\
        2                  & 96.10  & 81.33  & 76.72 & 84.72   \\
        8                  & 95.98  & 81.83  & 77.81 & 85.21   \\
        4                  & 96.12  & \textbf{82.24}  & 78.02 & 85.46   \\
        16                 & \textbf{96.19}  & 82.23  & \textbf{78.15} & \textbf{85.52}   \\
        \bottomrule\end{tabular*}\tablenotes{Overall scores equally average the three overlapping evaluation regions after averaging cases within folds and then the five folds. All use $4\mathord{\times}\text{--}\mathrm{S}$, IB/IN, PSM 6, and 500 epochs. Enc1+/Dec1+ include all encoder/decoder stages; Enc2+/Dec2+ omit the highest-resolution stage. Panels carry forward the preceding choices. Repeated rows are reused results. Bold marks the highest score in each column within each panel. IB/IN denotes inverted bottleneck with instance normalization; PSM is patch size multiplier. PW/DW denote pointwise/depthwise convolution.}
\end{table*}

\paragraph{Router geometry and expert count.}
\Cref{tab:dynamic_region_results} gives the regional scores for all five comparisons. Crossing kernel sizes 1/3 with strides 1/2 gives scores from 85.00\% to 85.46\%. We retain kernel 3 and stride 2: it nearly matches the score of kernel-3/stride-1 with lower measured cost, although its advantage over kernel-1/stride-2 is only 0.06 points. Sixteen experts score 0.06 points above four, but increase parameters from 21.57M to 83.49M and raise allocator peaks. We retain four experts. The full comparisons, including these small trade-offs, are in Supplementary \cref{sup:dynamic_selection_details}.

\begin{table*}[pos=tp]
    \centering
    \caption{Static and dynamic execution in the same backend sweep.}
    \label{tab:backend_summary}
    \small
    \begin{tabular*}{\linewidth}{@{\extracolsep{\fill}}lrrrr@{}}
        \toprule
        & \multicolumn{2}{c}{Training} & \multicolumn{2}{c}{Inference} \\
        \cmidrule(lr){2-3}\cmidrule(l){4-5}
        Execution & Time (ms) & Peak (GiB) & Time (ms) & Peak (GiB) \\
        \midrule
        Static & 66.34 & 0.2480 & 17.26 & 0.0361 \\
        Dynamic, all experts (\texttt{naive}) & 172.87 & 0.3072 & 30.82 & 0.0946 \\
        Dynamic, blended kernels (\texttt{bmm}/\texttt{bag}) & \textbf{74.53} & 0.3072 & \textbf{19.01} & 0.0946 \\
        \bottomrule
    \end{tabular*}
\tablenotes{Dynamic rows use the selected four-expert design with PW + DW replacement and differ only in execution backend. Times are mean ms per batch of two; peaks are mean per-step allocated memory in GiB under \cref{sec:development_setup}. Training includes forward, loss, and backward, without an optimizer update. These are execution measurements, not separate segmentation runs. Bold marks the lower time among the two dynamic implementations; Static is the reference. PW/DW denote pointwise/depthwise convolution; TTA denotes test-time augmentation.}
\end{table*}

\paragraph{Cost of the selected model.}
The selected design reaches 85.46\%, a 0.97-point gain over the static S baseline, with 21.57M rather than 6.02M parameters. Implementation matters: the same-sweep comparison in \cref{tab:backend_summary} gives 74.53 versus 66.34 ms per training step and 19.01 versus 17.26 ms per inference batch, about 12.3\% and 10.1\% overhead. This uses batched matrix multiplication for PW and batch-as-group convolution for DW. Explicitly evaluating all experts instead takes 172.87 and 30.82 ms. Alternative backends and complete timings are reported in Supplementary \cref{sup:dynamic_execution_details,sup:dynamic_backend_details}.

For context, static M reaches 85.20\% with 13.22M parameters at the same patch size and duration; its separate resource measurement gives 100.47 ms per training step and 25.80 ms per inference batch. Dynamic S therefore provides a useful development operating point, with a higher mean score and shorter measured times but more parameters. We next test whether this benefit carries to wider, longer-trained models and additional datasets.

\subsection{Benchmark scope and evaluation protocol}
\label{sec:benchmark_protocol}\label{sec:benchmark_protocol_details}
We compare four configurations: the $4\mathord{\times}\text{--}\mathrm{M}$ Static base, $4\mathord{\times}\text{--}\mathrm{L}$ Static for width scaling, $2\mathord{\times}\text{--}\mathrm{M}$ Static for finer spatial processing, and $4\mathord{\times}\text{--}\mathrm{M}$ Dynamic using the selected dynamic design. All use IB/IN. The spatial preset changes the downsampling schedule and, where applicable, target spacing.

\begin{table*}[pos=tp]
    \centering
    \caption{Benchmark datasets and patch size multipliers (PSM).}
    \label{tab:benchmark_scope}
    \small
    \begin{tabular*}{\linewidth}{@{\extracolsep{\fill}}lrlcc@{}}
        \toprule
        Dataset & Cases & Evaluation targets & PSM $4\times$ & PSM $2\times$\\
        \midrule
        KiTS 2023 & 489 & Kidney, masses, tumor & 6 & 5\\
        AMOS 2022 & 360 & 15 foreground organs & 6 & 5\\
        BraTS 2023 & 1251 & WT, TC, ET & 4 & 4\\
        BraTS 2024 & 1621 & WT, TC, ET, cavity & 4 & 4\\
        \bottomrule
    \end{tabular*}

\tablenotes{All four MinuNet configurations are evaluated on every dataset. WT, TC, and ET denote whole tumor, tumor core, and enhancing tumor.}
\end{table*}

We evaluate KiTS 2023, AMOS 2022 post-challenge Task 2, BraTS 2023 adult glioma, and BraTS 2024 postoperative glioma~\citep{baidRSNAASNRMICCAIBraTS20212021,heller2023KidneyKidney2023,jiAMOSLargeScaleAbdominal2022,verdier2024BrainTumor2024}. Cohort sizes and patch multipliers are listed in \cref{tab:benchmark_scope}. For KiTS 2023, the cross-validation pool comprises all 489 labeled cases in the challenge training set. For AMOS 2022 Task 2, we pool all 360 labeled cases from the post-challenge training and validation sets. For BraTS 2023 adult glioma, the cross-validation pool comprises all 1,251 labeled cases in the challenge training set. This set reuses the BraTS 2021 training cases with different label encoding, allowing comparison with the published BraTS 2021 results.\footnote{The challenge site documents this correspondence and provides a case-name mapping: \url{https://www.synapse.org/Synapse:syn51156910/discussion/threadId=10714} (accessed 1 December 2026).} For BraTS 2024, we combine the standard and additional training sets before generating folds, giving 1621 cases.

The broader evaluation tests whether the choices made on KiTS remain useful for other targets and modalities. \emph{nnU-Net Revisited} reported a narrow score range across methods on BraTS 2021, limiting its ability to distinguish improvements~\citep{isenseeNnUNetRevisitedCall2024}. Including postoperative BraTS 2024 provides a further non-abdominal task with an additional evaluation region.

We use shuffled, unstratified five-fold cross-validation within each dataset. We do not evaluate on the official challenge test sets or on an independent external test cohort. Each case is held out once and excluded from training for the model that evaluates it. The splits use case IDs. In BraTS, each case is an imaging session, so scans from the same patient can fall in different folds. This occurred for 88 patients in BraTS 2023 and 468 in postoperative BraTS 2024.

All MinuNet benchmark models train for 1000 epochs using the development optimizer, augmentation, loss, batch size, updates per epoch, and learning-rate schedule, with cosine decay ending at epoch 1000. Each uses one seed per fold and its final checkpoint. Predictions use TTA, without fold ensembling or additional postprocessing. Exact case-to-fold correspondence with published results was not independently verified.

We train the BraTS 2024 ResEnc M baseline locally with the standard nnU-Net trainer to match the original ResEnc training recipe~\citep{isenseeNnUNetRevisitedCall2024}. This uses deep supervision and stochastic gradient descent with Nesterov momentum and polynomial learning-rate decay.

AMOS averages its 15 foreground organs. In our converted BraTS labels, whole tumor, tumor core, and enhancing tumor are $\{1,2,3\}$, $\{1,3\}$, and $\{3\}$. BraTS 2024 adds resection cavity as label $4$, so its overall score averages four regions instead of three. For the BraTS 2024 comparison in Supplementary \cref{tab:brats2024_empty_regions}, OpenAI Codex (GPT-6.2 Sol) helped recompute Dice under both scoring rules and count cases with predicted foreground in absent regions. We matched the three models by fold and case ID. For each region, we pooled cases with an empty reference across folds and calculated the fraction with any predicted foreground.

Resource benchmarks use the same synthetic protocol, with dataset-specific input channels and output heads. Deep supervision is disabled, including for ResEnc and MedNeXt, whose training normally uses it. MedNeXt L with kernels 3 and 5 ran out of memory in our RTX 3090 benchmark attempts on every dataset. ResEnc L/XL and original nnU-Net have no comparable measurements here. Published memory figures use different execution settings and cannot fill these gaps.

On KiTS and AMOS, $4\times$ uses PSM 6 and $2\times$ uses PSM 5 to bring physical patch volumes closer. They remain unequal: about 3.24 versus 2.50 litres on KiTS and 3.15 versus 2.50 on AMOS. Thus, this comparison changes target spacing, downsampling, and context together.

Both BraTS datasets use PSM 4, the largest multiplier before a patch exceeds the image extent along at least one axis. Their spatial presets share input dimensions and isotropic 1-mm spacing, so only architectural spatial processing changes. Exact geometry is in Supplementary \cref{sup:benchmark_spatial_geometry}.

For all locally evaluated models, including ResEnc M on BraTS 2024, we use the averaging rule in \cref{eq:development_dsc} with the foreground targets listed in \cref{tab:benchmark_scope}. We calculate Dice from the saved true-positive, false-positive, and false-negative counts. Every target has a defined mean in each fold. For KiTS, AMOS, and BraTS 2023, we quote comparator scores from \emph{nnU-Net Revisited}~\citep{isenseeNnUNetRevisitedCall2024}, which describes averaging over targets and folds but leaves the empty-pair rule unspecified. Comparisons concern reported means, without claims of statistical significance. Resource measurements cover our four configurations and ResEnc M using each model's saved geometry.

\subsection{Segmentation performance across datasets}
\label{sec:benchmark_segmentation}
Spatial scaling gives our highest mean Dice on KiTS and both BraTS datasets, while width scaling leads on AMOS (\cref{tab:benchmark_segmentation}). On KiTS, $2\mathord{\times}\text{--}\mathrm{M}$ exceeds ResEnc M by 1.06 points and MedNeXt L k5 by 0.11, while remaining below ResEnc L/XL and MedNeXt L k3. On AMOS and BraTS 2023, the highest MinuNet mean Dice is lower than the published scores for the selected ResEnc and MedNeXt models. On BraTS 2024, spatial and width scaling exceed the locally trained ResEnc M baseline by 0.53 and 0.39 points, respectively. The dynamic model and static base score 0.06 and 0.31 points below it.

\begin{table*}[pos=tp]
\centering
\caption{Mean Dice (\%) across benchmark datasets.}
\label{tab:benchmark_segmentation}
\small
\begin{tabular*}{\linewidth}{@{\extracolsep{\fill}}lrrrrr@{}}
\toprule
Model & Params & KiTS 2023 & AMOS 2022 & BraTS 2023 & BraTS 2024\\
\midrule
\multicolumn{6}{@{}l}{\textbf{Published comparators}}\\
nnU-Net original & 31M & 86.04 & 88.64 & 91.24 & --\\
nnU-Net ResEnc M & 102M & 86.79 & 88.77 & 91.26 & --\\
nnU-Net ResEnc L & 102M & 88.17 & 89.41 & 91.13 & --\\
nnU-Net ResEnc XL & 102--142M & \textbf{88.67} & 89.68 & 91.18 & --\\
MedNeXt L k3 & 62M & 88.25 & 89.62 & 91.35 & --\\
MedNeXt L k5 & 63M & 87.74 & \textbf{89.73} & \textbf{91.50} & --\\
\midrule
\multicolumn{6}{@{}l}{\textbf{Locally evaluated configurations}}\\
$4\mathord{\times}\text{--}\mathrm{M}$ Static & 13M & 86.87 & 87.98 & 90.87 & 76.45\\
$4\mathord{\times}\text{--}\mathrm{M}$ Dynamic & 47--48M & 86.65 & 88.15 & 90.82 & 76.70\\
$4\mathord{\times}\text{--}\mathrm{L}$ Static & 23M & 87.08 & \underline{88.27} & 90.92 & 77.15\\
$2\mathord{\times}\text{--}\mathrm{M}$ Static & 13M & \underline{87.85} & 88.14 & \underline{91.00} & \textbf{\underline{77.29}}\\
nnU-Net ResEnc M & 102M & -- & -- & -- & 76.76\\
\bottomrule
\end{tabular*}
\tablenotes{Published results are from \emph{nnU-Net Revisited}~\citep{isenseeNnUNetRevisitedCall2024}, which denotes the BraTS 2023 comparison task as BraTS 2021. Bold marks the highest available score in each column; underlining marks the highest score among the four MinuNet configurations. Parameter counts are rounded to the nearest million (M); ranges reflect dataset-specific variation. MinuNet counts come from our instantiated models. Original nnU-Net and ResEnc counts are reconstructed from local planners using our dataset geometry, rather than verified from the published checkpoints. ResEnc XL uses seven stages on KiTS and AMOS and six on BraTS. MedNeXt counts come from its reference implementation~\citep{royMedNeXtTransformerDrivenScaling2023}. A dash indicates an unavailable score. The BraTS 2024 ResEnc M result is obtained locally. M in parameter counts means one million; M/L/XL in model names are medium/large/extra-large presets.}
\end{table*}

Increasing width and using finer spatial processing improve all four means relative to the static base. The largest width gain is 0.70 points on BraTS 2024. Spatial scaling gains most on KiTS (0.98 points), followed by BraTS 2024 (0.84 points). Dynamic convolution improves AMOS and BraTS 2024 by 0.17 and 0.25 points, but reduces KiTS and BraTS 2023 by 0.22 and 0.05. Its KiTS development gain therefore does not persist at M width, 1000 epochs, and benchmark prediction settings. Because these settings change together, the reversal cannot be attributed to one factor. Regional scores and scaling deltas are in Supplementary \cref{sup:benchmark_regional_scores,tab:benchmark_scaling_deltas}.

The four configurations are especially close on BraTS 2023, spanning 90.82--91.00\% mean Dice. On postoperative BraTS 2024, the scores spread farther apart, from 76.45\% to 77.29\%.

Across the same 1,621 postoperative cases, the preferred preset depends on how the score treats absent regions (Supplementary \cref{tab:brats2024_empty_regions}). Under nnU-Net scoring, which omits a region when both masks are empty, the finer spatial preset ($2\times$--M Static) scores 77.29\%, the wider preset ($4\times$--L Static) 77.15\%, and ResEnc M 76.76\%. Giving those empty pairs a Dice of one puts the wider preset first at 80.73\%, followed by the finer preset at 80.50\% and ResEnc M at 79.33\%. The clearest difference is in absent tumor cores. The wider preset predicts a core in 34 of 392 such cases, the finer preset in 81, and ResEnc M in 162. Absent enhancing tumor follows the same pattern, and the ordering holds for both regions in every fold. The finer preset has higher Dice than the wider preset for whole tumor and resection cavity under either rule. On this dataset, finer spatial processing gives the highest mean Dice under the benchmark rule, while greater width more often keeps absent tumor regions empty.

\begin{figure*}[pos=tp]
    \centering
    \includegraphics[width=\linewidth]{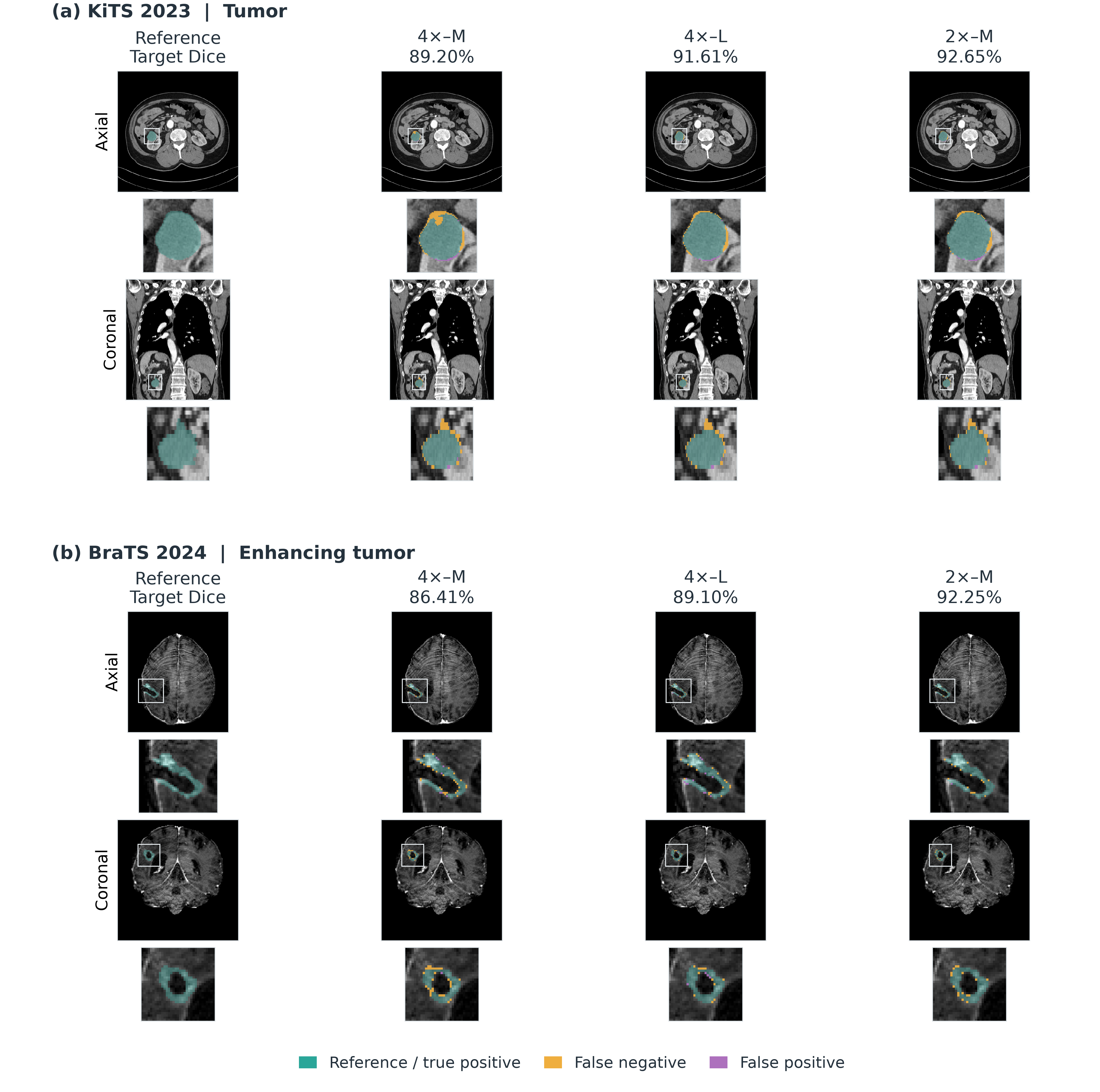}
    \caption{Selected segmentation improvements in two orthogonal planes. (a) CT with tumor from KiTS 2023~\citep{heller2023KidneyKidney2023}, licensed under \href{https://creativecommons.org/licenses/by-nc-sa/4.0/}{CC BY-NC-SA 4.0}. (b) Contrast-enhanced T1-weighted MRI showing enhancing tumor, from the BraTS 2024 post-treatment glioma dataset~\citep{karargyrisFederatedBenchmarkingMedical2023,verdier2024BrainTumor2024}. The BraTS source data are licensed under \href{https://creativecommons.org/licenses/by-nc/4.0/}{CC BY-NC 4.0}. Both cases are from validation fold 1; predictions use test-time augmentation with static models trained for 1000 epochs, without ensembling or postprocessing. Slices maximize reference-target area separately in the axial and coronal planes. Intensities were windowed for display. All configurations share slice positions, display windows, and detail bounds. Teal marks the reference target in the reference column and true positives in the prediction columns. Amber marks false negatives, and purple marks false positives. Scores are full-volume target Dice. Cases were chosen to illustrate improvements among target-present cases with at least a one-point gain. OpenAI Codex (GPT-6.1 Sol) assisted with writing the Python plotting code. The overlays show the reference labels and saved prediction masks on the source image slices.}
    \label{fig:segmentation_examples}
\end{figure*}

\Cref{fig:segmentation_examples} shows two selected cases where additional computation improves a more difficult target while an easier region remains stable. On KiTS, tumor Dice increases from 89.20\% to 92.65\% with finer spatial processing, while kidney Dice remains near 98\%. On the postoperative BraTS case, enhancing-tumor Dice increases from 86.41\% to 89.10\% with width and 92.25\% with finer spatial processing, while whole-tumor Dice remains near 96\%. The finer spatial preset leads on this example and on overall mean Dice across the dataset. The wider preset achieves the highest dataset-wide enhancing-tumor Dice (73.71\%).

\subsection{Inference efficiency and synthetic training cost}
\label{sec:benchmark_inference_cost}
Patch times alone do not account for the physical region a model processes. A larger physical patch can require fewer sliding-window evaluations, even when the time per patch is greater. We therefore normalize inference time by patch coverage. For model $m$, let $P_{m,i}$ be voxel dimensions, $\Delta_{m,i}$ target spacing in mm, and $V_m=\prod_i P_{m,i}\Delta_{m,i}$ physical volume in $\mathrm{mm}^3$. With batch time $t_m$ in ms and batch size $B_m$,
\begin{equation}
C_m=\frac{t_m}{B_m}\frac{10^6}{V_m}
\quad[\mathrm{ms/L}].
\label{eq:physical_volume_inference_cost}
\end{equation}
Here $1\,\mathrm{L}=1\,\mathrm{dm}^{3}=10^{6}\,\mathrm{mm}^{3}$. All measurements use $B_m=2$. This gives amortized per-patch cost at the tested batch size, rather than batch-one latency. We compare costs within each dataset, retaining its modalities and targets.
OpenAI Codex (OpenAI, GPT-6.1 Sol) assisted with calculating volume-normalized inference costs from the recorded benchmark timings and patch geometry, both reported in Supplementary \cref{sup:benchmark_resources,tab:benchmark_resource_geometry}.

\begin{table}[pos=tbp]
\centering
\caption{Mean Dice and synthetic inference cost per litre of patch coverage on the RTX 3090.}
\label{tab:benchmark_quality_cost}
\small
\setlength{\tabcolsep}{3.5pt}
\begin{tabular}{@{}lrrrr@{}}
\toprule
 & \multicolumn{2}{c}{KiTS 2023} & \multicolumn{2}{c}{AMOS 2022}\\
\cmidrule(lr){2-3}\cmidrule(l){4-5}
Model & DSC (\%) & ms/L & DSC (\%) & ms/L\\
\midrule
$4\mathord{\times}\text{--}\mathrm{M}$ Static & 86.87 & \textbf{3.98} & 87.98 & \textbf{4.89}\\
$4\mathord{\times}\text{--}\mathrm{M}$ Dynamic & 86.65 & 4.37 & 88.15 & 5.32\\
$4\mathord{\times}\text{--}\mathrm{L}$ Static & 87.08 & 5.13 & \underline{88.27} & 6.42\\
$2\mathord{\times}\text{--}\mathrm{M}$ Static & \textbf{\underline{87.85}} & 5.96 & 88.14 & 7.26\\
nnU-Net ResEnc M & 86.79 & 26.95 & \textbf{88.77} & 22.37\\
\midrule
 & \multicolumn{2}{c}{BraTS 2023} & \multicolumn{2}{c}{BraTS 2024}\\
\cmidrule(lr){2-3}\cmidrule(l){4-5}
Model & DSC (\%) & ms/L & DSC (\%) & ms/L\\
\midrule
$4\mathord{\times}\text{--}\mathrm{M}$ Static & 90.87 & \textbf{2.52} & 76.45 & \textbf{2.70}\\
$4\mathord{\times}\text{--}\mathrm{M}$ Dynamic & 90.82 & 2.93 & 76.70 & 3.09\\
$4\mathord{\times}\text{--}\mathrm{L}$ Static & 90.92 & 3.11 & 77.15 & 3.30\\
$2\mathord{\times}\text{--}\mathrm{M}$ Static & \underline{91.00} & 3.93 & \textbf{\underline{77.29}} & 4.03\\
nnU-Net ResEnc M & \textbf{91.26} & 16.65 & 76.76 & 16.66\\
\bottomrule
\end{tabular}
\tablenotes{MinuNet Dice uses TTA; timings exclude it and use batch size two. ResEnc M Dice is published for KiTS, AMOS, and BraTS 2023, and local for BraTS 2024; all costs are measured locally. These are normalized forward-pass costs, not full-volume inference times. Bold marks the highest Dice and lowest cost per dataset; underlining marks the highest MinuNet Dice. DSC denotes Dice similarity coefficient; TTA denotes test-time augmentation. $1\,\mathrm{L}=1\,\mathrm{dm}^{3}=10^{6}\,\mathrm{mm}^{3}$.}
\end{table}

\paragraph{Quality--cost trade-offs.}
The static base reduces normalized inference cost by approximately 78--85\% relative to ResEnc M (\cref{tab:benchmark_quality_cost}). The highest-scoring MinuNet configurations retain savings of approximately 71--78\%. KiTS gains 1.06 Dice points at 78\% lower cost, and BraTS 2024 gains 0.53 points at 76\% lower cost. AMOS scores 0.50 points below ResEnc M at 71\% lower cost, and BraTS 2023 scores 0.26 points below at 76\% lower cost.

The base's larger savings accompany Dice differences of $+0.08$ points on KiTS, $-0.79$ on AMOS, $-0.39$ on BraTS 2023, and $-0.31$ on BraTS 2024 relative to ResEnc M.

Relative to the base, dynamic convolution costs about 9--16\% more, width scaling 23--31\% more, and spatial scaling \mbox{49--56\%} more. Dynamic convolution is the least expensive addition and improves Dice on two datasets. On AMOS, both the dynamic and wider models give higher Dice at lower cost than the spatial variant. On BraTS 2024, the wider model reaches 77.15\% at 3.30 ms/L, and the finer spatial preset reaches 77.29\% at 4.03 ms/L.

Normalization matters particularly for the abdominal comparison. On KiTS, $2\mathord{\times}\text{--}\mathrm{M}$ takes 29.80 versus 25.76 ms per inference batch, only about 16\% more, but covers 2.50 rather than 3.24 litres. Its cost per litre is consequently about 50\% higher. On BraTS, equal patch volumes preserve the patch-time ratios.

\paragraph{Scope of the cost estimates.}
The metric is a proxy for GPU forward computation per physical volume. It excludes window overlap, boundary padding, incomplete batches, preprocessing, aggregation, and TTA. Overlapping patches do not provide unique coverage, and our Dice scores use TTA while the timings do not. Full-volume inference latency remains unmeasured.

\paragraph{Training-step cost.}
\label{sec:benchmark_training_cost}
Across all four datasets, the base has the lowest synthetic training-step time, about 48--80\% below ResEnc M. Width and spatial scaling retain a step-time advantage over ResEnc M throughout. On KiTS, the higher-scoring $2\mathord{\times}\text{--}\mathrm{M}$ model requires about 27\% more step time than the base and about 43\% less than ResEnc M. These comparisons retain each model's own patch geometry and omit optimizer updates, validation, the data pipeline, and training deep supervision. They do not establish equivalent savings in full training wall time. Relative step times, raw measurements, and geometry are provided in Supplementary \cref{sup:training_cost_details,sup:benchmark_resources}.

%% file: src/main/discussion.tex
\section{Discussion}
\label{sec:discussion}

MinuNet offers a choice between lower computational cost and higher segmentation quality while retaining a substantial measured efficiency advantage over ResEnc M. At the highest-scoring MinuNet operating points, normalized inference cost is approximately 71--78\% lower, with improved mean Dice on KiTS and BraTS 2024 and small deficits on AMOS and BraTS 2023. The base configuration reduces cost further.

\paragraph{Where to spend additional computation.}
The design reduces both the arithmetic cost of feature extraction and the spatial grid on which it operates. The benchmark supports the efficiency of this complete design, but does not assign a share of the benefit to each component. In particular, the abdominal spatial presets change target spacing, architectural downsampling, and patch geometry together. Their results concern a coordinated allocation of computation, rather than an isolated effect of input resolution.

Both width and finer spatial processing improve mean Dice across the four datasets. Spatial scaling gives the clearest gain on KiTS. On AMOS, width scaling gives higher Dice at lower normalized inference cost than spatial scaling. On BraTS 2024, the wider model costs less per litre, and the finer spatial preset gives the highest mean Dice.

Training duration changes this assessment too. In the KiTS development study, longer training narrowed the difference between S and M, although the remaining gap depended on patch size. Comparing widths at one duration can therefore give an incomplete picture of the benefit of additional capacity. Smaller patches trained for longer also achieved higher Dice at approximately matched voxel exposure, but took longer in our practical training setup. Making use of a faster network consequently depends on the training recipe and data pipeline, as well as on GPU execution efficiency.

The training-step measurements reinforce this distinction. MinuNet retains lower measured step times than ResEnc M even when width or spatial processing is increased, but the cost of a quality gain need not rise in the same proportion during training and inference. Each configuration processes its own patch geometry, and complete training includes work absent from the synthetic benchmark. The step-time advantage is therefore a reason to investigate shorter training wall times, rather than a measurement of them.

\paragraph{Dynamic capacity.}
Dynamic convolutions demonstrate that a larger parameter bank can be applied with modest execution overhead. Their predictive value is less consistent. The gain obtained with the S-scale development model does not persist on KiTS at M scale and 1000 epochs, and only two benchmark datasets improve over the static base. Width, duration, and prediction settings change together between development and benchmarking, so these results do not isolate the cause of the reversal.

The sequential ablations identify workable choices for our development setting, rather than a generally optimal router or placement. They also expose practical constraints: pooling instance-normalized inputs can remove the information needed for routing, and some alternatives were unstable during training. Further work should examine how dynamic capacity interacts with backbone size and training duration before treating it as a consistently preferable alternative to width or spatial scaling.

Our router chooses one mixture per block and input patch. Region-level routing could adapt kernels to local anatomical content, but would require constructing and applying several kernels within each patch. Whether that flexibility would justify the extra work remains untested.

\paragraph{Further work and limitations.}
Further gains in training efficiency will require changes beyond the network. The smaller-patch runs exposed data-pipeline limits. In exploratory runs outside the controlled comparisons, batch sizes of 16 or 32 increased processed voxels per second but produced pronounced overfitting, even at reduced total voxel exposure. These observations suggest revisiting augmentation and regularization when increasing batch size, but do not establish which changes would help. RandAugment and stochastic depth are possible starting points~\citep{cubukRandAugmentPracticalAutomated2020,huangDeepNetworksStochastic2016}.

Pretraining could also reduce repeated development work. AbdomenAtlas provides a large annotated CT collection, and supervised 3D transfer has been explored with it~\citep{liAbdomenAtlasLargescaleDetailedannotated2024,liHowWellSupervised2024}. Its value here would depend on downstream training savings, the initial pretraining cost, and any change in segmentation quality.

Broader experiments could clarify how to divide a compute budget among depth, width, spatial processing, and training duration. SoViT studies a related architectural-shape question in vision transformers~\citep{alabdulmohsinGettingViTShape2023}. Comparable guidance for volumetric segmentation could make development less expensive. Uncertainty about these choices limited how many alternatives we could afford to test.

Development and configuration selection use KiTS, so its benchmark performance is not an independent test of the selected design. The ablations cover only part of the configuration space, and one seed per validation fold does not characterize variability across training seeds. Published comparisons retain differences in training and evaluation protocols, with exact case-to-fold correspondence unverified. Small differences in reported means therefore warrant caution.

In both BraTS datasets, some validation scans come from patients whose other scans were used for training in the same fold. The reported scores measure performance on held-out scans and may overestimate performance on unseen patients. Assessing generalization to unseen patients would require keeping all scans from each patient in the same fold.

Resource measurements use one device and software configuration, and comparable measurements are unavailable for several published models. They exclude the data pipeline and complete training time; physical-volume normalization remains a proxy for full-volume inference. Broader, directly controlled evaluations are needed to establish how well the selected trade-offs transfer and how much they reduce complete deployment costs.

%% file: src/main/conclusion.tex
\section{Conclusion}
\label{sec:conclusion}

We presented MinuNet, a depthwise-separable volumetric segmentation network with a planner that coordinates target spacing and stem stride. The design accounts for anisotropy while reducing the spatial workload of the encoder and decoder. Across four datasets, its highest-scoring configurations reduce synthetic inference cost per physical volume by approximately 71--78\% relative to ResEnc M, with improved or near-baseline mean Dice.

The study also shows why efficient model selection benefits from considering more than architecture alone. Width and finer spatial processing improve quality with task-dependent costs, while longer training changes the observed benefit of width. Dynamic convolutions add capacity at modest overhead, but give inconsistent gains across the broader benchmarks. Together, these results support selecting model capacity, spatial processing, and training budget according to their measured contribution to segmentation quality and practical cost.

%% file: supplementary.tex
\setcounter{section}{0}
\setcounter{table}{0}
\setcounter{figure}{0}
\setcounter{equation}{0}
\renewcommand{\thesection}{S\arabic{section}}
\renewcommand{\thetable}{S\arabic{table}}
\renewcommand{\thefigure}{S\arabic{figure}}
\renewcommand{\theequation}{S\arabic{equation}}
\renewcommand{\theHsection}{supplementary.\arabic{section}}
\renewcommand{\theHtable}{supplementary.\arabic{table}}
\renewcommand{\theHfigure}{supplementary.\arabic{figure}}
\renewcommand{\theHequation}{supplementary.\arabic{equation}}
\begin{bibunit}[cas-model2-names]
\renewcommand{\citationdestinationprefix}{supplementary}
\twocolumn[\section*{Supplementary materials}]
These materials provide detailed evaluation settings, supporting analyses, and complete result tables. The main article presents the method, principal comparisons, and their limitations. References to numbered sections, tables, and figures without an S prefix refer to the main article.
\input{src/supplementary/protocol.tex}
\input{src/supplementary/kits_proxy.tex}

\input{src/supplementary/block_design.tex}

\input{src/supplementary/patch_size.tex}

\input{src/supplementary/dynamic_design.tex}

\input{src/supplementary/backends.tex}

\input{src/supplementary/spatial_geometry.tex}
\input{src/supplementary/regional_scores.tex}
\input{src/supplementary/resources.tex}

\input{src/supplementary/scaling.tex}

\FloatBarrier
\begingroup
\setlength{\emergencystretch}{2em}
\putbib[references]
\endgroup
\end{bibunit}

%% file: src/supplementary/protocol.tex
\section{Synthetic resource measurements}
\label{sup:measurement_protocol}
\label{pg:empirical_resource_usage_measurements}
The timing and memory definitions are given in \cref{sec:development_setup}. Each resource benchmark uses freshly initialized models and synthetic patches that match the configuration's saved geometry. \Cref{tab:synthetic_resource_settings} gives the software and execution settings.

\begin{table*}[pos=tp]
    \centering
    \caption{Synthetic GPU benchmark settings.}
    \label{tab:synthetic_resource_settings}
    \small
    \begin{tabular*}{\linewidth}{@{\extracolsep{\fill}}p{0.29\linewidth}p{0.65\linewidth}@{}}
        \toprule
        Hardware and software & RTX 3090 (24 GiB), PyTorch 2.13.0+cu130, CUDA 13.0 \\
        Inputs                & Synthetic FP32 tensors, batch size 2 \\
        Execution             & FP16 autocast and \texttt{torch.compile} with \texttt{dynamic=False} and \texttt{mode="reduce-overhead"} \\
        Training operation    & Forward, DiceCE loss, and scaled backward, with no optimizer update \\
        Inference operation   & Patch-level forward in evaluation mode under \texttt{torch.inference\_mode()} \\
        Measurement           & 250 warm-up steps, then 500 measured steps timed with CUDA events \\
        Deep supervision      & Disabled in both benchmark modes \\
        \bottomrule
    \end{tabular*}
    \tablenotes{GiB denotes gibibytes ($1\,\mathrm{GiB}=2^{30}$ bytes). Synthetic KiTS benchmarks use one input channel and three output heads.}
\end{table*}

%% file: src/supplementary/kits_proxy.tex
\section{KiTS 2023 as a development proxy}
\label{sup:kits_proxy_analysis}

We checked whether a model that scored higher on KiTS 2023 also scored higher on the other five datasets in Table~1 of
\emph{nnU-Net Revisited} \citep{isenseeNnUNetRevisitedCall2024}. We only include
the competitive convolutional baselines in this analysis: the
original nnU-Net; nnU-Net ResEnc M, L, and XL; MedNeXt L with kernel sizes 3
and 5; and STU-Net S, B, and L~\citep{huangSTUNetScalableTransferable2023}. This yields $\binom{9}{2}=36$ model pairs.

For a tolerance $\delta$, we define the direction of the comparison between
models $A$ and $B$ on dataset $d$ as
\begin{equation}
    s_d(A,B;\delta)=
    \begin{cases}
        +1, & \operatorname{DSC}_d(A)-\operatorname{DSC}_d(B)>\delta,      \\
        -1, & \operatorname{DSC}_d(A)-\operatorname{DSC}_d(B)<-\delta,     \\
        0,  & \left|\operatorname{DSC}_d(A)-\operatorname{DSC}_d(B)\right|
        \leq\delta.
    \end{cases}
    \label{eq:proxy_pairwise_direction}
\end{equation}
Differences within $\delta$ Dice percentage points count as ties. Among pairs that are non-tied on both datasets, let $C$ count those with the same direction and $D$ those with opposite directions. Agreement describes these pairs; coverage tells us how many of the 36 pairs remain:
\begin{equation}
    \operatorname{Agreement}=\frac{C}{C+D},
    \qquad
    \operatorname{Coverage}=\frac{C+D}{36}.
    \label{eq:proxy_agreement_coverage}
\end{equation}

\Cref{tab:kits_proxy_analysis} reports agreement and coverage at
four tolerances. AMOS 2022 and LiTS exhibit the strongest and most robust
correspondence with KiTS 2023, while ACDC shows moderate correspondence.
Although agreement increases for BTCV and BraTS 2021 at larger tolerances,
coverage declines substantially. In particular, the apparent 100\% agreement
for BraTS 2021 at $\delta=0.50$ is based on only 8 of the 36 model pairs.
Agreement must therefore be interpreted jointly with coverage.

\begin{table*}[pos=tp]
    \centering
    \caption{Cross-dataset correspondence of pairwise model-performance
        directions relative to KiTS 2023.}
    \label{tab:kits_proxy_analysis}
    \small
    \setlength{\tabcolsep}{4pt}
    \renewcommand{\arraystretch}{1.04}
    \begin{minipage}[t]{0.48\textwidth}
        \centering
        \textbf{$\delta=0$}\par\vspace{2pt}
        \begin{tabular*}{\linewidth}{@{\extracolsep{\fill}}lrr@{}}
            \toprule
            Dataset    & Agreement (\%) & Coverage (\%) \\
            \midrule
            AMOS 2022  & 80.6           & 100           \\
            LiTS       & 77.8           & 100           \\
            ACDC       & 75.0           & 100           \\
            BTCV       & 66.7           & 100           \\
            BraTS 2021 & 62.9           & 97.2          \\
            \bottomrule
        \end{tabular*}
    \end{minipage}\hfill
    \begin{minipage}[t]{0.48\textwidth}
        \centering
        \textbf{$\delta=0.10$}\par\vspace{2pt}
        \begin{tabular*}{\linewidth}{@{\extracolsep{\fill}}lrr@{}}
            \toprule
            Dataset    & Agreement (\%) & Coverage (\%) \\
            \midrule
            AMOS 2022  & 81.2           & 88.9          \\
            LiTS       & 77.1           & 97.2          \\
            ACDC       & 78.1           & 88.9          \\
            BTCV       & 78.6           & 77.8          \\
            BraTS 2021 & 65.4           & 72.2          \\
            \bottomrule
        \end{tabular*}
    \end{minipage}

    \vspace{10pt}

    \begin{minipage}[t]{0.48\textwidth}
        \centering
        \textbf{$\delta=0.25$}\par\vspace{2pt}
        \begin{tabular*}{\linewidth}{@{\extracolsep{\fill}}lrr@{}}
            \toprule
            Dataset    & Agreement (\%) & Coverage (\%) \\
            \midrule
            AMOS 2022  & 89.3           & 77.8          \\
            LiTS       & 81.8           & 91.7          \\
            ACDC       & 80.8           & 72.2          \\
            BTCV       & 77.3           & 61.1          \\
            BraTS 2021 & 77.8           & 50.0          \\
            \bottomrule
        \end{tabular*}
    \end{minipage}\hfill
    \begin{minipage}[t]{0.48\textwidth}
        \centering
        \textbf{$\delta=0.50$}\par\vspace{2pt}
        \begin{tabular*}{\linewidth}{@{\extracolsep{\fill}}lrr@{}}
            \toprule
            Dataset    & Agreement (\%) & Coverage (\%) \\
            \midrule
            AMOS 2022  & 95.0           & 55.6          \\
            LiTS       & 96.0           & 69.4          \\
            ACDC       & 86.7           & 41.7          \\
            BTCV       & 90.9           & 30.6          \\
            BraTS 2021 & 100            & 22.2          \\
            \bottomrule
        \end{tabular*}
    \end{minipage}
\tablenotes{Directional agreement and coverage are
        reported as percentages. The values are calculated from Table~1 and
        Supplementary Table~3 of \emph{nnU-Net Revisited}
        \citep{isenseeNnUNetRevisitedCall2024}.}
\end{table*}

%% file: src/supplementary/block_design.tex
\section{Block-design results}
\label{sup:block_design_details}
\Cref{tab:block_region_results} reports all 12 trained block-design configurations. The IB/IN S and M results are also used in the patch-size and training-duration study under the equivalent configurations with patch multiplier 6 and 500 epochs. These are the same trained models. \Cref{tab:block_resources} covers all 27 combinations of block, normalization, and width; only the 12 listed configurations were evaluated for segmentation.

\begin{table*}[pos=tp]
    \centering
    \caption{Regional Dice (\%) for trained block-design configurations.}
    \label{tab:block_region_results}
    \small
    \begin{tabular*}{\linewidth}{@{\extracolsep{\fill}}lllrrrr@{}}
        \toprule
        Scale & Block & Norm   & Kidney & Masses & Tumor & Overall \\
        \midrule
        S     & PMLP  & LN     & 94.90  & 78.21  & 73.68 & 82.26   \\
        S     & PMLP  & GN-C16 & 95.40  & 78.77  & 74.14 & 82.77   \\
        S     & PMLP  & IN     & 95.61  & 79.23  & 74.83 & 83.22   \\
        S     & PIB   & LN     & 95.46  & 79.76  & 74.95 & 83.39   \\
        S     & PIB   & GN-C16 & 95.71  & 79.49  & 75.32 & 83.51   \\
        S     & IB    & LN     & 95.35  & 80.31  & 75.65 & 83.77   \\
        S     & PIB   & IN     & 95.95  & 80.34  & 76.04 & 84.11   \\
        S     & IB    & GN-C16 & 95.77  & 80.39  & 76.36 & 84.18   \\
        S     & IB    & IN     & 96.07  & 81.30  & 76.10 & 84.49   \\
        M     & PMLP  & IN     & 96.18  & 81.58  & 76.98 & 84.91   \\
        M     & IB    & IN     & 96.15  & 81.93  & 77.52 & 85.20   \\
        L     & PMLP  & IN     & 96.19  & 82.17  & 77.65 & 85.34   \\
        \bottomrule
    \end{tabular*}
\tablenotes{Kidney, masses, and tumor are overlapping evaluation regions; the overall score equally averages their fold-averaged scores. PMLP: pre-depthwise multilayer perceptron; IB: inverted bottleneck; PIB: pre-depthwise IB. IN/LN/GN denote instance/layer/group normalization; GN-C16 uses 16 channels per group. S/M/L denote small/medium/large width scales.}
\end{table*}
\begin{table*}[pos=tp]
    \centering
    \caption{Complete block-design resource measurements for the S, M, and L presets.}
    \label{tab:block_resources}
    \begin{subtable}{\linewidth}
        \centering
        \caption{S preset}
        \label{tab:block_resources_S}
        \begingroup
        \scriptsize
        \setlength{\tabcolsep}{3pt}
        \begin{tabular*}{\linewidth}{@{\extracolsep{\fill}}llrrrrrrr@{}}
            \toprule
            Block & Norm   & Params    & T peak & T fwd            & T bwd            & T total          & I peak & I fwd            \\
            \midrule
            IB    & IN     & 6,018,755 & 0.2480 & $18.96 \pm 0.24$ & $50.12 \pm 0.16$ & $69.08 \pm 0.30$ & 0.0361 & $17.29 \pm 0.20$ \\
            IB    & LN     & 6,018,755 & 0.2480 & $19.26 \pm 0.20$ & $55.31 \pm 0.13$ & $74.57 \pm 0.22$ & 0.0361 & $18.62 \pm 0.23$ \\
            IB    & GN-C16 & 6,018,755 & 0.2480 & $19.02 \pm 0.21$ & $52.33 \pm 0.14$ & $71.35 \pm 0.26$ & 0.0361 & $18.24 \pm 0.22$ \\
            PMLP  & IN     & 5,770,051 & 0.2471 & $15.70 \pm 0.18$ & $34.30 \pm 0.08$ & $50.00 \pm 0.20$ & 0.0352 & $13.78 \pm 0.18$ \\
            PMLP  & LN     & 5,770,051 & 0.2471 & $15.87 \pm 0.20$ & $39.96 \pm 0.11$ & $55.84 \pm 0.23$ & 0.0352 & $15.12 \pm 0.20$ \\
            PMLP  & GN-C16 & 5,770,051 & 0.2471 & $17.64 \pm 0.44$ & $37.82 \pm 0.67$ & $55.46 \pm 0.90$ & 0.0352 & $14.60 \pm 0.18$ \\
            PIB   & IN     & 6,135,683 & 0.2485 & $24.81 \pm 0.34$ & $66.41 \pm 0.46$ & $91.22 \pm 0.60$ & 0.0366 & $23.01 \pm 0.29$ \\
            PIB   & LN     & 6,135,683 & 0.2485 & $25.11 \pm 0.36$ & $72.90 \pm 0.39$ & $98.01 \pm 0.51$ & 0.0366 & $24.68 \pm 0.28$ \\
            PIB   & GN-C16 & 6,135,683 & 0.2485 & $24.82 \pm 0.33$ & $67.41 \pm 0.50$ & $92.23 \pm 0.61$ & 0.0366 & $24.06 \pm 0.26$ \\
            \bottomrule
        \end{tabular*}
        \endgroup
    \end{subtable}
\tablenotes{T/I denote training/inference; fwd/bwd denote forward/backward. Times are mean $\pm$ within-run standard deviation (SD), in ms per batch of two patches. Peak is mean per-step allocated memory in GiB ($1\,\mathrm{GiB}=2^{30}$ bytes), excluding reserved memory and optimizer state. Training fwd includes DiceCE loss; total includes scaled backward but no optimizer update. Inference excludes test-time augmentation (TTA). PMLP/IB/PIB denote pre-depthwise multilayer perceptron, inverted bottleneck, and pre-depthwise IB. IN/LN/GN denote instance/layer/group normalization; GN-C16 uses 16 channels per group. S/M/L denote small/medium/large width scales. Parameters are exact trainable counts. Memory SD was zero. All configurations use patch multiplier 6.}
\end{table*}
\begin{table*}[pos=tp]
    \ContinuedFloat
    \centering
    \caption[]{Complete block-design resource measurements (continued).}
    \begin{subtable}{\linewidth}
        \centering
        \caption{M preset}
        \label{tab:block_resources_M}
        \begingroup
        \scriptsize
        \setlength{\tabcolsep}{3pt}
        \begin{tabular*}{\linewidth}{@{\extracolsep{\fill}}llrrrrrrr@{}}
            \toprule
            Block & Norm   & Params     & T peak & T fwd            & T bwd             & T total           & I peak & I fwd            \\
            \midrule
            IB    & IN     & 13,215,267 & 0.2746 & $27.55 \pm 0.21$ & $74.98 \pm 0.26$  & $102.53 \pm 0.32$ & 0.0627 & $26.06 \pm 0.24$ \\
            IB    & LN     & 13,215,267 & 0.2746 & $30.62 \pm 0.20$ & $84.64 \pm 0.32$  & $115.26 \pm 0.36$ & 0.0627 & $27.60 \pm 0.26$ \\
            IB    & GN-C16 & 13,215,267 & 0.2746 & $28.08 \pm 0.20$ & $80.13 \pm 0.31$  & $108.21 \pm 0.37$ & 0.0627 & $27.65 \pm 0.28$ \\
            PMLP  & IN     & 12,842,211 & 0.2732 & $22.61 \pm 0.20$ & $53.66 \pm 0.15$  & $76.27 \pm 0.26$  & 0.0613 & $20.69 \pm 0.25$ \\
            PMLP  & LN     & 12,842,211 & 0.2732 & $25.28 \pm 0.19$ & $62.89 \pm 0.17$  & $88.16 \pm 0.25$  & 0.0613 & $22.01 \pm 0.23$ \\
            PMLP  & GN-C16 & 12,842,211 & 0.2732 & $26.56 \pm 0.31$ & $55.05 \pm 0.32$  & $81.60 \pm 0.48$  & 0.0613 & $22.26 \pm 0.25$ \\
            PIB   & IN     & 13,390,659 & 0.2753 & $39.64 \pm 0.66$ & $100.75 \pm 1.10$ & $140.39 \pm 1.52$ & 0.0633 & $34.16 \pm 0.32$ \\
            PIB   & LN     & 13,390,659 & 0.2753 & $36.01 \pm 0.37$ & $113.04 \pm 0.49$ & $149.05 \pm 0.57$ & 0.0633 & $36.26 \pm 0.30$ \\
            PIB   & GN-C16 & 13,390,659 & 0.2753 & $36.67 \pm 0.32$ & $104.13 \pm 0.48$ & $140.80 \pm 0.53$ & 0.0633 & $36.42 \pm 0.32$ \\
            \bottomrule
        \end{tabular*}
        \endgroup
    \end{subtable}
    \par\medskip
    \begin{subtable}{\linewidth}
        \centering
        \caption{L preset}
        \label{tab:block_resources_L}
        \begingroup
        \scriptsize
        \setlength{\tabcolsep}{3pt}
        \begin{tabular*}{\linewidth}{@{\extracolsep{\fill}}llrrrrrrr@{}}
            \toprule
            Block & Norm   & Params     & T peak & T fwd            & T bwd             & T total           & I peak & I fwd            \\
            \midrule
            IB    & IN     & 23,203,203 & 0.3122 & $35.09 \pm 0.22$ & $96.05 \pm 0.23$  & $131.13 \pm 0.32$ & 0.1002 & $33.29 \pm 0.29$ \\
            IB    & LN     & 23,203,203 & 0.3122 & $35.17 \pm 0.19$ & $108.51 \pm 0.26$ & $143.68 \pm 0.32$ & 0.1002 & $35.15 \pm 0.29$ \\
            IB    & GN-C16 & 23,203,203 & 0.3122 & $35.25 \pm 0.19$ & $99.99 \pm 0.23$  & $135.24 \pm 0.29$ & 0.1002 & $35.04 \pm 0.30$ \\
            PMLP  & IN     & 22,705,795 & 0.3103 & $28.34 \pm 0.20$ & $67.35 \pm 0.19$  & $95.70 \pm 0.29$  & 0.0984 & $26.19 \pm 0.29$ \\
            PMLP  & LN     & 22,705,795 & 0.3103 & $27.94 \pm 0.18$ & $75.54 \pm 0.17$  & $103.49 \pm 0.24$ & 0.0984 & $27.82 \pm 0.26$ \\
            PMLP  & GN-C16 & 22,705,795 & 0.3103 & $28.27 \pm 0.30$ & $70.08 \pm 0.47$  & $98.35 \pm 0.60$  & 0.0984 & $27.76 \pm 0.24$ \\
            PIB   & IN     & 23,437,059 & 0.3130 & $46.19 \pm 0.65$ & $130.87 \pm 1.33$ & $177.06 \pm 1.70$ & 0.1011 & $44.39 \pm 0.34$ \\
            PIB   & LN     & 23,437,059 & 0.3130 & $46.40 \pm 0.75$ & $145.97 \pm 1.70$ & $192.38 \pm 2.14$ & 0.1011 & $46.46 \pm 0.32$ \\
            PIB   & GN-C16 & 23,437,059 & 0.3130 & $46.52 \pm 0.33$ & $135.32 \pm 0.51$ & $181.84 \pm 0.59$ & 0.1011 & $46.34 \pm 0.27$ \\
            \bottomrule
        \end{tabular*}
        \endgroup
    \end{subtable}
\tablenotes{T/I denote training/inference; fwd/bwd denote forward/backward. Times are mean $\pm$ within-run standard deviation (SD), in ms per batch of two patches. Peak is mean per-step allocated memory in GiB ($1\,\mathrm{GiB}=2^{30}$ bytes), excluding reserved memory and optimizer state. Training fwd includes DiceCE loss; total includes scaled backward but no optimizer update. Inference excludes test-time augmentation (TTA). PMLP/IB/PIB denote pre-depthwise multilayer perceptron, inverted bottleneck, and pre-depthwise IB. IN/LN/GN denote instance/layer/group normalization; GN-C16 uses 16 channels per group. S/M/L denote small/medium/large width scales. Parameters are exact trainable counts. Memory SD was zero. All configurations use patch multiplier 6.}
\end{table*}

%% file: src/supplementary/patch_size.tex
\section{Patch-size and training-duration results}
\label{sup:patch_duration_details}
\Cref{tab:patch_region_results} gives regional Dice; \cref{tab:patch_duration_resources} reports resources for each duration configuration, and \cref{tab:patch_sweep_resources} gives a separate patch-size resource sweep. The multiplier-6, 500-epoch S and M segmentation results are the same trained configurations used in the block-design comparison. Resource timings are independently measured within each experiment set. Planned epoch counts identify configurations; the synthetic benchmark runs only its warm-up and measurement steps, not the full planned training duration. All models use the $4\times$ preset and IB/IN. Parameter counts are 6,018,755 for S and 13,215,267 for M, independent of patch size and duration.

\begin{table*}[pos=tp]
    \centering
    \caption{Regional and overall Dice (\%) for all patch-size and training-duration configurations.}
    \label{tab:patch_region_results}
    \small
    \begin{tabular*}{\linewidth}{@{\extracolsep{\fill}}lrrrrrr@{}}
        \toprule
        Scale & Multiplier & Epochs & Kidney & Masses & Tumor & Overall \\
        \midrule
        S     & 6          & 250    & 95.52  & 78.94  & 73.80 & 82.75   \\
        S     & 4          & 844    & 95.10  & 79.30  & 75.25 & 83.22   \\
        M     & 6          & 250    & 95.61  & 79.72  & 75.19 & 83.51   \\
        M     & 4          & 844    & 95.34  & 80.24  & 76.50 & 84.03   \\
        S     & 6          & 500    & 96.07  & 81.30  & 76.10 & 84.49   \\
        M     & 6          & 500    & 96.15  & 81.93  & 77.52 & 85.20   \\
        S     & 4          & 1688   & 95.93  & 81.76  & 78.05 & 85.25   \\
        S     & 6          & 1000   & 96.24  & 82.60  & 78.45 & 85.76   \\
        M     & 4          & 1688   & 96.07  & 82.49  & 78.88 & 85.81   \\
        M     & 6          & 1000   & 96.51  & 83.05  & 79.09 & 86.22   \\
        M     & 4          & 3375   & 96.30  & 83.00  & 79.49 & 86.26   \\
        S     & 4          & 3375   & 96.28  & 82.89  & 79.62 & 86.27   \\
        \bottomrule
    \end{tabular*}
\tablenotes{The three evaluation regions overlap. PSM denotes patch size multiplier; S/M denote small/medium width scales. All models use inverted bottlenecks with instance normalization (IB/IN).}
\end{table*}

\begin{table*}[pos=tp]
    \centering
    \caption{Synthetic resource measurements for the duration configurations.}
    \label{tab:patch_duration_resources}
    \begingroup
    \scriptsize
    \setlength{\tabcolsep}{3pt}
    \begin{tabular*}{\linewidth}{@{\extracolsep{\fill}}lrrrrrrrr@{}}
        \toprule
        Scale & $q$ & Epochs & T peak & T fwd            & T bwd            & T total           & I peak & I fwd            \\
        \midrule
        S     & 4   & 844    & 0.0891 & $6.35 \pm 0.20$  & $16.01 \pm 0.14$ & $22.36 \pm 0.27$  & 0.0263 & $5.35 \pm 0.13$  \\
        M     & 4   & 844    & 0.1159 & $8.83 \pm 0.23$  & $23.93 \pm 0.15$ & $32.76 \pm 0.32$  & 0.0534 & $7.75 \pm 0.13$  \\
        S     & 4   & 1688   & 0.0891 & $6.30 \pm 0.21$  & $16.08 \pm 0.14$ & $22.38 \pm 0.28$  & 0.0263 & $5.32 \pm 0.09$  \\
        M     & 4   & 1688   & 0.1159 & $8.78 \pm 0.23$  & $24.06 \pm 0.16$ & $32.84 \pm 0.30$  & 0.0534 & $7.77 \pm 0.27$  \\
        S     & 4   & 3375   & 0.0891 & $6.28 \pm 0.20$  & $16.13 \pm 0.13$ & $22.41 \pm 0.25$  & 0.0263 & $5.32 \pm 0.10$  \\
        M     & 4   & 3375   & 0.1159 & $8.79 \pm 0.21$  & $24.05 \pm 0.15$ & $32.85 \pm 0.27$  & 0.0534 & $7.82 \pm 0.15$  \\
        S     & 6   & 250    & 0.2480 & $19.15 \pm 0.27$ & $47.58 \pm 0.28$ & $66.72 \pm 0.38$  & 0.0361 & $17.29 \pm 0.22$ \\
        M     & 6   & 250    & 0.2746 & $27.67 \pm 0.29$ & $72.96 \pm 0.37$ & $100.63 \pm 0.44$ & 0.0627 & $25.93 \pm 0.27$ \\
        S     & 6   & 500    & 0.2480 & $19.16 \pm 0.29$ & $47.67 \pm 0.30$ & $66.83 \pm 0.40$  & 0.0361 & $17.29 \pm 0.22$ \\
        M     & 6   & 500    & 0.2746 & $27.66 \pm 0.29$ & $72.81 \pm 0.39$ & $100.47 \pm 0.45$ & 0.0627 & $25.80 \pm 0.25$ \\
        S     & 6   & 1000   & 0.2480 & $19.16 \pm 0.29$ & $47.63 \pm 0.31$ & $66.79 \pm 0.41$  & 0.0361 & $17.27 \pm 0.20$ \\
        M     & 6   & 1000   & 0.2746 & $27.66 \pm 0.28$ & $72.93 \pm 0.41$ & $100.60 \pm 0.44$ & 0.0627 & $25.91 \pm 0.24$ \\
        \bottomrule
    \end{tabular*}
    \endgroup
\tablenotes{T/I denote training/inference; fwd/bwd denote forward/backward. Times are mean $\pm$ within-run standard deviation (SD), in ms per batch of two patches. Peak is mean per-step allocated memory in GiB ($1\,\mathrm{GiB}=2^{30}$ bytes), excluding reserved memory and optimizer state. Training fwd includes DiceCE loss; total includes scaled backward but no optimizer update. Inference excludes test-time augmentation (TTA). Memory SD was zero. PSM denotes patch size multiplier; S/M denote small/medium width scales. Parameter counts are exact trainable counts. Epoch counts are plan labels, not benchmark durations.}
\end{table*}

\begin{table*}[pos=tp]
    \centering
    \caption{Separate RTX 3090 patch-size sweep for $4\mathord{\times}\text{--}\mathrm{S}$.}
    \label{tab:patch_sweep_resources}
    \begingroup
    \scriptsize
    \setlength{\tabcolsep}{3pt}
    \begin{tabular*}{\linewidth}{@{\extracolsep{\fill}}rrrrrrr@{}}
        \toprule
        $q$ & T peak              & T fwd            & T bwd             & T total           & I peak              & I fwd            \\
        \midrule
        4   & $0.0891 \pm 0.0000$ & $6.26 \pm 0.17$  & $15.91 \pm 0.07$  & $22.17 \pm 0.20$  & $0.0263 \pm 0.0000$ & $5.30 \pm 0.07$  \\
        5   & $0.1555 \pm 0.0000$ & $11.83 \pm 0.19$ & $29.73 \pm 0.14$  & $41.57 \pm 0.23$  & $0.0301 \pm 0.0000$ & $10.40 \pm 0.11$ \\
        6   & $0.2480 \pm 0.0000$ & $19.35 \pm 0.23$ & $48.16 \pm 0.17$  & $67.51 \pm 0.29$  & $0.0361 \pm 0.0000$ & $17.26 \pm 0.18$ \\
        7   & $0.3789 \pm 0.0000$ & $32.70 \pm 0.27$ & $78.13 \pm 0.27$  & $110.83 \pm 0.39$ & $0.0439 \pm 0.0000$ & $27.22 \pm 0.23$ \\
        8   & $0.5537 \pm 0.0000$ & $43.75 \pm 0.35$ & $109.45 \pm 0.50$ & $153.20 \pm 0.67$ & $0.0537 \pm 0.0000$ & $39.24 \pm 0.22$ \\
        \bottomrule
    \end{tabular*}
    \endgroup
\tablenotes{T/I denote training/inference; fwd/bwd denote forward/backward. Times are mean $\pm$ within-run standard deviation (SD), in ms per batch of two patches. Peak is mean per-step allocated memory in GiB ($1\,\mathrm{GiB}=2^{30}$ bytes), excluding reserved memory and optimizer state. Training fwd includes DiceCE loss; total includes scaled backward but no optimizer update. Inference excludes test-time augmentation (TTA). Memory is reported with SD. PSM denotes patch size multiplier $q$; patch dimensions are $(8q,32q,32q)$ voxels. Parameters are exact trainable counts. All operations exclude the data pipeline.}
\end{table*}

\subsection{Patch size and execution time}
\label{sup:patch_execution_details}
The separate GPU sweep in \cref{tab:patch_sweep_resources} measures PSM 4--8 at S width. From PSM 4 to 6, patch volume grows 3.375-fold; training-step time grows from 22.17 to 67.51 ms (3.05-fold), and inference time from 5.30 to 17.26 ms (3.26-fold). Efficiency does not improve monotonically across the sweep.

The longer PSM-4 training runs also took longer in practice. Manual observation of GPU utilization and epoch times pointed to data preparation and delivery as the bottleneck. The synthetic measurements exclude this work. We retained PSM 6 as a practical compromise for our setup.

%% file: src/supplementary/dynamic_design.tex
\section{Dynamic-convolution design results}
\label{sup:dynamic_design_details}
\Cref{tab:dynamic_resources} gives resource measurements for the sequential study in \cref{sec:dynamic_ablations}. All configurations use the $4\mathord{\times}\text{--}\mathrm{S}$ preset with IB/IN and patch multiplier 6, with training scheduled for 500 epochs. Enc1+ and Dec1+ include all encoder or decoder stages; Enc2+ and Dec2+ omit the highest-resolution stage. The panels retain preceding decisions as specified in the main text. Repeated configurations share the same trained segmentation result, although resource measurements were repeated independently.

Sig-NP, RSP-PN, and RSP-NP exhibited repeated NaN losses and widespread training failure; runs that did not fail completely still produced poor outcomes. No aggregate segmentation score is reported for these variants. Exact fold failure counts were not established. Their successful synthetic resource measurements use freshly initialized models and do not assess full-training stability.

\begin{table*}[pos=tp]
    \centering
    \caption{Complete synthetic resource measurements for the dynamic-convolution design study.}
    \label{tab:dynamic_resources}
    \begin{subtable}{\linewidth}
        \centering
\caption{Router activation}
    \label{tab:dynamic_resources_3}
    \begingroup\scriptsize\setlength{\tabcolsep}{3pt}\begin{tabular*}{\linewidth}{@{\extracolsep{\fill}}lrrrrrrr@{}}\toprule
        Variant       & Params     & T peak & T fwd            & T bwd            & T total          & I peak & I fwd            \\\midrule
        Softmax       & 21,773,387 & 0.3080 & $22.11 \pm 0.33$ & $55.98 \pm 0.32$ & $78.09 \pm 0.50$ & 0.0953 & $19.59 \pm 0.23$ \\
        Sigmoid-NP    & 21,773,387 & 0.3080 & $22.06 \pm 0.32$ & $55.24 \pm 0.31$ & $77.31 \pm 0.47$ & 0.0953 & $19.55 \pm 0.24$ \\
        Sigmoid-PN    & 21,773,387 & 0.3080 & $22.02 \pm 0.30$ & $57.64 \pm 0.29$ & $79.66 \pm 0.45$ & 0.0953 & $19.57 \pm 0.25$ \\
        RootSoftplus-NP & 21,773,387 & 0.3079 & $24.02 \pm 0.31$ & $57.74 \pm 0.34$ & $81.77 \pm 0.49$ & 0.0953 & $19.59 \pm 0.25$ \\
        RootSoftplus-PN & 21,773,387 & 0.3079 & $21.99 \pm 0.30$ & $55.90 \pm 0.34$ & $77.89 \pm 0.48$ & 0.0953 & $19.58 \pm 0.22$ \\
        \bottomrule\end{tabular*}\endgroup
    \end{subtable}
    \par\medskip
    \begin{subtable}{\linewidth}
        \centering
\caption{Stage placement}
    \label{tab:dynamic_resources_4}
    \begingroup\scriptsize\setlength{\tabcolsep}{3pt}\begin{tabular*}{\linewidth}{@{\extracolsep{\fill}}lrrrrrrr@{}}\toprule
        Variant & Params     & T peak & T fwd            & T bwd            & T total          & I peak & I fwd            \\\midrule
        Enc1+   & 21,773,387 & 0.3080 & $22.11 \pm 0.31$ & $55.40 \pm 0.27$ & $77.51 \pm 0.42$ & 0.0953 & $19.56 \pm 0.26$ \\
        Enc2+   & 21,574,079 & 0.3072 & $21.18 \pm 0.25$ & $55.35 \pm 0.32$ & $76.54 \pm 0.41$ & 0.0946 & $19.01 \pm 0.23$ \\
        Dec1+   & 8,469,455  & 0.2572 & $20.61 \pm 0.27$ & $50.49 \pm 0.28$ & $71.10 \pm 0.40$ & 0.0452 & $18.37 \pm 0.22$ \\
        Dec2+   & 8,340,043  & 0.2567 & $19.69 \pm 0.27$ & $51.56 \pm 0.29$ & $71.26 \pm 0.41$ & 0.0448 & $17.83 \pm 0.24$ \\
        \bottomrule\end{tabular*}\endgroup
    \end{subtable}
    \par\medskip
    \begin{subtable}{\linewidth}
        \centering
\caption{Layer selection}
    \label{tab:dynamic_resources_5}
    \begingroup\scriptsize\setlength{\tabcolsep}{3pt}\begin{tabular*}{\linewidth}{@{\extracolsep{\fill}}lrrrrrrr@{}}\toprule
        Variant & Params     & T peak & T fwd            & T bwd            & T total          & I peak & I fwd            \\\midrule
        PW      & 20,687,615 & 0.3039 & $21.04 \pm 0.26$ & $53.26 \pm 0.13$ & $74.29 \pm 0.28$ & 0.0913 & $19.01 \pm 0.30$ \\
        PW+DW   & 21,574,079 & 0.3072 & $21.47 \pm 0.48$ & $52.32 \pm 0.91$ & $73.80 \pm 1.20$ & 0.0946 & $19.11 \pm 0.32$ \\
        \bottomrule\end{tabular*}\endgroup
    \end{subtable}
    \par\medskip
    \begin{subtable}{\linewidth}
        \centering
\caption{Router geometry}
    \label{tab:dynamic_resources_6}
    \begingroup\scriptsize\setlength{\tabcolsep}{3pt}\begin{tabular*}{\linewidth}{@{\extracolsep{\fill}}lrrrrrrr@{}}\toprule
        Variant & Params     & T peak & T fwd            & T bwd            & T total          & I peak & I fwd            \\\midrule
        K1/S1   & 21,281,215 & 0.3061 & $20.23 \pm 0.37$ & $52.84 \pm 0.50$ & $73.08 \pm 0.70$ & 0.0935 & $18.13 \pm 0.31$ \\
        K1/S2   & 21,281,215 & 0.3061 & $20.31 \pm 0.37$ & $54.69 \pm 0.52$ & $75.00 \pm 0.68$ & 0.0935 & $18.16 \pm 0.30$ \\
        K3/S1   & 21,574,079 & 0.3072 & $21.68 \pm 0.35$ & $55.46 \pm 0.48$ & $77.15 \pm 0.61$ & 0.0946 & $19.48 \pm 0.31$ \\
        K3/S2   & 21,574,079 & 0.3072 & $21.36 \pm 0.34$ & $52.28 \pm 0.45$ & $73.64 \pm 0.57$ & 0.0946 & $19.07 \pm 0.30$ \\
        \bottomrule\end{tabular*}\endgroup
    \end{subtable}
    \par\medskip
    \begin{subtable}{\linewidth}
        \centering
\caption{Expert count}
    \label{tab:dynamic_resources_7}
    \begingroup\scriptsize\setlength{\tabcolsep}{3pt}\begin{tabular*}{\linewidth}{@{\extracolsep{\fill}}lrrrrrrr@{}}\toprule
        Variant & Params     & T peak & T fwd            & T bwd            & T total          & I peak & I fwd            \\\midrule
        2       & 11,254,561 & 0.2684 & $21.18 \pm 0.35$ & $55.38 \pm 0.55$ & $76.56 \pm 0.67$ & 0.0565 & $18.96 \pm 0.31$ \\
        4       & 21,574,079 & 0.3072 & $21.39 \pm 0.35$ & $52.29 \pm 0.44$ & $73.68 \pm 0.57$ & 0.0946 & $19.05 \pm 0.30$ \\
        8       & 42,213,115 & 0.3842 & $23.38 \pm 0.35$ & $52.43 \pm 0.45$ & $75.81 \pm 0.57$ & 0.1723 & $19.05 \pm 0.30$ \\
        16      & 83,491,187 & 0.5475 & $21.67 \pm 0.32$ & $53.51 \pm 0.49$ & $75.18 \pm 0.59$ & 0.3356 & $19.41 \pm 0.32$ \\
        \bottomrule\end{tabular*}\endgroup
    \end{subtable}
\tablenotes{T/I denote training/inference; fwd/bwd denote forward/backward. Times are mean $\pm$ within-run standard deviation (SD), in ms per batch of two patches. Peak is mean per-step allocated memory in GiB ($1\,\mathrm{GiB}=2^{30}$ bytes), excluding reserved memory and optimizer state. Training fwd includes DiceCE loss; total includes scaled backward but no optimizer update. Inference excludes test-time augmentation (TTA). Memory SD was zero. Parameters are exact trainable counts. PW/DW denote pointwise/depthwise convolution; Enc/Dec denote encoder/decoder. A suffix 1+ includes all stages; 2+ omits the highest-resolution stage. PN/NP mean pooling then expert normalization, or the reverse; RootSoftplus is square-root-softplus. K/S denote router kernel size/stride.}
\end{table*}

\subsection{Router geometry and expert count}
\label{sup:dynamic_selection_details}
The regional scores in \cref{tab:dynamic_region_results} and the resource tables above retain the full sequential study. We started with four experts, a kernel-3/stride-2 router, PW + DW replacement throughout the encoder, and \texttt{bmm}/\texttt{bag} backends. Each comparison carried forward the preceding decisions. Decoder runs with NaN failures were restarted; their scores describe completed runs, and failure rates were not systematically recorded.

After choosing Sig-PN and excluding the highest-resolution encoder stage, we compared router kernels 1/3 and strides 1/2. Kernel 3, stride 2 nearly matched the mean Dice of kernel 3, stride 1 while reducing measured cost. Its advantage over kernel 1, stride 2 was only 0.06 Dice points, with 1.36 ms less training-step time but 0.91 ms more inference time. We retained kernel 3, stride 2 without treating this small difference as decisive evidence.

Sixteen experts scored 0.06 points above four, but raised parameters from 21.57M to 83.49M and training/inference allocator peaks from 0.3072/0.0946 to 0.5475/0.3356 GiB. We retained four. The resulting configuration is the dynamic model used in the main paper.

%% file: src/supplementary/backends.tex
\section{Dynamic-convolution backend measurements}
\label{sup:dynamic_execution_details}
\label{sup:dynamic_backend_details}
The backend sweep fixes the selected router, expert count, stage placement, and input geometry described in \cref{sec:dynamic_execution_cost}. PW-only and DW-only variants retain ordinary convolutions for the other layer type. All combined variants use PW + DW replacement.

All SDs describe measured-step variation within a run. Allocator peaks exclude reserved memory and total device usage; they are not total VRAM requirements. Combined pairs were selected using the separate component rankings rather than an exhaustive joint search.
\begin{table*}[pos=tp]
    \centering
    \caption{Backend resource measurements.}
    \label{tab:backend_details}
    \begin{subtable}{\linewidth}
        \centering
\caption{Static reference}
    \label{tab:backend_details_0}
    \begingroup\scriptsize\setlength{\tabcolsep}{2.5pt}\begin{tabular*}{\linewidth}{@{\extracolsep{\fill}}llrrrrrr@{}}\toprule
        PW     & DW     & T peak & T fwd            & T bwd            & T total          & I peak & I fwd            \\\midrule
        static & static & 0.2480 & $19.08 \pm 0.26$ & $47.27 \pm 0.29$ & $66.34 \pm 0.44$ & 0.0361 & $17.26 \pm 0.16$ \\
        \bottomrule\end{tabular*}\endgroup
    \end{subtable}
    \par\medskip
    \begin{subtable}{\linewidth}
        \centering
\caption{PW-only replacement}
    \label{tab:backend_details_1}
    \begingroup\scriptsize\setlength{\tabcolsep}{2.5pt}\begin{tabular*}{\linewidth}{@{\extracolsep{\fill}}llrrrrrr@{}}\toprule
        PW    & DW     & T peak & T fwd            & T bwd            & T total           & I peak & I fwd            \\\midrule
        bmm   & static & 0.3039 & $20.99 \pm 0.27$ & $53.08 \pm 0.20$ & $74.07 \pm 0.37$  & 0.0913 & $18.99 \pm 0.32$ \\
        bag   & static & 0.3039 & $22.05 \pm 0.31$ & $54.87 \pm 0.40$ & $76.91 \pm 0.58$  & 0.0913 & $19.97 \pm 0.20$ \\
        vmap  & static & 0.3039 & $22.17 \pm 0.33$ & $54.89 \pm 0.41$ & $77.05 \pm 0.60$  & 0.0913 & $19.97 \pm 0.18$ \\
        naive & static & 0.3039 & $24.96 \pm 0.22$ & $91.15 \pm 0.43$ & $116.11 \pm 0.53$ & 0.0913 & $22.72 \pm 0.34$ \\
        \bottomrule\end{tabular*}\endgroup
    \end{subtable}
    \par\medskip
    \begin{subtable}{\linewidth}
        \centering
\caption{DW-only replacement}
    \label{tab:backend_details_2}
    \begingroup\scriptsize\setlength{\tabcolsep}{2.5pt}\begin{tabular*}{\linewidth}{@{\extracolsep{\fill}}llrrrrrr@{}}\toprule
        PW     & DW    & T peak & T fwd             & T bwd             & T total            & I peak & I fwd            \\\midrule
        static & bag   & 0.2525 & $20.96 \pm 0.21$  & $53.95 \pm 0.41$  & $74.91 \pm 0.51$   & 0.0406 & $18.52 \pm 0.17$ \\
        static & vmap  & 0.2525 & $20.62 \pm 0.26$  & $53.95 \pm 0.30$  & $74.57 \pm 0.43$   & 0.0406 & $18.53 \pm 0.17$ \\
        static & naive & 0.2525 & $31.71 \pm 25.02$ & $100.35 \pm 0.56$ & $132.06 \pm 24.99$ & 0.0406 & $26.75 \pm 0.46$ \\
        \bottomrule\end{tabular*}\endgroup
    \end{subtable}
    \par\medskip
    \begin{subtable}{\linewidth}
        \centering
\caption{Combined PW + DW replacement}
    \label{tab:backend_details_3}
    \begingroup\scriptsize\setlength{\tabcolsep}{2.5pt}\begin{tabular*}{\linewidth}{@{\extracolsep{\fill}}llrrrrrr@{}}\toprule
        PW    & DW    & T peak & T fwd            & T bwd             & T total           & I peak & I fwd            \\\midrule
        bmm   & vmap  & 0.3072 & $21.25 \pm 0.30$ & $51.99 \pm 0.32$  & $73.24 \pm 0.45$  & 0.0946 & $18.99 \pm 0.19$ \\
        naive & naive & 0.3072 & $32.70 \pm 0.19$ & $140.17 \pm 0.28$ & $172.87 \pm 0.31$ & 0.0946 & $30.82 \pm 0.21$ \\
        bmm   & bag   & 0.3072 & $21.15 \pm 0.23$ & $53.37 \pm 0.15$  & $74.53 \pm 0.28$  & 0.0946 & $19.01 \pm 0.19$ \\
        \bottomrule\end{tabular*}\endgroup
    \end{subtable}
\tablenotes{T/I denote training/inference; fwd/bwd denote forward/backward. Times are mean $\pm$ within-run standard deviation (SD), in ms per batch of two patches. Peak is mean per-step allocated memory in GiB ($1\,\mathrm{GiB}=2^{30}$ bytes), excluding reserved memory and optimizer state. Training fwd includes DiceCE loss; total includes scaled backward but no optimizer update. Inference excludes test-time augmentation (TTA). Memory SD was zero. PW/DW denote pointwise/depthwise convolution; bag is batch-as-group, vmap is vectorized mapping over samples, bmm is batched matrix multiplication, and naive applies every expert before mixing. Combined labels give PW then DW backends.}
\end{table*}

\paragraph{Implementation choice.}
Backend benchmarking informed the implementation used in the segmentation study. \Cref{tab:backend_details} compares execution paths, not separately trained models. For PW layers, \texttt{bmm} was the fastest tested path. For DW layers, \texttt{bag} and \texttt{vmap} were close: in the combined S model, \texttt{vmap} gave 73.24/18.99 ms for training/inference versus 74.53/19.01 ms with \texttt{bag}.

An additional M-scale comparison slightly favored \texttt{bag} in training (109.714 versus 109.944 ms); inference was nearly identical (28.445 versus 28.440 ms), with equal allocator peaks. We adopted \texttt{bag} without a strong preference over \texttt{vmap}. Explicit expert evaluation was substantially slower. The measured combinations were chosen from separate component rankings, not an exhaustive search over backend pairs.

%% file: src/supplementary/spatial_geometry.tex
\section{Benchmark spatial geometry}
\label{sup:benchmark_spatial_geometry}
\Cref{tab:benchmark_spatial_geometry} lists the planner-derived input geometry for the proposed models. All $4\times$ variants within a dataset share the same geometry. Dimensions follow plan axis order. Physical extents are voxel dimensions multiplied componentwise by target spacing; physical volume is their product. Patch units and aspect ratios follow the procedure in \cref{sec:training_budget}. Spacings and planner aspect ratios are rounded to three decimal places, physical extents to the nearest millimetre, and volumes to three decimal places. Physical extents and volumes are calculated before rounding.

\begin{table*}[pos=tp]
    \centering
    \caption{Planner-derived geometry of the proposed benchmark configurations.}
    \label{tab:benchmark_spatial_geometry}
    \begingroup
    \newcommand{\geometrycell}[1]{\begin{tabular}[c]{@{}c@{}}#1\end{tabular}}
    \small
    \setlength{\tabcolsep}{3pt}
    \begin{tabular*}{\linewidth}{@{\extracolsep{\fill}}lcccccccc@{}}
        \toprule
        Dataset & Preset & PSM & \geometrycell{Patch\\(voxels)} & \geometrycell{Spacing\\(mm)} & \geometrycell{Patch unit\\(voxels)} & \geometrycell{Planner\\aspect ratio} & \geometrycell{Physical\\extent (mm)} & \geometrycell{Volume\\(L)} \\
        \midrule
        AMOS 2022 & $2\times$ & 5 & \geometrycell{96\\160\\160} & \geometrycell{2.000\\0.713\\0.713} & \geometrycell{16\\32\\32} & \geometrycell{1.128\\1.000\\1.005} & \geometrycell{192\\114\\114} & 2.498 \\
        \addlinespace[6pt]
        AMOS 2022 & $4\times$ & 6 & \geometrycell{56\\192\\192} & \geometrycell{3.000\\0.713\\0.713} & \geometrycell{8\\32\\32} & \geometrycell{1.128\\1.000\\1.005} & \geometrycell{168\\137\\137} & 3.147 \\
        \midrule
        KiTS 2023 & $2\times$ & 5 & \geometrycell{80\\160\\160} & \geometrycell{2.000\\0.781\\0.781} & \geometrycell{16\\32\\32} & \geometrycell{1.040\\1.000\\1.000} & \geometrycell{160\\125\\125} & 2.500 \\
        \addlinespace[6pt]
        KiTS 2023 & $4\times$ & 6 & \geometrycell{48\\192\\192} & \geometrycell{3.000\\0.781\\0.781} & \geometrycell{8\\32\\32} & \geometrycell{1.043\\1.000\\1.000} & \geometrycell{144\\150\\150} & 3.240 \\
        \midrule
        BraTS 2023 & Both & 4 & \geometrycell{128\\160\\128} & \geometrycell{1.000\\1.000\\1.000} & \geometrycell{32\\32\\32} & \geometrycell{1.022\\1.248\\1.000} & \geometrycell{128\\160\\128} & 2.621 \\
        \midrule
        BraTS 2024 & Both & 4 & \geometrycell{128\\160\\128} & \geometrycell{1.000\\1.000\\1.000} & \geometrycell{32\\32\\32} & \geometrycell{1.044\\1.272\\1.000} & \geometrycell{128\\160\\128} & 2.621 \\
        \bottomrule
    \end{tabular*}
    \endgroup
\tablenotes{PSM is the patch size multiplier. Three-component quantities are listed vertically in plan axis order. Both spatial presets share the listed geometry for each BraTS dataset. $1\,\mathrm{L}=1\,\mathrm{dm}^{3}=10^{6}\,\mathrm{mm}^{3}$.}
\end{table*}

%% file: src/supplementary/regional_scores.tex
\section{Benchmark organ- and region-specific scores}
\label{sup:benchmark_regional_scores}
\Cref{tab:benchmark_regions} reports Dice (\%) for the four proposed configurations. For each foreground target and fold, we average Dice over cases where at least one of the reference and predicted masks is nonempty. Dice is undefined when both masks are empty. We weight the five folds and the foreground targets equally. All four MinuNet configurations use 1000 training epochs and test-time augmentation, without fold ensembling or additional postprocessing.
\begin{table*}[pos=tp]
    \centering
    \caption{Organ- and region-specific mean Dice (\%) and overall mean for the four proposed configurations.}
    \label{tab:benchmark_regions}
    \small
    \begin{subtable}{\linewidth}
        \centering
        \caption{AMOS 2022}
        \label{tab:benchmark_regions_amos2022}
        \begin{tabular*}{\linewidth}{@{\extracolsep{\fill}}lrrrr@{}}\toprule
        Target & $4\mathord{\times}\text{--}\mathrm{M}$ Static & $4\mathord{\times}\text{--}\mathrm{M}$ Dynamic & $4\mathord{\times}\text{--}\mathrm{L}$ Static & $2\mathord{\times}\text{--}\mathrm{M}$ Static\\\midrule
        Spleen & 96.30 & 96.69 & 96.44 & 96.79 \\
        R kidney & 95.84 & 95.99 & 95.98 & 95.92 \\
        L kidney & 95.15 & 95.25 & 95.41 & 95.45 \\
        Gall bladder & 82.68 & 83.07 & 83.54 & 82.82 \\
        Esophagus & 82.88 & 83.07 & 83.24 & 82.90 \\
        Liver & 97.63 & 97.61 & 97.66 & 97.65 \\
        Stomach & 91.03 & 91.35 & 91.22 & 91.07 \\
        Aorta & 94.99 & 95.07 & 95.13 & 95.10 \\
        Postcava & 91.02 & 91.09 & 91.22 & 90.96 \\
        Pancreas & 86.32 & 86.32 & 86.63 & 86.40 \\
        R adrenal & 76.02 & 76.22 & 76.45 & 76.78 \\
        L adrenal & 76.50 & 76.75 & 76.89 & 77.46 \\
        Duodenum & 80.59 & 80.93 & 80.95 & 81.15 \\
        Bladder & 89.24 & 89.02 & 89.43 & 88.58 \\
        Prostate/uterus & 83.57 & 83.80 & 83.90 & 83.03 \\
        \midrule
        Overall & 87.98 & 88.15 & 88.27 & 88.14 \\
        \bottomrule\end{tabular*}
    \end{subtable}
    \par\medskip
    \begin{subtable}{\linewidth}
        \centering
        \caption{KiTS 2023}
        \label{tab:benchmark_regions_kits2023}
        \begin{tabular*}{\linewidth}{@{\extracolsep{\fill}}lrrrr@{}}\toprule
        Target & $4\mathord{\times}\text{--}\mathrm{M}$ Static & $4\mathord{\times}\text{--}\mathrm{M}$ Dynamic & $4\mathord{\times}\text{--}\mathrm{L}$ Static & $2\mathord{\times}\text{--}\mathrm{M}$ Static\\\midrule
        Kidney & 96.66 & 96.56 & 96.61 & 96.91 \\
        Masses & 83.84 & 83.49 & 84.09 & 84.88 \\
        Tumor & 80.11 & 79.91 & 80.54 & 81.77 \\
        \midrule
        Overall & 86.87 & 86.65 & 87.08 & 87.85 \\
        \bottomrule\end{tabular*}
    \end{subtable}
    \par\medskip
    \begin{subtable}{\linewidth}
        \centering
        \caption{BraTS 2023}
        \label{tab:benchmark_regions_brats2023}
        \begin{tabular*}{\linewidth}{@{\extracolsep{\fill}}lrrrr@{}}\toprule
        Target & $4\mathord{\times}\text{--}\mathrm{M}$ Static & $4\mathord{\times}\text{--}\mathrm{M}$ Dynamic & $4\mathord{\times}\text{--}\mathrm{L}$ Static & $2\mathord{\times}\text{--}\mathrm{M}$ Static\\\midrule
        Whole tumor & 93.60 & 93.54 & 93.66 & 93.69 \\
        Tumor core & 91.71 & 91.53 & 91.65 & 91.74 \\
        Enhancing tumor & 87.29 & 87.39 & 87.44 & 87.56 \\
        \midrule
        Overall & 90.87 & 90.82 & 90.92 & 91.00 \\
        \bottomrule\end{tabular*}
    \end{subtable}
    \par\medskip
    \begin{subtable}{\linewidth}
        \centering
        \caption{BraTS 2024}
        \label{tab:benchmark_regions_brats2024}
        \begin{tabular*}{\linewidth}{@{\extracolsep{\fill}}lrrrr@{}}\toprule
        Target & $4\mathord{\times}\text{--}\mathrm{M}$ Static & $4\mathord{\times}\text{--}\mathrm{M}$ Dynamic & $4\mathord{\times}\text{--}\mathrm{L}$ Static & $2\mathord{\times}\text{--}\mathrm{M}$ Static\\\midrule
        Whole tumor & 89.05 & 89.20 & 89.26 & 89.94 \\
        Tumor core & 72.12 & 72.23 & 73.27 & 72.76 \\
        Enhancing tumor & 72.49 & 72.80 & 73.71 & 73.52 \\
        Resection cavity & 72.16 & 72.56 & 72.36 & 72.96 \\
        \midrule
        Overall & 76.45 & 76.70 & 77.15 & 77.29 \\
        \bottomrule\end{tabular*}
    \end{subtable}
\tablenotes{R/L denote right/left.}
\end{table*}

\Cref{tab:brats2024_resenc_regions} gives the regional scores for the locally trained baseline using the same Dice convention.

\begin{table*}[pos=tp]
    \centering
    \caption{Region-specific and overall mean Dice (\%) for the locally trained nnU-Net ResEnc M baseline on postoperative BraTS 2024.}
    \label{tab:brats2024_resenc_regions}
    \small
    \begin{tabular*}{\linewidth}{@{\extracolsep{\fill}}lr@{}}
        \toprule
        Evaluation region & nnU-Net ResEnc M \\
        \midrule
        Whole tumor & 90.86 \\
        Tumor core & 70.73 \\
        Enhancing tumor & 71.36 \\
        Resection cavity & 74.11 \\
        \midrule
        Overall & 76.76 \\
        \bottomrule
    \end{tabular*}
\tablenotes{The overall score averages the four evaluation regions.}
\end{table*}
\Cref{tab:brats2024_empty_regions} compares the two static MinuNet presets and ResEnc M on the same 1,621 postoperative cases.

\begin{table*}[pos=tp]
    \centering
    \caption{BraTS 2024 Dice and predictions in absent tumor regions.}
    \label{tab:brats2024_empty_regions}
    \small
    \begin{tabular*}{\linewidth}{@{\extracolsep{\fill}}lrrrr@{}}
        \toprule
        & \multicolumn{2}{c}{Mean Dice (\%)} & \multicolumn{2}{c}{Empty references with predicted foreground (\%)} \\
        \cmidrule(lr){2-3}\cmidrule(l){4-5}
        Model & nnU-Net rule & Full credit & Tumor core & Enhancing tumor \\
        \midrule
        $2\times$--M Static & 77.29 & 80.50 & 20.7 & 20.4 \\
        $4\times$--L Static & 77.15 & 80.73 & 8.7 & 8.8 \\
        nnU-Net ResEnc M & 76.76 & 79.33 & 41.3 & 40.5 \\
        \bottomrule
    \end{tabular*}
\tablenotes{When both masks are empty for a region, nnU-Net omits that case from the regional mean and the full-credit rule assigns Dice 1. Both rules assign Dice 0 when only one mask is empty. Mean Dice weights the four regions and five folds equally. The last two columns pool the 392 cases with no reference tumor core and the 398 with no reference enhancing tumor across folds.}
\end{table*}

%% file: src/supplementary/resources.tex
\section{Cross-dataset resource measurements}
\label{sup:benchmark_resources}
All measurements use the synthetic RTX 3090 protocol in \cref{sec:development_setup}, batch size two, FP16 autocast, compilation, and disabled deep supervision. Times are mean $\pm$ within-run SD in milliseconds per batch; memory is the mean allocator-reported step peak in GiB, whose measured SD is zero. T and I denote training and inference. Training includes loss and scaled backward without an optimizer update. Inference excludes TTA. All measured samples are retained. Model parameter counts include experts and routers. Each model retains its saved patch geometry, listed in \cref{tab:benchmark_resource_geometry}; a resource measurement does not imply that a segmentation score is available.
\Cref{tab:benchmark_resources} reports the measurements; \cref{tab:benchmark_resource_geometry} lists the patch geometry used for normalization.
\begin{table*}[pos=tp]
    \centering
    \caption{Cross-dataset synthetic resource measurements.}
    \label{tab:benchmark_resources}
    \begin{subtable}{\linewidth}
        \centering
\caption{KiTS 2023}
\label{tab:benchmark_resources_kits2023}\scriptsize
\begingroup\setlength{\tabcolsep}{2.5pt}\begin{tabular*}{\linewidth}{@{\extracolsep{\fill}}lrrrrrr@{\hspace{1em}}r@{}}\toprule
Model & Params (M) & T peak & T fwd & T bwd & T total & I peak & I fwd\\\midrule
$4\mathord{\times}\text{--}\mathrm{M}$ Static & 13.215 & 0.2746 & $27.66 \pm 0.20$ & $72.80 \pm 0.20$ & $100.46 \pm 0.27$ & 0.0627 & $25.76 \pm 0.18$ \\
$4\mathord{\times}\text{--}\mathrm{M}$ Dynamic & 47.322 & 0.4029 & $34.59 \pm 0.21$ & $84.75 \pm 0.16$ & $119.33 \pm 0.25$ & 0.1910 & $28.29 \pm 0.20$ \\
$4\mathord{\times}\text{--}\mathrm{L}$ Static & 23.203 & 0.3122 & $35.19 \pm 0.20$ & $96.36 \pm 0.29$ & $131.55 \pm 0.35$ & 0.1002 & $33.24 \pm 0.17$ \\
$2\mathord{\times}\text{--}\mathrm{M}$ Static & 13.161 & 0.3103 & $35.47 \pm 0.21$ & $91.88 \pm 0.27$ & $127.35 \pm 0.35$ & 0.0649 & $29.80 \pm 0.20$ \\
ResEnc M & 102.351 & 0.6483 & $70.92 \pm 0.31$ & $151.43 \pm 0.52$ & $222.35 \pm 0.64$ & 0.3983 & $69.00 \pm 0.21$ \\
\bottomrule\end{tabular*}\endgroup
    \end{subtable}
    \par\medskip
    \begin{subtable}{\linewidth}
        \centering
\caption{AMOS 2022}
\label{tab:benchmark_resources_amos2022}\scriptsize
\begingroup\setlength{\tabcolsep}{2.5pt}\begin{tabular*}{\linewidth}{@{\extracolsep{\fill}}lrrrrrr@{\hspace{1em}}r@{}}\toprule
Model & Params (M) & T peak & T fwd & T bwd & T total & I peak & I fwd\\\midrule
$4\mathord{\times}\text{--}\mathrm{M}$ Static & 13.399 & 1.2122 & $36.68 \pm 1.03$ & $92.86 \pm 1.05$ & $129.54 \pm 1.63$ & 0.0658 & $30.77 \pm 0.21$ \\
$4\mathord{\times}\text{--}\mathrm{M}$ Dynamic & 47.505 & 1.3400 & $42.73 \pm 0.20$ & $98.37 \pm 0.16$ & $141.11 \pm 0.25$ & 0.1937 & $33.47 \pm 0.20$ \\
$4\mathord{\times}\text{--}\mathrm{L}$ Static & 23.448 & 1.2501 & $45.93 \pm 0.23$ & $121.32 \pm 0.22$ & $167.25 \pm 0.32$ & 0.1037 & $40.41 \pm 0.17$ \\
$2\mathord{\times}\text{--}\mathrm{M}$ Static & 13.178 & 1.4323 & $44.80 \pm 0.21$ & $115.57 \pm 0.21$ & $160.37 \pm 0.31$ & 0.0677 & $36.28 \pm 0.23$ \\
ResEnc M & 102.279 & 1.3053 & $79.55 \pm 0.24$ & $169.68 \pm 0.37$ & $249.23 \pm 0.43$ & 0.3946 & $74.50 \pm 0.26$ \\
\bottomrule\end{tabular*}\endgroup
    \end{subtable}
    \par\medskip
    \begin{subtable}{\linewidth}
        \centering
\caption{BraTS 2023}
\label{tab:benchmark_resources_brats2023}\scriptsize
\begingroup\setlength{\tabcolsep}{2.5pt}\begin{tabular*}{\linewidth}{@{\extracolsep{\fill}}lrrrrrr@{\hspace{1em}}r@{}}\toprule
Model & Params (M) & T peak & T fwd & T bwd & T total & I peak & I fwd\\\midrule
$4\mathord{\times}\text{--}\mathrm{M}$ Static & 13.389 & 0.4408 & $15.18 \pm 0.22$ & $33.81 \pm 0.11$ & $48.98 \pm 0.25$ & 0.1283 & $13.19 \pm 0.14$ \\
$4\mathord{\times}\text{--}\mathrm{M}$ Dynamic & 47.496 & 0.5686 & $17.67 \pm 0.25$ & $38.62 \pm 0.10$ & $56.29 \pm 0.27$ & 0.2561 & $15.35 \pm 0.19$ \\
$4\mathord{\times}\text{--}\mathrm{L}$ Static & 23.435 & 0.4785 & $18.11 \pm 0.25$ & $42.51 \pm 0.14$ & $60.62 \pm 0.29$ & 0.1660 & $16.32 \pm 0.15$ \\
$2\mathord{\times}\text{--}\mathrm{M}$ Static & 13.165 & 0.4399 & $24.05 \pm 0.26$ & $62.01 \pm 0.20$ & $86.06 \pm 0.32$ & 0.1274 & $20.59 \pm 0.18$ \\
ResEnc M & 102.353 & 0.6952 & $71.60 \pm 0.39$ & $152.81 \pm 0.50$ & $224.41 \pm 0.70$ & 0.4452 & $69.84 \pm 0.42$ \\
\bottomrule\end{tabular*}\endgroup
    \end{subtable}
    \par\medskip
    \begin{subtable}{\linewidth}
        \centering
\caption{BraTS 2024}
\label{tab:benchmark_resources_brats2024}\scriptsize
\begingroup\setlength{\tabcolsep}{2.5pt}\begin{tabular*}{\linewidth}{@{\extracolsep{\fill}}lrrrrrr@{\hspace{1em}}r@{}}\toprule
Model & Params (M) & T peak & T fwd & T bwd & T total & I peak & I fwd\\\midrule
$4\mathord{\times}\text{--}\mathrm{M}$ Static & 13.422 & 0.5288 & $16.22 \pm 0.20$ & $33.66 \pm 0.09$ & $49.88 \pm 0.23$ & 0.1284 & $14.13 \pm 0.22$ \\
$4\mathord{\times}\text{--}\mathrm{M}$ Dynamic & 47.529 & 0.6566 & $18.83 \pm 0.24$ & $38.47 \pm 0.10$ & $57.30 \pm 0.26$ & 0.2562 & $16.19 \pm 0.14$ \\
$4\mathord{\times}\text{--}\mathrm{L}$ Static & 23.479 & 0.5666 & $19.31 \pm 0.20$ & $42.70 \pm 0.13$ & $62.02 \pm 0.25$ & 0.1662 & $17.31 \pm 0.15$ \\
$2\mathord{\times}\text{--}\mathrm{M}$ Static & 13.166 & 0.5278 & $24.81 \pm 0.24$ & $61.82 \pm 0.22$ & $86.63 \pm 0.34$ & 0.1274 & $21.12 \pm 0.20$ \\
ResEnc M & 101.944 & 0.8016 & $80.00 \pm 0.69$ & $169.14 \pm 1.07$ & $249.13 \pm 1.41$ & 0.4503 & $76.43 \pm 0.28$ \\
\bottomrule\end{tabular*}\endgroup
    \end{subtable}
\tablenotes{T/I denote training/inference; fwd/bwd denote forward/backward. Times are mean $\pm$ within-run standard deviation (SD), in ms per batch of two patches. Peak is mean per-step allocated memory in GiB ($1\,\mathrm{GiB}=2^{30}$ bytes), excluding reserved memory and optimizer state. Training fwd includes DiceCE loss; total includes scaled backward but no optimizer update. Inference excludes test-time augmentation (TTA). Params (M) counts all trainable parameters, including experts and routers, in millions. M/L in model names denote width scales. Memory SD was zero. Each model retains its saved patch geometry (\cref{tab:benchmark_resource_geometry}); resource measurements do not imply that segmentation scores are available. All measured samples are retained.}
\end{table*}
\begin{table*}[pos=tp]\centering\caption{Patch geometry used to normalize inference time.}\label{tab:benchmark_resource_geometry}\scriptsize
\begin{tabular*}{\linewidth}{@{\extracolsep{\fill}}lllr@{}}\toprule Model & Patch (voxels) & Physical extent (mm) & Volume (L)\\
\midrule\multicolumn{4}{@{}l}{\textbf{KiTS 2023}}\\
$4\mathord{\times}\text{--}\mathrm{M}$ Static & $48\times192\times192$ & $144\times150\times150$ & 3.240 \\
$4\mathord{\times}\text{--}\mathrm{M}$ Dynamic & $48\times192\times192$ & $144\times150\times150$ & 3.240 \\
$4\mathord{\times}\text{--}\mathrm{L}$ Static & $48\times192\times192$ & $144\times150\times150$ & 3.240 \\
$2\mathord{\times}\text{--}\mathrm{M}$ Static & $80\times160\times160$ & $160\times125\times125$ & 2.500 \\
ResEnc M & $128\times128\times128$ & $128\times100\times100$ & 1.280 \\
\midrule\multicolumn{4}{@{}l}{\textbf{AMOS 2022}}\\
$4\mathord{\times}\text{--}\mathrm{M}$ Static & $56\times192\times192$ & $168\times137\times137$ & 3.147 \\
$4\mathord{\times}\text{--}\mathrm{M}$ Dynamic & $56\times192\times192$ & $168\times137\times137$ & 3.147 \\
$4\mathord{\times}\text{--}\mathrm{L}$ Static & $56\times192\times192$ & $168\times137\times137$ & 3.147 \\
$2\mathord{\times}\text{--}\mathrm{M}$ Static & $96\times160\times160$ & $192\times114\times114$ & 2.498 \\
ResEnc M & $64\times160\times160$ & $128\times114\times114$ & 1.665 \\
\midrule\multicolumn{4}{@{}l}{\textbf{BraTS 2023}}\\
$4\mathord{\times}\text{--}\mathrm{M}$ Static & $128\times160\times128$ & $128\times160\times128$ & 2.621 \\
$4\mathord{\times}\text{--}\mathrm{M}$ Dynamic & $128\times160\times128$ & $128\times160\times128$ & 2.621 \\
$4\mathord{\times}\text{--}\mathrm{L}$ Static & $128\times160\times128$ & $128\times160\times128$ & 2.621 \\
$2\mathord{\times}\text{--}\mathrm{M}$ Static & $128\times160\times128$ & $128\times160\times128$ & 2.621 \\
ResEnc M & $128\times128\times128$ & $128\times128\times128$ & 2.097 \\
\midrule\multicolumn{4}{@{}l}{\textbf{BraTS 2024}}\\
$4\mathord{\times}\text{--}\mathrm{M}$ Static & $128\times160\times128$ & $128\times160\times128$ & 2.621 \\
$4\mathord{\times}\text{--}\mathrm{M}$ Dynamic & $128\times160\times128$ & $128\times160\times128$ & 2.621 \\
$4\mathord{\times}\text{--}\mathrm{L}$ Static & $128\times160\times128$ & $128\times160\times128$ & 2.621 \\
$2\mathord{\times}\text{--}\mathrm{M}$ Static & $128\times160\times128$ & $128\times160\times128$ & 2.621 \\
ResEnc M & $128\times160\times112$ & $128\times160\times112$ & 2.294 \\
\bottomrule\end{tabular*}\tablenotes{Physical extents are voxel dimensions multiplied by target spacing along each axis, rounded to the nearest millimetre. Volumes are rounded to three decimal places; costs use unrounded physical extents and volumes. $1\,\mathrm{L}=1\,\mathrm{dm}^{3}=10^{6}\,\mathrm{mm}^{3}$.}
\end{table*}

%% file: src/supplementary/scaling.tex
\section{Benchmark scaling summaries}
\Cref{tab:benchmark_scaling_deltas,tab:benchmark_training_cost} collect changes in mean Dice and relative training-step cost for quick comparison. The underlying scores and measurements remain in the main paper and \cref{sup:benchmark_resources}.
\begin{table*}[pos=tp]
\centering
\caption{Change in overall mean Dice relative to $4\mathord{\times}\text{--}\mathrm{M}$ Static, in percentage points.}
\label{tab:benchmark_scaling_deltas}
\small
\begin{tabular*}{\linewidth}{@{\extracolsep{\fill}}lrrrr@{}}
\toprule
Scaling direction & KiTS 2023 & AMOS 2022 & BraTS 2023 & BraTS 2024\\
\midrule
Dynamic convolutions & $-0.22$ & $+0.17$ & $-0.05$ & $+0.25$\\
Width ($4\mathord{\times}\text{--}\mathrm{L}$) & $+0.21$ & $+0.29$ & $+0.05$ & $+0.70$\\
Spatial ($2\mathord{\times}\text{--}\mathrm{M}$) & $+0.98$ & $+0.16$ & $+0.13$ & $+0.84$\\
\bottomrule
\end{tabular*}
\tablenotes{Differences are computed from the reported scores rounded to two decimal places in percent. Positive values favor the scaled configuration.}
\end{table*}

\subsection{Relative training-step time}
\label{sup:training_cost_details}
For mean forward, loss, and backward time $\tau_{m,d}$ of model $m$ on dataset $d$, we report
\begin{equation}
    R_{m,d}=\frac{\tau_{m,d}}{\min_j\tau_{j,d}},
    \label{eq:relative_training_step_cost}
\end{equation}
Each model keeps its own patch geometry and batch size two. These ratios are not normalized by physical volume and do not include optimizer updates, the data pipeline, validation, or training deep supervision. They describe synthetic step cost, not complete training wall time.
\begin{table*}[pos=tp]
    \centering
    \caption{Relative synthetic training-step time on the RTX 3090, normalized to the fastest configuration within each dataset (1.00).}
    \label{tab:benchmark_training_cost}
    \small
    \begin{tabular*}{\linewidth}{@{\extracolsep{\fill}}lrrrr@{}}
        \toprule
        Model & KiTS 2023 & AMOS 2022 & BraTS 2023 & BraTS 2024 \\
        \midrule
        $4\mathord{\times}\text{--}\mathrm{M}$ Static & 1.00 & 1.00 & 1.00 & 1.00 \\
        $4\mathord{\times}\text{--}\mathrm{M}$ Dynamic & 1.19 & 1.09 & 1.15 & 1.15 \\
        $4\mathord{\times}\text{--}\mathrm{L}$ Static & 1.31 & 1.29 & 1.24 & 1.24 \\
        $2\mathord{\times}\text{--}\mathrm{M}$ Static & 1.27 & 1.24 & 1.76 & 1.74 \\
        nnU-Net ResEnc M & 2.21 & 1.92 & 4.58 & 4.99 \\
        \bottomrule
    \end{tabular*}
\tablenotes{Steps include forward, loss, and scaled backward, with batch size two and deep supervision disabled; optimizer updates and the data pipeline are excluded. Values are calculated from the mean training-step times in \cref{sup:benchmark_resources}.}
\end{table*}